\pdfoutput=1
\documentclass[11pt,a4paper]{article}

\usepackage[margin=25mm,top=25mm,headheight=41pt,headsep=8pt]{geometry}
\usepackage[T1]{fontenc}
\usepackage{lmodern}
\usepackage{microtype}
\usepackage{amsmath,amssymb,amsfonts}
\usepackage{cite}
\usepackage{graphicx}
\usepackage{booktabs}
\usepackage{multirow}
\usepackage{array}
\usepackage{xcolor}
\usepackage{xspace}
\usepackage{tikz}
\usepackage{float}
\usepackage{placeins}

\newif\ifarxiv     \arxivtrue
\newif\ifjournal   \journalfalse
\newif\ifanonymous \anonymousfalse
\newif\ifrealrobot \realrobottrue

\usepackage{styles/lab-preprint}
\renewcommand{\LabLogoPath}{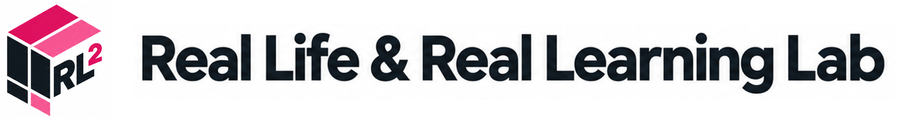}

\usepackage[font=footnotesize,labelfont=bf,labelsep=period,skip=6pt,hypcap=false]{caption}
\usepackage{algorithm}
\usepackage{algpseudocode}

\usetikzlibrary{arrows.meta,calc,positioning}

\definecolor{fbNavy}{HTML}{1B365D}
\definecolor{fbNavyTint}{HTML}{E8EEF5}
\definecolor{fbTeal}{HTML}{1F6E6C}
\definecolor{fbTealTint}{HTML}{E6F2F1}
\definecolor{fbCyan}{HTML}{4A708B}
\definecolor{fbIce}{HTML}{B8CBD9}
\definecolor{fbVermilion}{HTML}{9E3B42}
\definecolor{fbBurgTint}{HTML}{F9ECEE}
\definecolor{fbTerra}{HTML}{B85D43}
\definecolor{fbOchre}{HTML}{B9832F}
\definecolor{fbAmeth}{HTML}{7C5D86}
\definecolor{fbTaupe}{HTML}{8C735B}
\definecolor{fbChar}{HTML}{3D4652}
\definecolor{fbInk}{HTML}{1E293B}
\definecolor{fbInkSub}{HTML}{475569}
\definecolor{fbGray}{HTML}{64748B}
\definecolor{fbStone}{HTML}{94A3B8}
\definecolor{fbGrayLight}{HTML}{CBD5E1}
\definecolor{fbGrid}{HTML}{E5E7EB}
\definecolor{fbRowSep}{HTML}{F1F5F9}
\definecolor{fbWash}{HTML}{F8FAFC}

\newcommand{\fbhead}[5]{%
  \node[anchor=west,inner sep=0pt,font=\sffamily\footnotesize,text=fbInk] at (#1,#3) {\textbf{(#4)}\, #5};}

\newcommand{\fbphoto}[6]{%
  \begin{scope}
    \clip[rounded corners=#6] (#1,#2) rectangle ++(#3,#4);
    \node[inner sep=0pt] at (#1+#3/2,#2+#4/2) {\includegraphics[width=#3cm,height=#4cm,keepaspectratio]{#5}};
  \end{scope}
  \draw[fbGrayLight,line width=.40pt,rounded corners=#6] (#1,#2) rectangle ++(#3,#4);}

\newcommand{\fbphotobare}[5]{%
  \begin{scope}
    \clip (#1,#2) rectangle ++(#3,#4);
    \node[inner sep=0pt] at (#1+#3/2,#2+#4/2) {\includegraphics[width=#3cm,height=#4cm,keepaspectratio]{#5}};
  \end{scope}}

\tikzset{
  fbfig/.style={
    x=1cm, y=1cm,
    font=\sffamily\scriptsize,
    line join=round,
    >={Stealth[length=1.45mm,width=1.15mm]},
    fl/.style={->,line width=.58pt,draw=fbInk!80,rounded corners=1.8pt},
    ln/.style={line width=.58pt,draw=fbInk!80,rounded corners=1.8pt},
    dep/.style={->,line width=.65pt,draw=fbNavy,rounded corners=1.8pt},
    ipc/.style={->,line width=.72pt,draw=fbCyan!92!black,rounded corners=1.8pt},
    grad/.style={->,line width=.70pt,draw=fbVermilion,dash pattern=on 2.4pt off 1.4pt,rounded corners=1.8pt},
    mod/.style={
      rounded corners=1.6pt,
      line width=.58pt,
      font=\sffamily\scriptsize,
      align=center,
      inner xsep=3.2pt,
      inner ysep=2.0pt,
    },
    hdr/.style={anchor=west,inner sep=0pt,font=\sffamily\bfseries\scriptsize},
    tag/.style={font=\sffamily\scriptsize,text=fbInk,inner sep=1pt},
    subtag/.style={font=\sffamily\tiny,text=fbInkSub,inner sep=.8pt},
  }
}

\newcommand{\papertitle}{FlashMimic: Fast and Precise General Humanoid Motion Tracking with Model-Free RL}
\newcommand{\methodname}{FlashMimic}
\newcommand{\method}{\methodname\xspace}
\newcommand{\methodstrongdr}{\methodname{} (+Strong-DR)\xspace}
\newcommand{\methodreal}{\methodname-Real\xspace}
\newcommand{\methodterrain}{\methodname-Terrain\xspace}

\newcommand{\teaserImgDir}{Assets/Figures/images/renders}
\newcommand{\terrainImgDir}{Assets/Figures/images/renders/fig5_terrain}

\newcommand{\numBonesClips}{129{,}488}
\newcommand{\numBonesFiltered}{129{,}780}
\newcommand{\numBonesRaw}{129{,}785}

\newcommand{\numBonesFramesM}{47.52}

\newcommand{\numTZeroBonesClips}{129{,}778}
\newcommand{\numLafanClips}{862}
\newcommand{\numLafanRawClips}{40}
\newcommand{\lafanTailDropPct}{2.29}
\newcommand{\numCommonClips}{509}
\newcommand{\numMotionDecodeClips}{228}
\newcommand{\numCleanFlatClips}{129{,}430}
\newcommand{\numCleanFlatActors}{517}
\newcommand{\numCleanFlatTrainActors}{439}
\newcommand{\numCleanFlatValActors}{26}
\newcommand{\numCleanFlatTestActors}{52}
\newcommand{\numCleanFlatTrainClips}{110{,}042}
\newcommand{\numCleanFlatValClips}{6{,}510}
\newcommand{\numCleanFlatTestClips}{12{,}878}
\newcommand{\numCleanFlatExclRaw}{355}
\newcommand{\numCleanFlatExclPacked}{350}
\newcommand{\numCleanFlatInter}{129{,}302}
\newcommand{\trackbMcTv}{0.01015}
\newcommand{\numMqClips}{36}
\newcommand{\numTerrainClips}{38}
\newcommand{\actorDimGOne}{1749}
\newcommand{\criticDimGOne}{2043}

\newcommand{\actorDimTEight}{1545}
\newcommand{\legFmWall}{1.50}
\newcommand{\legFmFpsK}{153.2}

\newcommand{\legFmUni}{99.85}
\newcommand{\legFmNat}{96.52}
\newcommand{\legFmMpjpeL}{9.61}
\newcommand{\legFmDrift}{60.2}
\newcommand{\legFmOri}{3.14}
\newcommand{\legFmSm}{789.5}
\newcommand{\legFmStrict}{555.0}
\newcommand{\legFmLoc}{10.19}

\newcommand{\legPartyPdNat}{96.30}
\newcommand{\legPartyUnalignedNat}{88.86}
\newcommand{\legUsmDrPdNat}{87.98}
\newcommand{\legUsmDrUnalignedNat}{74.54}
\newcommand{\partyNatEngUni}{99.98}
\newcommand{\partyNatEngStr}{96.48}
\newcommand{\partyNatEngLoc}{10.04}
\newcommand{\partyNatEngDrift}{117.2}
\newcommand{\partyNatEngLafPass}{806.8}
\newcommand{\partyNatEngLafStr}{534.3}
\newcommand{\partyArchPdUni}{99.98}
\newcommand{\partyArchPdStr}{96.27}
\newcommand{\partyArchPdLoc}{10.39}
\newcommand{\partyArchPdDrift}{116.4}
\newcommand{\partyArchPdLafPass}{804.5}
\newcommand{\partyArchPdLafStr}{520.5}
\newcommand{\sonicGpuhK}{21\text{k}}
\newcommand{\sonicWall}{168}

\newcommand{\sonicSm}{790.0}
\newcommand{\sonicStrict}{576.0}

\newcommand{\sonicUni}{99.83}
\newcommand{\sonicNat}{96.23}
\newcommand{\sonicMpjpeL}{27.33}
\newcommand{\sonicDrift}{106.9}

\newcommand{\sonicLafLoc}{31.51}
\newcommand{\sonicLafDrift}{410.7}
\newcommand{\sonicLafJerk}{156.7}
\newcommand{\mimicNowWall}{0.25}

\newcommand{\mimicNowSm}{827.0}
\newcommand{\mimicNowStrict}{411.0}

\newcommand{\mimicNowUni}{99.98}
\newcommand{\mimicNowNat}{93.49}
\newcommand{\mimicNowMpjpeL}{20.82}
\newcommand{\mimicNowDrift}{76.7}

\newcommand{\mimicNowLafLoc}{28.00}
\newcommand{\mimicNowLafDrift}{271.6}
\newcommand{\mimicNowLafJerk}{164.9}
\newcommand{\mimicNowAWall}{0.25}

\newcommand{\mimicNowASm}{810.0}
\newcommand{\mimicNowAStrict}{390.7}

\newcommand{\mimicNowAUni}{99.98}
\newcommand{\mimicNowANat}{91.99}
\newcommand{\mimicNowAMpjpeL}{21.52}
\newcommand{\mimicNowADrift}{81.0}

\newcommand{\mimicNowALafLoc}{29.61}
\newcommand{\mimicNowALafDrift}{295.0}
\newcommand{\mimicNowALafJerk}{166.1}
\newcommand{\ppoOneFiveWall}{1.50}

\newcommand{\ppoOneFiveSm}{624.0}
\newcommand{\ppoOneFiveStrict}{24.0}

\newcommand{\ppoOneFiveUni}{95.78}
\newcommand{\ppoOneFiveNat}{35.11}
\newcommand{\ppoOneFiveMpjpeL}{33.32}
\newcommand{\ppoOneFiveDrift}{343.6}

\newcommand{\ppoOneFiveLafLoc}{51.44}
\newcommand{\ppoOneFiveLafDrift}{689.7}
\newcommand{\ppoOneFiveLafJerk}{399.2}

\newcommand{\ppoWall}{10.00}

\newcommand{\ppoSm}{710.0}
\newcommand{\ppoStrict}{164.0}

\newcommand{\ppoUni}{99.12}
\newcommand{\ppoNat}{58.59}
\newcommand{\ppoMpjpeL}{24.40}
\newcommand{\ppoDrift}{141.0}

\newcommand{\ppoLafLoc}{39.70}
\newcommand{\ppoLafDrift}{403.5}
\newcommand{\ppoLafJerk}{421.1}
\newcommand{\usmNatWall}{1.00}

\newcommand{\usmNatSm}{734.0}
\newcommand{\usmNatStrict}{316.5}

\newcommand{\usmNatUni}{99.76}
\newcommand{\usmNatNat}{87.28}
\newcommand{\usmNatMpjpeL}{16.82}
\newcommand{\usmNatDrift}{102.0}

\newcommand{\usmNatLafLoc}{29.70}
\newcommand{\usmNatLafDrift}{413.5}
\newcommand{\usmNatLafJerk}{171.1}

\newcommand{\usmDrWall}{1.50}

\newcommand{\usmDrSm}{750.3}
\newcommand{\usmDrStrict}{311.7}

\newcommand{\usmDrUni}{99.77}
\newcommand{\usmDrNat}{86.58}
\newcommand{\usmDrMpjpeL}{17.99}
\newcommand{\usmDrDrift}{110.9}

\newcommand{\usmDrLafLoc}{30.28}
\newcommand{\usmDrLafDrift}{441.8}
\newcommand{\usmDrLafJerk}{171.6}
\newcommand{\smOffPropWall}{1.50}

\newcommand{\smOffPropSm}{786.0}
\newcommand{\smOffPropStrict}{303.5}

\newcommand{\smOffPropUni}{99.92}
\newcommand{\smOffPropNat}{88.12}
\newcommand{\smOffPropMpjpeL}{23.54}
\newcommand{\smOffPropDrift}{102.3}
\newcommand{\smOffPropLafLoc}{42.31}
\newcommand{\smOffPropLafDrift}{430.3}
\newcommand{\smOffPropLafJerk}{159.2}
\newcommand{\smOffPrivWall}{1.50}

\newcommand{\smOffPrivSm}{784.5}
\newcommand{\smOffPrivStrict}{347.0}

\newcommand{\smOffPrivUni}{99.93}
\newcommand{\smOffPrivNat}{90.95}
\newcommand{\smOffPrivMpjpeL}{19.94}
\newcommand{\smOffPrivDrift}{96.6}
\newcommand{\smOffPrivLafLoc}{38.61}
\newcommand{\smOffPrivLafDrift}{415.1}
\newcommand{\smOffPrivLafJerk}{152.9}
\newcommand{\smSrWall}{1.00}

\newcommand{\smSrSm}{711.5}
\newcommand{\smSrStrict}{327.0}

\newcommand{\smSrUni}{99.62}
\newcommand{\smSrNat}{89.06}
\newcommand{\smSrMpjpeL}{21.38}
\newcommand{\smSrDrift}{81.1}
\newcommand{\smSrLafLoc}{32.72}
\newcommand{\smSrLafDrift}{245.1}
\newcommand{\smSrLafJerk}{189.8}
\newcommand{\partyWall}{1.50}

\newcommand{\partySm}{815.3}
\newcommand{\partyStrict}{487.3}

\newcommand{\partyUni}{99.98}
\newcommand{\partyNat}{95.00}
\newcommand{\partyMpjpeL}{9.91}
\newcommand{\partyDrift}{136.3}

\newcommand{\partyLafLoc}{17.14}
\newcommand{\partyLafDrift}{435.4}
\newcommand{\partyLafJerk}{182.6}
\newcommand{\fmFifteenWall}{0.25}

\newcommand{\fmFifteenSm}{774.0}
\newcommand{\fmFifteenStrict}{433.0}

\newcommand{\fmFifteenUni}{99.88}
\newcommand{\fmFifteenNat}{91.99}
\newcommand{\fmFifteenMpjpeL}{10.13}
\newcommand{\fmFifteenDrift}{85.6}

\newcommand{\fmFifteenLafLoc}{19.42}
\newcommand{\fmFifteenLafDrift}{329.5}
\newcommand{\fmFifteenLafJerk}{195.9}

\newcommand{\fmWall}{1.50}

\newcommand{\fmSm}{795.7}
\newcommand{\fmStrict}{538.3}
\newcommand{\fmStrictPct}{62.45}

\newcommand{\fmUni}{99.97}
\newcommand{\fmNat}{95.12}
\newcommand{\fmMpjpeL}{8.34}
\newcommand{\fmDrift}{56.0}

\newcommand{\fmLafLoc}{14.80}
\newcommand{\fmLafDrift}{213.4}
\newcommand{\fmLafJerk}{180.8}
\newcommand{\fmRobWall}{1.50}

\newcommand{\fmRobSm}{800.5}
\newcommand{\fmRobStrict}{524.0}

\newcommand{\fmRobUni}{99.98}
\newcommand{\fmRobNat}{94.65}
\newcommand{\fmRobMpjpeL}{8.65}
\newcommand{\fmRobDrift}{59.9}

\newcommand{\fmRobLafLoc}{15.39}
\newcommand{\fmRobLafDrift}{225.5}
\newcommand{\fmRobLafJerk}{176.5}
\newcommand{\fmThreeHWall}{3.00}

\newcommand{\fmThreeHSm}{811.0}
\newcommand{\fmThreeHStrict}{536.0}

\newcommand{\fmThreeHUni}{99.99}
\newcommand{\fmThreeHNat}{95.08}
\newcommand{\fmThreeHMpjpeL}{8.22}
\newcommand{\fmThreeHDrift}{55.6}

\newcommand{\fmThreeHLafLoc}{14.56}
\newcommand{\fmThreeHLafDrift}{211.3}
\newcommand{\fmThreeHLafJerk}{181.1}

\newcommand{\fmSixHMpjpeL}{8.32}
\newcommand{\fmSixHDrift}{56.3}

\newcommand{\fmFpsK}{124.3}
\newcommand{\fmUps}{40.5}

\newcommand{\fmFlipFortyTwo}{41.0}
\newcommand{\fmSixHHealthyUni}{99.99}
\newcommand{\fmSixHHealthyNat}{94.78}
\newcommand{\fmSixHCollapsedUni}{3.24}

\newcommand{\fmVsPartyDriftDropPct}{58.9}
\newcommand{\fmVsUsmDriftDropPct}{49.5}
\newcommand{\fmVsPartyStrictGain}{51.0}

\newcommand{\stSonicCZero}{579.0}
\newcommand{\stSonicCOneA}{577.7}
\newcommand{\stSonicCOneB}{572.0}
\newcommand{\stSonicCTwo}{345.0}
\newcommand{\stSonicCThree}{572.0}
\newcommand{\stSonicCFour}{582.0}
\newcommand{\stSonicCFiveA}{525.0}
\newcommand{\stSonicCFiveB}{572.0}
\newcommand{\stSonicCSix}{381.0}
\newcommand{\stSonicCSeven}{240.0}
\newcommand{\stFmCZero}{557.3}
\newcommand{\stFmCOneA}{545.0}
\newcommand{\stFmCOneB}{541.3}
\newcommand{\stFmCTwo}{310.0}
\newcommand{\stFmCThree}{565.0}
\newcommand{\stFmCFour}{525.3}
\newcommand{\stFmCFiveA}{521.7}
\newcommand{\stFmCFiveB}{561.3}
\newcommand{\stFmCSix}{498.0}
\newcommand{\stFmCSeven}{257.7}
\newcommand{\stFmsCZero}{559.7}
\newcommand{\stFmsCOneA}{542.1}
\newcommand{\stFmsCOneB}{546.0}
\newcommand{\stFmsCTwo}{311.7}
\newcommand{\stFmsCThree}{561.7}
\newcommand{\stFmsCFour}{529.7}
\newcommand{\stFmsCFiveA}{522.0}
\newcommand{\stFmsCFiveB}{561.3}
\newcommand{\stFmsCSix}{490.7}
\newcommand{\stFmsCSeven}{258.3}
\newcommand{\stRobECZero}{540.0}
\newcommand{\stRobECOneA}{515.7}
\newcommand{\stRobECOneB}{517.0}
\newcommand{\stRobECTwo}{327.5}
\newcommand{\stRobECThree}{544.0}
\newcommand{\stRobECFour}{514.0}
\newcommand{\stRobECFiveA}{504.0}
\newcommand{\stRobECFiveB}{538.5}
\newcommand{\stRobECSix}{519.0}
\newcommand{\stRobECSeven}{305.5}
\newcommand{\stRobSCZero}{531.0}
\newcommand{\stRobSCOneA}{517.8}
\newcommand{\stRobSCOneB}{513.0}
\newcommand{\stRobSCTwo}{332.5}
\newcommand{\stRobSCThree}{544.0}
\newcommand{\stRobSCFour}{504.0}
\newcommand{\stRobSCFiveA}{499.0}
\newcommand{\stRobSCFiveB}{537.0}
\newcommand{\stRobSCSix}{516.5}
\newcommand{\stRobSCSeven}{309.5}
\newcommand{\stFmThreeHCZero}{555.5}
\newcommand{\stFmThreeHCOneA}{546.7}
\newcommand{\stFmThreeHCOneB}{552.0}
\newcommand{\stFmThreeHCTwo}{304.0}
\newcommand{\stFmThreeHCThree}{566.5}
\newcommand{\stFmThreeHCFour}{530.0}
\newcommand{\stFmThreeHCFiveA}{526.5}
\newcommand{\stFmThreeHCFiveB}{568.5}
\newcommand{\stFmThreeHCSix}{489.0}
\newcommand{\stFmThreeHCSeven}{249.5}

\newcommand{\stPtwoCZero}{480.7}
\newcommand{\stPtwoCOneA}{461.7}
\newcommand{\stPtwoCOneB}{465.0}
\newcommand{\stPtwoCTwo}{303.0}
\newcommand{\stPtwoCThree}{413.7}
\newcommand{\stPtwoCFour}{468.7}
\newcommand{\stPtwoCFiveA}{326.3}
\newcommand{\stPtwoCFiveB}{501.0}
\newcommand{\stPtwoCSix}{496.7}
\newcommand{\stPtwoCSeven}{272.0}
\newcommand{\stUsmDrCZero}{314.0}
\newcommand{\stUsmDrCOneA}{278.6}
\newcommand{\stUsmDrCOneB}{281.3}
\newcommand{\stUsmDrCTwo}{143.3}
\newcommand{\stUsmDrCThree}{303.0}
\newcommand{\stUsmDrCFour}{276.3}
\newcommand{\stUsmDrCFiveA}{303.0}
\newcommand{\stUsmDrCFiveB}{274.3}
\newcommand{\stUsmDrCSix}{263.7}
\newcommand{\stUsmDrCSeven}{123.3}

\newcommand{\stSmSrCZero}{323.5}
\newcommand{\stSmSrCOneA}{282.5}
\newcommand{\stSmSrCOneB}{283.0}
\newcommand{\stSmSrCTwo}{232.0}
\newcommand{\stSmSrCThree}{238.5}
\newcommand{\stSmSrCFour}{257.5}
\newcommand{\stSmSrCFiveA}{153.5}
\newcommand{\stSmSrCFiveB}{305.5}
\newcommand{\stSmSrCSix}{279.5}
\newcommand{\stSmSrCSeven}{94.0}
\newcommand{\stMnACZero}{388.7}
\newcommand{\stMnACOneA}{359.3}
\newcommand{\stMnACOneB}{362.3}
\newcommand{\stMnACTwo}{210.7}
\newcommand{\stMnACThree}{277.0}
\newcommand{\stMnACFour}{303.7}
\newcommand{\stMnACFiveA}{227.0}
\newcommand{\stMnACFiveB}{391.7}
\newcommand{\stMnACSix}{338.0}
\newcommand{\stMnACSeven}{95.3}
\newcommand{\stPpoTenCZero}{145.0}
\newcommand{\stPpoTenCOneA}{143.3}
\newcommand{\stPpoTenCOneB}{147.0}
\newcommand{\stPpoTenCTwo}{152.0}
\newcommand{\stPpoTenCThree}{160.0}
\newcommand{\stPpoTenCFour}{137.0}
\newcommand{\stPpoTenCFiveA}{125.0}
\newcommand{\stPpoTenCFiveB}{147.0}
\newcommand{\stPpoTenCSix}{54.0}
\newcommand{\stPpoTenCSeven}{43.0}
\newcommand{\stPpoOneFiveCZero}{22.0}
\newcommand{\stPpoOneFiveCOneA}{21.3}
\newcommand{\stPpoOneFiveCOneB}{23.0}
\newcommand{\stPpoOneFiveCTwo}{25.0}
\newcommand{\stPpoOneFiveCThree}{29.0}
\newcommand{\stPpoOneFiveCFour}{13.0}
\newcommand{\stPpoOneFiveCFiveA}{22.0}
\newcommand{\stPpoOneFiveCFiveB}{25.0}
\newcommand{\stPpoOneFiveCSix}{9.0}
\newcommand{\stPpoOneFiveCSeven}{6.0}
\newcommand{\stSonicCSevenUniPct}{56.0}
\newcommand{\stRobECSevenUniPct}{83.2}
\newcommand{\stRobSCSevenUniPct}{83.4}
\newcommand{\stPtwoCSevenUniPct}{85.3}

\newcommand{\fmVsPartyCFiveAGain}{195.3}
\newcommand{\fmVsPartyCThreeGain}{151.3}
\newcommand{\robVsPartyCTwoGain}{24.5}
\newcommand{\robVsPartyCSevenGain}{33.5}
\newcommand{\robVsPartyCSixGain}{22.3}
\newcommand{\tbfmEmaTestUni}{99.94}
\newcommand{\tbfmEmaTestStr}{94.13}
\newcommand{\tbfmEmaTestLoc}{8.66}
\newcommand{\tbfmEmaTestDrift}{61.5}

\newcommand{\tbfmEmaValStr}{95.52}

\newcommand{\tbfmEmaValDrift}{55.8}
\newcommand{\tbfmEmaLafStr}{63.50}
\newcommand{\tbfmEmaLafDrift}{216.9}

\newcommand{\tbfmEmaMdGround}{37.8}
\newcommand{\tbfmEmaMdDrift}{259.2}
\newcommand{\tbfmSwaTestUni}{99.95}
\newcommand{\tbfmSwaTestStr}{94.07}
\newcommand{\tbfmSwaTestLoc}{8.71}
\newcommand{\tbfmSwaTestDrift}{61.7}

\newcommand{\tbfmSwaValStr}{95.42}

\newcommand{\tbfmSwaValDrift}{56.3}
\newcommand{\tbfmSwaLafStr}{63.42}
\newcommand{\tbfmSwaLafDrift}{212.7}

\newcommand{\tbfmSwaMdGround}{38.9}
\newcommand{\tbfmSwaMdDrift}{256.4}
\newcommand{\tbpartyTestUni}{99.90}
\newcommand{\tbpartyTestStr}{93.33}
\newcommand{\tbpartyTestLoc}{10.37}
\newcommand{\tbpartyTestDrift}{141.8}

\newcommand{\tbpartyValStr}{95.21}

\newcommand{\tbpartyValDrift}{125.9}
\newcommand{\tbpartyLafStr}{57.00}
\newcommand{\tbpartyLafDrift}{435.0}

\newcommand{\tbpartyMdGround}{68.3}
\newcommand{\tbpartyMdDrift}{1021.9}
\newcommand{\tbmimicNowTestUni}{99.92}
\newcommand{\tbmimicNowTestStr}{89.84}
\newcommand{\tbmimicNowTestLoc}{21.52}
\newcommand{\tbmimicNowTestDrift}{86.0}

\newcommand{\tbmimicNowValStr}{92.21}

\newcommand{\tbmimicNowValDrift}{77.4}
\newcommand{\tbmimicNowLafStr}{45.71}
\newcommand{\tbmimicNowLafDrift}{284.4}

\newcommand{\tbmimicNowMdGround}{51.1}
\newcommand{\tbmimicNowMdDrift}{517.6}
\newcommand{\tbusmDrTestUni}{99.71}
\newcommand{\tbusmDrTestStr}{83.36}
\newcommand{\tbusmDrTestLoc}{18.63}
\newcommand{\tbusmDrTestDrift}{118.7}

\newcommand{\tbusmDrValStr}{87.78}

\newcommand{\tbusmDrValDrift}{107.6}
\newcommand{\tbusmDrLafStr}{36.70}
\newcommand{\tbusmDrLafDrift}{442.1}

\newcommand{\tbusmDrMdGround}{25.6}
\newcommand{\tbusmDrMdDrift}{626.7}

\newcommand{\tbFmVsPartyDriftRatio}{2.31}
\newcommand{\uNineFiveNat}{95.63}

\newcommand{\uNineFiveMpjpe}{8.46}
\newcommand{\uNineFiveDrift}{65.2}
\newcommand{\uNineFiveStrict}{573.5}
\newcommand{\uNineSixNat}{95.12}

\newcommand{\uNineSixMpjpe}{8.34}
\newcommand{\uNineSixDrift}{56.0}
\newcommand{\uNineSixStrict}{557.3}

\newcommand{\uNineEightMpjpe}{10.00}
\newcommand{\uNineEightDrift}{51.5}
\newcommand{\uNineEightStrict}{458.0}

\newcommand{\uNineNineMpjpe}{13.14}

\newcommand{\uNineNineStrict}{330.3}
\newcommand{\uDecDriftDropVsNineFive}{9.2}

\newcommand{\abRefNat}{95.12}
\newcommand{\abRefMpjpe}{8.34}
\newcommand{\abRefDrift}{56.0}
\newcommand{\abRefFlip}{41.0}
\newcommand{\abRefSm}{803.0}
\newcommand{\abRefStrict}{557.3}
\newcommand{\abRefLafLoc}{14.80}
\newcommand{\abRefUps}{40.47}

\newcommand{\abRefUpdK}{218.6}

\newcommand{\abDualNat}{94.92}
\newcommand{\abDualMpjpe}{10.70}
\newcommand{\abDualDrift}{60.0}
\newcommand{\abDualFlip}{42.0}
\newcommand{\abDualSm}{807.3}
\newcommand{\abDualStrict}{511.3}
\newcommand{\abDualLafLoc}{17.06}
\newcommand{\abDualUps}{40.67}

\newcommand{\abDualMpjpeDelta}{2.36}
\newcommand{\abDualLafDelta}{46.0}
\newcommand{\abProtoNat}{95.33}
\newcommand{\abProtoMpjpe}{8.34}
\newcommand{\abProtoDrift}{57.3}
\newcommand{\abProtoFlip}{0.0}
\newcommand{\abProtoSm}{791.5}
\newcommand{\abProtoStrict}{556.3}
\newcommand{\abProtoLafLoc}{14.91}
\newcommand{\abProtoUps}{40.56}

\newcommand{\abLookNat}{94.90}
\newcommand{\abLookMpjpe}{8.43}
\newcommand{\abLookDrift}{59.7}
\newcommand{\abLookFlip}{32.5}
\newcommand{\abLookSm}{790.8}
\newcommand{\abLookStrict}{546.0}
\newcommand{\abLookLafLoc}{14.87}
\newcommand{\abLookUps}{40.57}

\newcommand{\abVecNat}{94.89}
\newcommand{\abVecMpjpe}{8.77}
\newcommand{\abVecDrift}{62.2}
\newcommand{\abVecFlip}{42.0}
\newcommand{\abVecSm}{794.8}
\newcommand{\abVecStrict}{545.7}
\newcommand{\abVecLafLoc}{16.52}
\newcommand{\abVecUps}{41.21}

\newcommand{\abVecDriftDelta}{6.2}
\newcommand{\abSimbaNat}{95.02}
\newcommand{\abSimbaMpjpe}{8.43}
\newcommand{\abSimbaDrift}{58.8}
\newcommand{\abSimbaFlip}{42.0}
\newcommand{\abSimbaSm}{807.7}
\newcommand{\abSimbaStrict}{542.2}
\newcommand{\abSimbaLafLoc}{14.82}
\newcommand{\abSimbaUps}{41.64}

\newcommand{\abPerNat}{95.23}
\newcommand{\abPerMpjpe}{8.32}
\newcommand{\abPerDrift}{56.5}
\newcommand{\abPerFlip}{42.0}
\newcommand{\abPerSm}{810.0}
\newcommand{\abPerStrict}{556.7}
\newcommand{\abPerLafLoc}{14.71}
\newcommand{\abPerUps}{40.72}

\newcommand{\abDtwoANat}{95.24}
\newcommand{\abDtwoAMpjpe}{8.24}
\newcommand{\abDtwoADrift}{56.9}
\newcommand{\abDtwoAFlip}{40.5}
\newcommand{\abDtwoASm}{804.3}
\newcommand{\abDtwoAStrict}{556.5}
\newcommand{\abDtwoALafLoc}{14.89}
\newcommand{\abDtwoAUps}{40.41}

\newcommand{\abDRNat}{95.69}
\newcommand{\abDRMpjpe}{7.95}
\newcommand{\abDRDrift}{52.4}
\newcommand{\abDRFlip}{42.0}
\newcommand{\abDRSm}{814.7}
\newcommand{\abDRStrict}{580.8}
\newcommand{\abDRLafLoc}{14.43}
\newcommand{\abDRUps}{43.11}

\newcommand{\abFastSysNat}{95.07}
\newcommand{\abFastSysMpjpe}{8.48}
\newcommand{\abFastSysDrift}{59.3}
\newcommand{\abFastSysFlip}{42.0}
\newcommand{\abFastSysSm}{799.3}
\newcommand{\abFastSysStrict}{553.8}
\newcommand{\abFastSysLafLoc}{14.98}
\newcommand{\abFastSysUps}{30.12}
\newcommand{\abFastSysUpdK}{162.7}

\newcommand{\abFastSysSpeedupX}{1.34}
\newcommand{\trTaxPct}{5.18}

\newcommand{\trRayErrUm}{0.55}
\newcommand{\trRayUs}{24.02}

\newcommand{\trFlatZeroTot}{19}

\newcommand{\trUnanUni}{99.93}
\newcommand{\trUnanNat}{93.87}
\newcommand{\trUnanMpjpe}{10.99}
\newcommand{\trUnanDrift}{67.9}
\newcommand{\trUnanSm}{788.7}
\newcommand{\trUnanStrict}{478.7}
\newcommand{\trUnanTot}{37.0}
\newcommand{\trUnanShared}{7.5}
\newcommand{\trUnanFlat}{7.5}
\newcommand{\trUnanTaxPp}{1.25}
\newcommand{\trAnnNat}{94.79}
\newcommand{\trAnnUni}{99.94}
\newcommand{\trAnnMpjpe}{10.01}
\newcommand{\trAnnDrift}{61.7}
\newcommand{\trAnnSm}{792.7}
\newcommand{\trAnnStrict}{508.7}
\newcommand{\trAnnTot}{37.5}
\newcommand{\trAnnNovel}{11.5}
\newcommand{\trAnnShared}{8.0}

\newcommand{\trAnnDualPass}{75}
\newcommand{\trAnnDualN}{76}
\newcommand{\trAnnTaxPp}{0.33}
\newcommand{\trTaxRemovedPct}{74}
\newcommand{\trBlindSNineTot}{23}
\newcommand{\trBlindSTenTot}{19}
\newcommand{\trBlindSNineNov}{10}
\newcommand{\trBlindSTenNov}{7}
\newcommand{\trBlindSNineShr}{5}
\newcommand{\trBlindSTenShr}{4}

\newcommand{\trBlindSNinePlat}{6}
\newcommand{\trBlindSTenPlat}{6}
\newcommand{\trBlindSNineFlat}{2}
\newcommand{\trBlindSTenFlat}{2}

\newcommand{\tEightDof}{25}
\newcommand{\tEightMass}{84.9}
\newcommand{\tEightWall}{1.50}

\newcommand{\tEightFpsLo}{166.3}
\newcommand{\tEightFpsHi}{167.6}
\newcommand{\tEightUpdLo}{292}
\newcommand{\tEightUpdHi}{295}
\newcommand{\tEightBonesTrainClips}{129{,}300}

\newcommand{\tEightBonesStrict}{91.38}
\newcommand{\tEightBonesStrictLo}{91.18}
\newcommand{\tEightBonesStrictHi}{91.58}
\newcommand{\tEightBonesSm}{99.68}
\newcommand{\tEightBonesSmLo}{99.67}
\newcommand{\tEightBonesSmHi}{99.68}
\newcommand{\tEightMpjpe}{11.34}
\newcommand{\tEightMpjpeLo}{11.32}
\newcommand{\tEightMpjpeHi}{11.35}
\newcommand{\tEightDrift}{87.9}
\newcommand{\tEightDriftLo}{87.9}
\newcommand{\tEightDriftHi}{87.9}
\newcommand{\tEightBonesJerk}{93.7}
\newcommand{\tEightOri}{3.43}
\newcommand{\tEightLafanStrictPct}{51.57}
\newcommand{\tEightLafanStrictCnt}{444.5}
\newcommand{\tEightLafanStrictLo}{440.7}
\newcommand{\tEightLafanStrictHi}{448.3}
\newcommand{\tEightLafanSmPct}{90.37}
\newcommand{\tEightLafanSmCnt}{779.0}
\newcommand{\tEightLafanSmLo}{776.0}
\newcommand{\tEightLafanSmHi}{782.0}
\newcommand{\tEightLafanLoc}{15.61}

\newcommand{\lEightfmEmaUni}{92.30}

\newcommand{\lEightfmEmaCfiveLoc}{9.84}
\newcommand{\lEightfmEmaMqJerk}{248.1}

\newcommand{\lEightfmSwaCfiveLoc}{9.91}
\newcommand{\lEightfmSwaMqJerk}{249.2}
\newcommand{\lEightfmSwaPwDrift}{+4.4}
\newcommand{\lEightfmSwaPwDriftLo}{+0.9}
\newcommand{\lEightfmSwaPwDriftHi}{+8.5}
\newcommand{\lEightfmSwaPwLoc}{+0.20}
\newcommand{\lEightfmSwaPwLocLo}{+0.13}
\newcommand{\lEightfmSwaPwLocHi}{+0.29}

\newcommand{\lEightfmRobEmaCfiveLoc}{10.16}
\newcommand{\lEightfmRobEmaMqJerk}{247.2}
\newcommand{\lEightfmRobEmaPwDrift}{+12.5}
\newcommand{\lEightfmRobEmaPwDriftLo}{+6.3}
\newcommand{\lEightfmRobEmaPwDriftHi}{+18.6}
\newcommand{\lEightfmRobEmaPwLoc}{+0.72}
\newcommand{\lEightfmRobEmaPwLocLo}{+0.53}
\newcommand{\lEightfmRobEmaPwLocHi}{+0.94}

\newcommand{\lEightfmThreeHCfiveLoc}{9.74}
\newcommand{\lEightfmThreeHMqJerk}{248.8}
\newcommand{\lEightfmThreeHPwDrift}{-2.9}
\newcommand{\lEightfmThreeHPwDriftLo}{-7.9}
\newcommand{\lEightfmThreeHPwDriftHi}{+1.8}
\newcommand{\lEightfmThreeHPwLoc}{-0.10}
\newcommand{\lEightfmThreeHPwLocLo}{-0.26}
\newcommand{\lEightfmThreeHPwLocHi}{+0.04}

\newcommand{\lEightpartyPtwoCfiveLoc}{12.05}
\newcommand{\lEightpartyPtwoMqJerk}{260.9}
\newcommand{\lEightpartyPtwoPwDrift}{+165.3}
\newcommand{\lEightpartyPtwoPwDriftLo}{+138.5}
\newcommand{\lEightpartyPtwoPwDriftHi}{+195.7}
\newcommand{\lEightpartyPtwoPwLoc}{+1.27}
\newcommand{\lEightpartyPtwoPwLocLo}{+0.67}
\newcommand{\lEightpartyPtwoPwLocHi}{+1.96}

\newcommand{\lEightusmDrCfiveLoc}{20.60}
\newcommand{\lEightusmDrMqJerk}{251.2}
\newcommand{\lEightusmDrPwDrift}{+221.3}
\newcommand{\lEightusmDrPwDriftLo}{+183.1}
\newcommand{\lEightusmDrPwDriftHi}{+263.4}
\newcommand{\lEightusmDrPwLoc}{+14.51}
\newcommand{\lEightusmDrPwLocLo}{+12.85}
\newcommand{\lEightusmDrPwLocHi}{+16.56}

\newcommand{\lEightmimicNowACfiveLoc}{24.02}
\newcommand{\lEightmimicNowAMqJerk}{232.7}
\newcommand{\lEightmimicNowAPwDrift}{+87.9}
\newcommand{\lEightmimicNowAPwDriftLo}{+74.2}
\newcommand{\lEightmimicNowAPwDriftHi}{+102.5}
\newcommand{\lEightmimicNowAPwLoc}{+13.99}
\newcommand{\lEightmimicNowAPwLocLo}{+13.20}
\newcommand{\lEightmimicNowAPwLocHi}{+14.78}
\newcommand{\lEightmimicNowUni}{96.17}

\newcommand{\lEightmimicNowCfiveLoc}{22.75}
\newcommand{\lEightmimicNowMqJerk}{234.0}
\newcommand{\lEightmimicNowPwDrift}{+46.8}
\newcommand{\lEightmimicNowPwDriftLo}{+33.9}
\newcommand{\lEightmimicNowPwDriftHi}{+60.2}
\newcommand{\lEightmimicNowPwLoc}{+13.53}
\newcommand{\lEightmimicNowPwLocLo}{+12.75}
\newcommand{\lEightmimicNowPwLocHi}{+14.35}
\newcommand{\lEightsonicUni}{92.58}

\newcommand{\lEightsonicCfiveLoc}{25.64}
\newcommand{\lEightsonicMqJerk}{212.2}
\newcommand{\lEightsonicPwDrift}{+195.0}
\newcommand{\lEightsonicPwDriftLo}{+147.5}
\newcommand{\lEightsonicPwDriftHi}{+250.5}
\newcommand{\lEightsonicPwLoc}{+16.68}
\newcommand{\lEightsonicPwLocLo}{+15.18}
\newcommand{\lEightsonicPwLocHi}{+18.32}

\newcommand{\lFourfmEmaUni}{61.7}
\newcommand{\lFourfmEmaStr}{15.8}
\newcommand{\lFourfmEmaProg}{80.0}
\newcommand{\lFourfmEmaSurv}{183.9}
\newcommand{\lFourfmEmaLoc}{13.96}
\newcommand{\lFourfmEmaDrift}{828.4}
\newcommand{\lFourfmEmaDriftEnd}{1345}

\newcommand{\lFourfmEmaDeltaUni}{-30.6}

\newcommand{\lFourfmSwaUni}{60.0}
\newcommand{\lFourfmSwaStr}{12.5}
\newcommand{\lFourfmSwaProg}{77.8}
\newcommand{\lFourfmSwaSurv}{178.4}
\newcommand{\lFourfmSwaLoc}{13.94}
\newcommand{\lFourfmSwaDrift}{749.3}
\newcommand{\lFourfmSwaDriftEnd}{1199}

\newcommand{\lFourfmSwaDeltaUni}{-32.7}
\newcommand{\lFourfmSwaPwDrift}{-31.9}
\newcommand{\lFourfmSwaPwDriftLo}{-91.9}
\newcommand{\lFourfmSwaPwDriftHi}{+26.0}
\newcommand{\lFourfmRobEmaUni}{68.8}
\newcommand{\lFourfmRobEmaStr}{12.5}
\newcommand{\lFourfmRobEmaProg}{81.2}
\newcommand{\lFourfmRobEmaSurv}{187.1}
\newcommand{\lFourfmRobEmaLoc}{14.56}
\newcommand{\lFourfmRobEmaDrift}{826.2}
\newcommand{\lFourfmRobEmaDriftEnd}{1361}

\newcommand{\lFourfmRobEmaDeltaUni}{-24.1}
\newcommand{\lFourfmRobEmaPwDrift}{+8.9}
\newcommand{\lFourfmRobEmaPwDriftLo}{-97.1}
\newcommand{\lFourfmRobEmaPwDriftHi}{+98.9}
\newcommand{\lFourfmRobSwaUni}{67.5}
\newcommand{\lFourfmRobSwaStr}{11.3}
\newcommand{\lFourfmRobSwaProg}{81.2}
\newcommand{\lFourfmRobSwaSurv}{186.7}
\newcommand{\lFourfmRobSwaLoc}{14.63}
\newcommand{\lFourfmRobSwaDrift}{879.3}
\newcommand{\lFourfmRobSwaDriftEnd}{1456}

\newcommand{\lFourfmRobSwaDeltaUni}{-25.7}
\newcommand{\lFourfmRobSwaPwDrift}{+71.9}

\newcommand{\lFourfmThreeHPwDrift}{-45.0}
\newcommand{\lFourfmThreeHPwDriftLo}{-137.2}
\newcommand{\lFourfmThreeHPwDriftHi}{+35.2}

\newcommand{\lFourpartyPtwoUni}{60.8}
\newcommand{\lFourpartyPtwoStr}{6.7}
\newcommand{\lFourpartyPtwoProg}{78.3}
\newcommand{\lFourpartyPtwoSurv}{179.9}
\newcommand{\lFourpartyPtwoLoc}{16.69}
\newcommand{\lFourpartyPtwoDrift}{1538.7}
\newcommand{\lFourpartyPtwoDriftEnd}{2576}

\newcommand{\lFourpartyPtwoDeltaUni}{-33.8}
\newcommand{\lFourpartyPtwoPwDrift}{+486.9}
\newcommand{\lFourpartyPtwoPwDriftLo}{+238.1}
\newcommand{\lFourpartyPtwoPwDriftHi}{+728.9}
\newcommand{\lFourusmDrUni}{33.3}
\newcommand{\lFourusmDrStr}{0.0}
\newcommand{\lFourusmDrProg}{58.5}
\newcommand{\lFourusmDrSurv}{133.1}
\newcommand{\lFourusmDrLoc}{27.77}
\newcommand{\lFourusmDrDrift}{2151.9}
\newcommand{\lFourusmDrDriftEnd}{3606}

\newcommand{\lFourusmDrDeltaUni}{-53.7}
\newcommand{\lFourusmDrPwDrift}{+1434.7}
\newcommand{\lFourusmDrPwDriftLo}{+1088.3}
\newcommand{\lFourusmDrPwDriftHi}{+1821.4}

\newcommand{\lFourmimicNowAUni}{62.5}
\newcommand{\lFourmimicNowAStr}{4.2}
\newcommand{\lFourmimicNowAProg}{80.6}
\newcommand{\lFourmimicNowASurv}{185.7}
\newcommand{\lFourmimicNowALoc}{29.27}
\newcommand{\lFourmimicNowADrift}{1272.1}
\newcommand{\lFourmimicNowADriftEnd}{2154}

\newcommand{\lFourmimicNowADeltaUni}{-31.5}
\newcommand{\lFourmimicNowAPwDrift}{+419.9}
\newcommand{\lFourmimicNowAPwDriftLo}{+177.7}
\newcommand{\lFourmimicNowAPwDriftHi}{+649.0}
\newcommand{\lFourmimicNowUni}{67.5}
\newcommand{\lFourmimicNowStr}{5.0}
\newcommand{\lFourmimicNowProg}{84.3}
\newcommand{\lFourmimicNowSurv}{193.3}
\newcommand{\lFourmimicNowLoc}{27.78}
\newcommand{\lFourmimicNowDrift}{1070.3}
\newcommand{\lFourmimicNowDriftEnd}{1865}

\newcommand{\lFourmimicNowDeltaUni}{-28.7}
\newcommand{\lFourmimicNowPwDrift}{+140.0}
\newcommand{\lFourmimicNowPwDriftLo}{-78.2}
\newcommand{\lFourmimicNowPwDriftHi}{+340.7}
\newcommand{\lFoursonicUni}{52.5}
\newcommand{\lFoursonicStr}{17.5}
\newcommand{\lFoursonicProg}{71.4}
\newcommand{\lFoursonicSurv}{162.4}
\newcommand{\lFoursonicLoc}{30.40}
\newcommand{\lFoursonicDrift}{1411.2}
\newcommand{\lFoursonicDriftEnd}{2532}

\newcommand{\lFoursonicDeltaUni}{-40.1}
\newcommand{\lFoursonicPwDrift}{+732.9}
\newcommand{\lFoursonicPwDriftLo}{+507.9}
\newcommand{\lFoursonicPwDriftHi}{+968.9}
\newcommand{\lFourppoTenHUni}{32.5}
\newcommand{\lFourppoTenHStr}{0.0}
\newcommand{\lFourppoTenHProg}{54.3}
\newcommand{\lFourppoTenHSurv}{124.4}
\newcommand{\lFourppoTenHLoc}{34.93}
\newcommand{\lFourppoTenHDrift}{1152.8}
\newcommand{\lFourppoTenHDriftEnd}{2105}

\newcommand{\lFourppoTenHDeltaUni}{-49.9}

\newcommand{\lFoursmOffPropUni}{57.5}
\newcommand{\lFoursmOffPropStr}{0.0}
\newcommand{\lFoursmOffPropProg}{--}
\newcommand{\lFoursmOffPropSurv}{--}
\newcommand{\lFoursmOffPropLoc}{41.21}
\newcommand{\lFoursmOffPropDrift}{1730.5}
\newcommand{\lFoursmOffPropDriftEnd}{--}

\newcommand{\lFoursmOffPropDeltaUni}{-33.7}
\newcommand{\lFoursmOffPropPwDrift}{--}

\newcommand{\lFoursmOffPrivUni}{57.5}
\newcommand{\lFoursmOffPrivStr}{0.0}
\newcommand{\lFoursmOffPrivProg}{--}
\newcommand{\lFoursmOffPrivSurv}{--}
\newcommand{\lFoursmOffPrivLoc}{39.12}
\newcommand{\lFoursmOffPrivDrift}{1564.6}
\newcommand{\lFoursmOffPrivDriftEnd}{--}

\newcommand{\lFoursmOffPrivDeltaUni}{-33.5}
\newcommand{\lFoursmOffPrivPwDrift}{--}

\newcommand{\lFoursmSpeedrunUni}{23.8}
\newcommand{\lFoursmSpeedrunStr}{2.5}
\newcommand{\lFoursmSpeedrunProg}{--}
\newcommand{\lFoursmSpeedrunSurv}{--}
\newcommand{\lFoursmSpeedrunLoc}{28.56}
\newcommand{\lFoursmSpeedrunDrift}{667.9}
\newcommand{\lFoursmSpeedrunDriftEnd}{--}

\newcommand{\lFoursmSpeedrunDeltaUni}{-58.8}
\newcommand{\lFoursmSpeedrunPwDrift}{--}

\newcommand{\mdfmEmaLoco}{97.5}
\newcommand{\mdfmEmaMani}{99.3}
\newcommand{\mdfmEmaDance}{95.0}
\newcommand{\mdfmEmaGround}{33.9}
\newcommand{\mdfmEmaGroundStr}{8.9}
\newcommand{\mdfmEmaMacUni}{81.4}
\newcommand{\mdfmEmaMacStr}{48.9}

\newcommand{\mdfmEmaAllStr}{53.4}
\newcommand{\mdfmEmaLoc}{16.64}
\newcommand{\mdfmEmaDrift}{250.3}
\newcommand{\mdfmEmaJerk}{122.0}

\newcommand{\mdfmSwaLoco}{97.5}
\newcommand{\mdfmSwaMani}{99.3}
\newcommand{\mdfmSwaDance}{95.0}
\newcommand{\mdfmSwaGround}{36.7}

\newcommand{\mdfmSwaMacUni}{82.1}
\newcommand{\mdfmSwaMacStr}{49.8}

\newcommand{\mdfmSwaLoc}{16.79}
\newcommand{\mdfmSwaDrift}{266.0}
\newcommand{\mdfmSwaJerk}{122.7}
\newcommand{\mdfmSwaPwDrift}{+14.8}
\newcommand{\mdfmSwaPwDriftLo}{+3.9}
\newcommand{\mdfmSwaPwDriftHi}{+28.1}
\newcommand{\mdfmRobEmaLoco}{100.0}
\newcommand{\mdfmRobEmaMani}{97.9}
\newcommand{\mdfmRobEmaDance}{93.8}
\newcommand{\mdfmRobEmaGround}{35.8}

\newcommand{\mdfmRobEmaMacUni}{81.9}
\newcommand{\mdfmRobEmaMacStr}{47.8}

\newcommand{\mdfmRobEmaLoc}{16.57}
\newcommand{\mdfmRobEmaDrift}{246.6}
\newcommand{\mdfmRobEmaJerk}{118.5}
\newcommand{\mdfmRobEmaPwDrift}{-1.1}
\newcommand{\mdfmRobEmaPwDriftLo}{-13.8}
\newcommand{\mdfmRobEmaPwDriftHi}{+11.0}
\newcommand{\mdfmRobSwaLoco}{100.0}
\newcommand{\mdfmRobSwaMani}{97.9}
\newcommand{\mdfmRobSwaDance}{93.8}
\newcommand{\mdfmRobSwaGround}{37.5}

\newcommand{\mdfmRobSwaMacUni}{82.3}
\newcommand{\mdfmRobSwaMacStr}{48.5}

\newcommand{\mdfmRobSwaLoc}{16.67}
\newcommand{\mdfmRobSwaDrift}{251.6}
\newcommand{\mdfmRobSwaJerk}{119.4}
\newcommand{\mdfmRobSwaPwDrift}{+4.8}

\newcommand{\mdfmThreeHPwDrift}{-15.1}
\newcommand{\mdfmThreeHPwDriftLo}{-28.9}
\newcommand{\mdfmThreeHPwDriftHi}{-2.2}

\newcommand{\mdpartyPtwoLoco}{99.6}
\newcommand{\mdpartyPtwoMani}{100.0}
\newcommand{\mdpartyPtwoDance}{91.7}
\newcommand{\mdpartyPtwoGround}{85.6}
\newcommand{\mdpartyPtwoGroundStr}{16.1}
\newcommand{\mdpartyPtwoMacUni}{94.2}
\newcommand{\mdpartyPtwoMacStr}{50.0}

\newcommand{\mdpartyPtwoAllStr}{55.1}
\newcommand{\mdpartyPtwoLoc}{17.26}
\newcommand{\mdpartyPtwoDrift}{1007.6}
\newcommand{\mdpartyPtwoJerk}{134.3}
\newcommand{\mdpartyPtwoPwDrift}{+526.0}
\newcommand{\mdpartyPtwoPwDriftLo}{+403.7}
\newcommand{\mdpartyPtwoPwDriftHi}{+665.2}
\newcommand{\mdusmDrLoco}{94.6}
\newcommand{\mdusmDrMani}{100.0}
\newcommand{\mdusmDrDance}{83.3}
\newcommand{\mdusmDrGround}{26.1}

\newcommand{\mdusmDrMacUni}{76.0}
\newcommand{\mdusmDrMacStr}{34.3}

\newcommand{\mdusmDrLoc}{30.63}
\newcommand{\mdusmDrDrift}{644.9}
\newcommand{\mdusmDrJerk}{121.6}
\newcommand{\mdusmDrPwDrift}{+436.6}
\newcommand{\mdusmDrPwDriftLo}{+353.6}
\newcommand{\mdusmDrPwDriftHi}{+524.7}

\newcommand{\mdmimicNowALoco}{100.0}
\newcommand{\mdmimicNowAMani}{100.0}
\newcommand{\mdmimicNowADance}{95.0}
\newcommand{\mdmimicNowAGround}{55.6}

\newcommand{\mdmimicNowAMacUni}{87.6}
\newcommand{\mdmimicNowAMacStr}{42.7}

\newcommand{\mdmimicNowALoc}{31.02}
\newcommand{\mdmimicNowADrift}{468.8}
\newcommand{\mdmimicNowAJerk}{122.2}
\newcommand{\mdmimicNowAPwDrift}{+284.9}
\newcommand{\mdmimicNowAPwDriftLo}{+191.5}
\newcommand{\mdmimicNowAPwDriftHi}{+403.2}
\newcommand{\mdmimicNowLoco}{100.0}
\newcommand{\mdmimicNowMani}{100.0}
\newcommand{\mdmimicNowDance}{92.5}
\newcommand{\mdmimicNowGround}{66.7}

\newcommand{\mdmimicNowMacUni}{89.8}
\newcommand{\mdmimicNowMacStr}{44.6}

\newcommand{\mdmimicNowLoc}{27.86}
\newcommand{\mdmimicNowDrift}{540.0}
\newcommand{\mdmimicNowJerk}{117.5}
\newcommand{\mdmimicNowPwDrift}{+280.2}
\newcommand{\mdmimicNowPwDriftLo}{+152.5}
\newcommand{\mdmimicNowPwDriftHi}{+455.5}
\newcommand{\mdsonicLoco}{100.0}
\newcommand{\mdsonicMani}{100.0}
\newcommand{\mdsonicDance}{97.5}
\newcommand{\mdsonicGround}{43.3}

\newcommand{\mdsonicMacUni}{85.2}
\newcommand{\mdsonicMacStr}{43.5}

\newcommand{\mdsonicLoc}{33.63}
\newcommand{\mdsonicDrift}{410.3}
\newcommand{\mdsonicJerk}{112.7}
\newcommand{\mdsonicPwDrift}{+166.3}
\newcommand{\mdsonicPwDriftLo}{+95.4}
\newcommand{\mdsonicPwDriftHi}{+255.9}
\newcommand{\mdppoTenHLoco}{97.5}
\newcommand{\mdppoTenHMani}{95.8}
\newcommand{\mdppoTenHDance}{77.5}
\newcommand{\mdppoTenHGround}{0.0}

\newcommand{\mdppoTenHMacUni}{67.7}
\newcommand{\mdppoTenHMacStr}{27.4}

\newcommand{\mdppoTenHLoc}{30.71}
\newcommand{\mdppoTenHDrift}{508.6}
\newcommand{\mdppoTenHJerk}{246.8}

\newcommand{\mdsmOffPropLoco}{100.0}
\newcommand{\mdsmOffPropMani}{100.0}
\newcommand{\mdsmOffPropDance}{93.8}
\newcommand{\mdsmOffPropGround}{25.8}

\newcommand{\mdsmOffPropMacUni}{79.9}
\newcommand{\mdsmOffPropMacStr}{43.9}

\newcommand{\mdsmOffPropLoc}{42.30}
\newcommand{\mdsmOffPropDrift}{524.2}
\newcommand{\mdsmOffPropJerk}{120.7}
\newcommand{\mdsmOffPropPwDrift}{--}

\newcommand{\mdsmOffPrivLoco}{100.0}
\newcommand{\mdsmOffPrivMani}{100.0}
\newcommand{\mdsmOffPrivDance}{95.0}
\newcommand{\mdsmOffPrivGround}{25.0}

\newcommand{\mdsmOffPrivMacUni}{80.0}
\newcommand{\mdsmOffPrivMacStr}{39.3}

\newcommand{\mdsmOffPrivLoc}{38.10}
\newcommand{\mdsmOffPrivDrift}{608.1}
\newcommand{\mdsmOffPrivJerk}{123.7}
\newcommand{\mdsmOffPrivPwDrift}{--}

\newcommand{\mdsmSpeedrunLoco}{90.0}
\newcommand{\mdsmSpeedrunMani}{99.0}
\newcommand{\mdsmSpeedrunDance}{73.8}
\newcommand{\mdsmSpeedrunGround}{19.2}

\newcommand{\mdsmSpeedrunMacUni}{70.5}
\newcommand{\mdsmSpeedrunMacStr}{41.6}

\newcommand{\mdsmSpeedrunLoc}{31.19}
\newcommand{\mdsmSpeedrunDrift}{330.3}
\newcommand{\mdsmSpeedrunJerk}{127.6}
\newcommand{\mdsmSpeedrunPwDrift}{--}

\newcommand{\mdFmVsPartyDriftRatio}{4.03}
\newcommand{\rFiveUpd}{206{,}692}
\newcommand{\rFiveUpdLo}{204{,}728}
\newcommand{\rFiveUpdHi}{208{,}655}
\newcommand{\rFiveWallTotal}{3.06}
\newcommand{\rFiveWallTrain}{3.00}
\newcommand{\rFiveVram}{27.10}
\newcommand{\rFiveFpsK}{58.79}
\newcommand{\rFiveUps}{19.14}
\newcommand{\rFiveEmaCleanUni}{99.95}
\newcommand{\rFiveEmaCleanStr}{94.71}
\newcommand{\rFiveEmaCleanLoc}{8.53}
\newcommand{\rFiveEmaCleanDrift}{59.1}
\newcommand{\rFiveEmaLafUniPct}{92.31}
\newcommand{\rFiveEmaLafStrPct}{62.10}

\newcommand{\rFiveEmaLafLoc}{15.41}
\newcommand{\rFiveEmaLafDrift}{231.6}
\newcommand{\rFiveEmaCfiveLoc}{10.16}
\newcommand{\rFiveSwaCleanUni}{99.95}
\newcommand{\rFiveSwaCleanStr}{94.75}
\newcommand{\rFiveSwaCleanLoc}{8.58}
\newcommand{\rFiveSwaCleanDrift}{59.0}
\newcommand{\rFiveSwaLafUniPct}{92.38}
\newcommand{\rFiveSwaLafStrPct}{61.72}

\newcommand{\rFiveSwaLafLoc}{15.46}
\newcommand{\rFiveSwaLafDrift}{232.5}
\newcommand{\rFiveSwaCfiveLoc}{10.20}

\newcommand{\rFiveCpuEmaLo}{1.58}
\newcommand{\rFiveCpuEmaHi}{1.92}
\newcommand{\rFiveCpuSwaLo}{1.28}
\newcommand{\rFiveCpuSwaHi}{1.38}
\newcommand{\rFiveGateOne}{1.19{\times}10^{-6}}
\newcommand{\rFourCleanWall}{1.57}
\newcommand{\rFourCleanTrain}{1.50}
\newcommand{\rFourCleanUpd}{61{,}241}
\newcommand{\rFourCleanVram}{19.24}
\newcommand{\rFourCleanFpsK}{34.83}
\newcommand{\rFourCleanUps}{11.34}
\newcommand{\rFourCleanGateOne}{1.49{\times}10^{-6}}
\newcommand{\rFourCleanUni}{99.89}
\newcommand{\rFourCleanStr}{92.99}
\newcommand{\rFourCleanLoc}{9.70}
\newcommand{\rFourCleanDrift}{76.6}
\newcommand{\rFourCleanLafUniCnt}{776.7}
\newcommand{\rFourCleanLafUniPct}{90.10}

\newcommand{\rFourCleanLafStrPct}{54.29}
\newcommand{\rFourCleanLafLoc}{17.55}
\newcommand{\rFourCleanLafDrift}{278.7}

\newcommand{\ppoAvgFpsK}{131.7}
\newcommand{\ppoTotStepsB}{4.74}
\newcommand{\rtxHtwoVram}{94.45}
\newcommand{\rtxSteadyVram}{17.54}
\newcommand{\rtxLadderVram}{18.35}

\newcommand{\rtxUvaMotionGib}{0.082}
\newcommand{\rtxWallH}{5.27}
\newcommand{\rtxFpsK}{43.85}
\newcommand{\rtxUps}{14.28}
\newcommand{\rtxUpdFull}{267{,}840}
\newcommand{\rtxDevStrict}{96.05}

\newcommand{\rtxDevMpjpe}{7.19}

\newcommand{\rtxLafanStrictPct}{62.06}

\newcommand{\rtxLafanMpjpe}{12.59}

\newcommand{\hwFourZeroBigWall}{4.32}
\newcommand{\hwFourZeroBigVram}{41.18}
\newcommand{\hwFourZeroBigFpsUps}{$54.43\text{k} / 17.72$}
\newcommand{\hwFourZeroBigDevStrict}{96.54}
\newcommand{\hwFourZeroBigDevSm}{99.70}
\newcommand{\hwFourZeroBigDevMpjpe}{7.15}
\newcommand{\hwFourZeroBigLafanStrict}{66.24}
\newcommand{\hwFourZeroBigLafanSm}{92.11}
\newcommand{\hwFourZeroBigLafanMpjpe}{13.64}

\newcommand{\hwLFourZeroSWall}{4.62}
\newcommand{\hwLFourZeroSVram}{41.29}
\newcommand{\hwLFourZeroSFpsUps}{$51.10\text{k} / 16.64$}
\newcommand{\hwLFourZeroSDevStrict}{96.54}
\newcommand{\hwLFourZeroSDevSm}{99.80}
\newcommand{\hwLFourZeroSDevMpjpe}{7.14}
\newcommand{\hwLFourZeroSLafanStrict}{65.08}
\newcommand{\hwLFourZeroSLafanSm}{91.65}
\newcommand{\hwLFourZeroSLafanMpjpe}{13.66}

\newcommand{\splitTwoGStepMs}{22.27}
\newcommand{\torchEnvOverheadPct}{0.365}

\newcommand{\kernelsDropPct}{83.7}
\newcommand{\ddGtTenDropPct}{11.65}

\newcommand{\ddLtFiveDropPct}{0.10}
\newcommand{\simDtwoActDropPct}{31.01}
\newcommand{\simDtwoTauDropPct}{27.77}

\newcommand{\cwFullRuns}{20}

\newcommand{\cwPureTrainH}{18.0}
\newcommand{\cwContainerH}{21.6}
\newcommand{\cwLegFlatWmDrift}{76.6}
\newcommand{\cwLegFlatMfDrift}{87.0}
\newcommand{\cwFlatMfUni}{100.0}
\newcommand{\cwFlatMfUniHr}{0.0}
\newcommand{\cwFlatMfStr}{100.0}
\newcommand{\cwFlatMfStrHr}{0.0}
\newcommand{\cwFlatMfLoc}{5.78}
\newcommand{\cwFlatMfLocHr}{0.02}
\newcommand{\cwFlatMfDrift}{57.8}
\newcommand{\cwFlatMfDriftHr}{2.1}
\newcommand{\cwFlatMfSc}{0.251}
\newcommand{\cwFlatWmUni}{100.0}
\newcommand{\cwFlatWmUniHr}{0.0}
\newcommand{\cwFlatWmStr}{96.9}
\newcommand{\cwFlatWmStrHr}{3.1}
\newcommand{\cwFlatWmLoc}{7.75}
\newcommand{\cwFlatWmLocHr}{0.07}
\newcommand{\cwFlatWmDrift}{96.7}
\newcommand{\cwFlatWmDriftHr}{4.0}
\newcommand{\cwFlatWmSc}{0.196}
\newcommand{\cwFlatWmMse}{0.0804}
\newcommand{\cwFlatWmCos}{0.846}
\newcommand{\cwTerrMfUni}{83.3}
\newcommand{\cwTerrMfUniHr}{2.8}
\newcommand{\cwTerrMfStr}{75.0}
\newcommand{\cwTerrMfStrHr}{2.8}
\newcommand{\cwTerrMfLoc}{8.30}
\newcommand{\cwTerrMfLocHr}{0.12}
\newcommand{\cwTerrMfDrift}{72.6}
\newcommand{\cwTerrMfDriftHr}{2.1}
\newcommand{\cwTerrMfSc}{0.221}
\newcommand{\cwTerrWmUni}{65.3}
\newcommand{\cwTerrWmUniHr}{6.9}
\newcommand{\cwTerrWmStr}{44.4}
\newcommand{\cwTerrWmStrHr}{2.8}
\newcommand{\cwTerrWmLoc}{12.26}
\newcommand{\cwTerrWmLocHr}{0.23}
\newcommand{\cwTerrWmDrift}{103.5}
\newcommand{\cwTerrWmDriftHr}{6.1}
\newcommand{\cwTerrWmSc}{0.087}
\newcommand{\cwTerrWmMseX}{2.73}
\newcommand{\cwTerrWmVzPct}{39.7}

\newcommand{\cwTerrEdgeMfStr}{90.6}
\newcommand{\cwTerrEdgeMfDrift}{32.7}

\newcommand{\cwTerrEdgeWmStr}{50.0}
\newcommand{\cwTerrEdgeWmDrift}{63.9}
\newcommand{\cwTerrNovMfUni}{61.5}

\newcommand{\cwTerrNovMfDrift}{97.0}
\newcommand{\cwTerrNovMfSurv}{89.9}
\newcommand{\cwTerrNovWmUni}{46.2}

\newcommand{\cwTerrNovWmDrift}{137.9}
\newcommand{\cwTerrNovWmSurv}{69.8}
\newcommand{\cwMcMfUni}{70.8}
\newcommand{\cwMcMfUniHr}{4.2}
\newcommand{\cwMcMfStr}{37.5}
\newcommand{\cwMcMfStrHr}{4.2}
\newcommand{\cwMcMfLoc}{18.90}
\newcommand{\cwMcMfLocHr}{0.71}
\newcommand{\cwMcMfDrift}{161.9}
\newcommand{\cwMcMfDriftHr}{11.0}

\newcommand{\cwMcMfSc}{0.286}

\newcommand{\cwMcWmUni}{12.5}
\newcommand{\cwMcWmUniHr}{4.2}
\newcommand{\cwMcWmStr}{0.0}
\newcommand{\cwMcWmStrHr}{0.0}
\newcommand{\cwMcWmLoc}{47.88}
\newcommand{\cwMcWmLocHr}{3.31}
\newcommand{\cwMcWmDrift}{271.3}
\newcommand{\cwMcWmDriftHr}{42.4}

\newcommand{\cwMcWmSc}{0.320}

\newcommand{\cwMcWmMseX}{3.77}
\newcommand{\cwUnobsMfUni}{100.0}
\newcommand{\cwUnobsMfUniHr}{0.0}
\newcommand{\cwUnobsMfStr}{53.1}
\newcommand{\cwUnobsMfStrHr}{3.1}
\newcommand{\cwUnobsMfLoc}{11.87}
\newcommand{\cwUnobsMfLocHr}{0.02}
\newcommand{\cwUnobsMfDrift}{602.8}
\newcommand{\cwUnobsMfDriftHr}{6.6}
\newcommand{\cwUnobsMfSc}{0.218}
\newcommand{\cwUnobsWmUni}{64.1}
\newcommand{\cwUnobsWmUniHr}{1.6}
\newcommand{\cwUnobsWmStr}{7.8}
\newcommand{\cwUnobsWmStrHr}{1.6}
\newcommand{\cwUnobsWmLoc}{25.75}
\newcommand{\cwUnobsWmLocHr}{0.16}
\newcommand{\cwUnobsWmDrift}{888.8}
\newcommand{\cwUnobsWmDriftHr}{9.6}
\newcommand{\cwUnobsWmSc}{0.194}
\newcommand{\cwUnobsWmMseX}{5.59}
\newcommand{\cwUnobsWmAhUni}{37.5}
\newcommand{\cwUnobsWmAhStr}{3.1}
\newcommand{\cwNdMfUni}{100.0}
\newcommand{\cwNdMfUniHr}{0.0}
\newcommand{\cwNdMfStr}{100.0}
\newcommand{\cwNdMfStrHr}{0.0}
\newcommand{\cwNdMfLoc}{8.10}
\newcommand{\cwNdMfLocHr}{0.02}
\newcommand{\cwNdMfDrift}{513.3}
\newcommand{\cwNdMfDriftHr}{1.8}
\newcommand{\cwNdMfSc}{0.239}
\newcommand{\cwNdWmUni}{75.0}
\newcommand{\cwNdWmUniHr}{6.3}
\newcommand{\cwNdWmStr}{17.2}
\newcommand{\cwNdWmStrHr}{1.6}
\newcommand{\cwNdWmLoc}{21.43}
\newcommand{\cwNdWmLocHr}{0.46}
\newcommand{\cwNdWmDrift}{1119.6}
\newcommand{\cwNdWmDriftHr}{42.7}
\newcommand{\cwNdWmSc}{0.200}
\newcommand{\cwNdWmMseX}{4.19}
\newcommand{\cwLiveFlatStr}{100.0}
\newcommand{\cwLiveFlatDrift}{51.2}
\newcommand{\cwLiveTerrStr}{75.0}
\newcommand{\cwLiveMcStr}{37.5}
\newcommand{\cwLiveUnobsStr}{48.4}
\newcommand{\cwLiveNdStr}{98.4}
\newcommand{\cwUngFlatStr}{96.9}
\newcommand{\cwUngTerrStr}{43.1}
\newcommand{\cwUngMcUni}{33.3}
\newcommand{\cwUngMcStr}{16.7}
\newcommand{\cwUngUnobsStr}{10.9}
\newcommand{\cwUngNdStr}{18.8}
\newcommand{\optCtrlUps}{51.06}
\newcommand{\optCtrlUpsSd}{0.19}
\newcommand{\optVarUps}{60.61}
\newcommand{\optVarUpsSd}{0.08}
\newcommand{\optUpsRatio}{1.187}
\newcommand{\optCtrlKfps}{156.85}
\newcommand{\optVarKfps}{186.20}
\newcommand{\optCtrlVram}{95.21}
\newcommand{\optVarVram}{68.12}
\newcommand{\optVramDrop}{27.09}
\newcommand{\optVramDropPct}{28.45}
\newcommand{\optCtrlReplayGib}{44.71}
\newcommand{\optVarReplayGib}{18.79}
\newcommand{\optReplayRatio}{2.38}
\newcommand{\optCtrlFullUni}{99.899}
\newcommand{\optVarFullUni}{99.918}
\newcommand{\optCtrlFullStr}{96.581}
\newcommand{\optCtrlFullStrSd}{0.032}
\newcommand{\optVarFullStr}{96.634}
\newcommand{\optVarFullStrSd}{0.081}
\newcommand{\optPairFullStrPp}{0.053}
\newcommand{\optPairFullStrSd}{0.052}
\newcommand{\optCtrlFullLtrans}{9.524}
\newcommand{\optVarFullLtrans}{9.469}
\newcommand{\optPairFullLtransMm}{-0.055}
\newcommand{\optCtrlFullRthreeD}{59.113}
\newcommand{\optVarFullRthreeD}{58.195}
\newcommand{\optPairFullRthreeDMm}{-0.92}

\newcommand{\optCtrlLafStr}{63.92}
\newcommand{\optVarLafStr}{64.04}
\newcommand{\optPairLafStrPp}{+0.12}
\newcommand{\optCtrlLafLoc}{15.87}
\newcommand{\optVarLafLoc}{16.24}
\newcommand{\optPairLafLocMm}{0.37}

\newcommand{\optCtrlLafRthreeD}{193.73}
\newcommand{\optVarLafRthreeD}{192.28}
\newcommand{\optPairLafRthreeDMm}{-1.45}
\newcommand{\optCtrlLafFortyUni}{58.33}
\newcommand{\optVarLafFortyUni}{54.17}
\newcommand{\optPairLafFortyUniPp}{4.17}
\newcommand{\optPairLafFortyUniSd}{10.10}

\newcommand{\optCtrlMdRthreeD}{274.5}
\newcommand{\optVarMdRthreeD}{304.4}
\newcommand{\optPairMdRthreeDMm}{29.9}
\newcommand{\optPairMdRthreeDSd}{21.5}

\newcommand{\realTotalRuns}{40}
\newcommand{\realCompleteRuns}{40}
\newcommand{\realMotionCount}{10}
\newcommand{\realTotalFrames}{24{,}500}

\newcommand{\realTotalSec}{490}
\newcommand{\realMotionSec}{430}
\newcommand{\realSettleSec}{60}
\newcommand{\realInfMeanMs}{2.65}
\newcommand{\realInfPfiveZeroMs}{2.61}

\newcommand{\realInfPnineNineMs}{3.29}
\newcommand{\realInfMaxMs}{9.50}
\newcommand{\realTenSwaN}{15}
\newcommand{\realTenSwaMFrames}{8{,}000}
\newcommand{\realTenSwaQrmse}{4.095}
\newcommand{\realTenSwaLegs}{5.589}
\newcommand{\realTenSwaArms}{2.588}
\newcommand{\realTenSwaRp}{1.176}
\newcommand{\realTenSwaAcc}{130.4}
\newcommand{\realTenSwaPdFiveTen}{10.20}
\newcommand{\realTenSwaPdGtTen}{2.63}
\newcommand{\realTenEmaN}{15}
\newcommand{\realTenEmaMFrames}{8{,}000}
\newcommand{\realTenEmaQrmse}{4.333}
\newcommand{\realTenEmaLegs}{5.876}
\newcommand{\realTenEmaArms}{2.814}
\newcommand{\realTenEmaRp}{1.191}
\newcommand{\realTenEmaAcc}{98.1}
\newcommand{\realTenEmaPdFiveTen}{6.44}
\newcommand{\realTenEmaPdGtTen}{1.73}
\newcommand{\realTenQrmseDelta}{+0.238}
\newcommand{\realTenQrmseCiLo}{+0.144}
\newcommand{\realTenQrmseCiHi}{+0.330}
\newcommand{\realTenAccDropPct}{24.8}
\newcommand{\realTenPdFiveTenDropPct}{36.9}

\newcommand{\realFiveSwaN}{7}
\newcommand{\realFiveSwaMFrames}{4{,}000}
\newcommand{\realFiveSwaQrmse}{3.875}
\newcommand{\realFiveSwaLegs}{5.376}
\newcommand{\realFiveSwaArms}{2.307}
\newcommand{\realFiveSwaRp}{1.095}
\newcommand{\realFiveSwaAcc}{117.8}
\newcommand{\realFiveSwaPdFiveTen}{6.44}
\newcommand{\realFiveSwaPdGtTen}{2.24}
\newcommand{\realFiveEmaN}{8}
\newcommand{\realFiveEmaMFrames}{4{,}500}
\newcommand{\realFiveEmaQrmse}{4.124}
\newcommand{\realFiveEmaLegs}{5.722}
\newcommand{\realFiveEmaArms}{2.484}
\newcommand{\realFiveEmaRp}{1.102}
\newcommand{\realFiveEmaAcc}{88.0}
\newcommand{\realFiveEmaPdFiveTen}{3.38}
\newcommand{\realFiveEmaPdGtTen}{1.41}
\newcommand{\realFiveHpN}{10}
\newcommand{\realFiveHpMFrames}{5{,}500}
\newcommand{\realFiveHpQrmse}{4.368}
\newcommand{\realFiveHpLegs}{6.169}
\newcommand{\realFiveHpArms}{2.407}
\newcommand{\realFiveHpRp}{1.172}
\newcommand{\realFiveHpAcc}{135.7}
\newcommand{\realFiveHpPdFiveTen}{7.01}
\newcommand{\realFiveHpPdGtTen}{3.05}
\newcommand{\realSixAxSwaFullPct}{10.06}
\newcommand{\realSixAxEmaFullPct}{7.51}
\newcommand{\realSixAxHpFullPct}{0.05}
\newcommand{\realSixAxHpFullN}{3}
\newcommand{\realSixAxSwaSharedPct}{7.85}
\newcommand{\realSixAxEmaSharedPct}{5.57}
\newcommand{\realSixAxHpSharedPct}{0.04}
\newcommand{\realFeatQrmse}{3.38}
\newcommand{\realFeatRp}{1.07}
\newcommand{\realTenSwaSsRealQrmse}{4.039}
\newcommand{\realTenSwaSsRealRp}{1.184}
\newcommand{\realTenSwaSimFifteenQrmse}{3.730}
\newcommand{\realTenSwaSimTwentyQrmse}{3.913}
\newcommand{\realTenSwaSimFifteenRp}{0.906}
\newcommand{\realTenSwaSimTwentyRp}{1.017}
\newcommand{\realTenSwaGapFifteenQrmse}{+0.309}
\newcommand{\realTenSwaGapTwentyQrmse}{+0.127}
\newcommand{\realTenEmaSsRealQrmse}{4.295}
\newcommand{\realTenEmaSsRealRp}{1.201}
\newcommand{\realTenEmaSimFifteenQrmse}{3.889}
\newcommand{\realTenEmaSimTwentyQrmse}{3.983}
\newcommand{\realTenEmaSimFifteenRp}{0.942}
\newcommand{\realTenEmaSimTwentyRp}{0.980}
\newcommand{\realTenEmaGapFifteenQrmse}{+0.406}
\newcommand{\realTenEmaGapTwentyQrmse}{+0.312}
\newcommand{\realFiveSwaSsRealQrmse}{3.919}
\newcommand{\realFiveSwaSsRealRp}{1.097}
\newcommand{\realFiveSwaSimFifteenQrmse}{3.609}
\newcommand{\realFiveSwaSimTwentyQrmse}{3.801}
\newcommand{\realFiveSwaSimFifteenRp}{0.945}
\newcommand{\realFiveSwaSimTwentyRp}{1.129}
\newcommand{\realFiveSwaGapFifteenQrmse}{+0.310}
\newcommand{\realFiveSwaGapTwentyQrmse}{+0.118}
\newcommand{\realFiveEmaSsRealQrmse}{4.161}
\newcommand{\realFiveEmaSsRealRp}{1.105}
\newcommand{\realFiveEmaSimFifteenQrmse}{3.890}
\newcommand{\realFiveEmaSimTwentyQrmse}{4.007}
\newcommand{\realFiveEmaSimFifteenRp}{0.978}
\newcommand{\realFiveEmaSimTwentyRp}{1.019}
\newcommand{\realFiveEmaGapFifteenQrmse}{+0.271}
\newcommand{\realFiveEmaGapTwentyQrmse}{+0.154}
\newcommand{\realFiveHpSsRealQrmse}{4.398}
\newcommand{\realFiveHpSsRealRp}{1.178}
\newcommand{\realFiveHpSimFifteenQrmse}{3.739}
\newcommand{\realFiveHpSimTwentyQrmse}{3.921}
\newcommand{\realFiveHpSimFifteenRp}{0.863}
\newcommand{\realFiveHpSimTwentyRp}{0.935}
\newcommand{\realFiveHpGapFifteenQrmse}{+0.659}
\newcommand{\realFiveHpGapTwentyQrmse}{+0.477}

\newcommand{\pdfauthorstr}{Zhanxiang Cao, Simiao Wang, Mingrui Yu, Jiaxi Huang, Liangyu Qin, Xiaofan Li, Tianyue Zhan, Haoyang Li, Liyun Yan, Yang Zhang, Keqi Zhu, Yizhi Chen, Shengcheng Fu, Chuxuan Huang, Jiangwei Zhong, Qiao Sun, Chen Zhang, Hanqing Cui, Yufei Jia, Yue Gao}
\newcommand{\pdfkeywordsstr}{Humanoid Whole-Body Control, Off-Policy Reinforcement Learning, Algorithm-System Co-Design, Perceptive Terrain Locomotion, Sim-to-Real Transfer}

\hypersetup{
  colorlinks=true,
  citecolor=fbNavy,
  linkcolor=fbNavy,
  urlcolor=fbCyan,
  pdfauthor={\pdfauthorstr},
  pdftitle={\papertitle},
  pdfsubject={RL2 Lab Preprint},
  pdfkeywords={\pdfkeywordsstr}
}

\providecommand{\IEEEPARstart}[2]{#1#2}

\algrenewcommand\algorithmiccomment[1]{\hfill{\footnotesize\color{fbInkSub}\(\triangleright\) #1}}

\makeatletter
\newcommand{\fm@tikztenpt}{%
  \def\tiny{\@setfontsize\tiny\@vpt\@vipt}%
  \def\scriptsize{\@setfontsize\scriptsize\@viipt\@viiipt}%
  \def\footnotesize{\@setfontsize\footnotesize\@viiipt{9.5}}%
  \def\small{\@setfontsize\small\@ixpt{11}}%
  \def\normalsize{\@setfontsize\normalsize\@xpt\@xiipt}%
}
\tikzset{fbfig/.prefix code={\fm@tikztenpt}}

\newsavebox{\fm@tblbox}
\let\fm@origtabular\tabular
\let\fm@endorigtabular\endtabular
\newcommand{\fm@enableautofittabular}{%
  \renewenvironment{tabular}[2][c]{%
    \setbox\fm@tblbox\hbox\bgroup\color@begingroup
    \fm@origtabular[##1]{##2}%
  }{%
    \fm@endorigtabular
    \color@endgroup\egroup
    \ifdim\wd\fm@tblbox>\textwidth
      \resizebox{\textwidth}{!}{\usebox{\fm@tblbox}}%
    \else
      \usebox{\fm@tblbox}%
    \fi
  }%
  \renewenvironment{tabular*}[3][c]{%
    \ifdim\tabcolsep<1.5pt \setlength{\tabcolsep}{2.4pt}\fi
    \setbox\fm@tblbox\hbox\bgroup\color@begingroup
    \fm@origtabular[##1]{##3}%
  }{%
    \fm@endorigtabular
    \color@endgroup\egroup
    \ifdim\wd\fm@tblbox>\textwidth
      \resizebox{\textwidth}{!}{\usebox{\fm@tblbox}}%
    \else
      \usebox{\fm@tblbox}%
    \fi
  }%
}

\renewenvironment{figure*}[1][t]{\@float{figure}[t]}{\end@float}

\renewenvironment{table*}[1][t]{\@float{table}[t]\fm@enableautofittabular}{\end@float}

\newsavebox{\fm@absbox}
\renewenvironment{abstract}{%
  \begin{lrbox}{\fm@absbox}%
  \begin{minipage}{\dimexpr\textwidth-22pt\relax}%
  \let\boldmath\relax
  \small
  \setlength{\parskip}{0pt}%
  {\centering\normalsize\bfseries\color{fbInk}Abstract\par}%
  \vspace{0.35em}%
  \noindent\ignorespaces
}{%
  \end{minipage}%
  \end{lrbox}%
  \begin{center}
  \begin{tikzpicture}
    \node[
      fill=fbWash,
      draw=fbGrayLight,
      line width=0.5pt,
      rounded corners=3pt,
      inner xsep=10pt,
      inner ysep=8pt
    ] {\usebox{\fm@absbox}};
  \end{tikzpicture}
  \end{center}
}
\makeatother

\begin{document}

% Page 1 uses official RL^2 Lab branding header; subsequent pages use plain page numbers
\thispagestyle{labfirst}

% Title, 20 authors, 12 official affiliations, notes, and project URL
\vspace*{-0.55em}
\begin{center}
  {\Large\bfseries \methodname: Fast and Precise General Humanoid\\[3pt]
  Motion Tracking with Model-Free RL\par}
  \vspace{0.75em}
  {\normalsize
    Zhanxiang~Cao$^{1,2,*}$, Simiao~Wang$^{3,*}$, Mingrui~Yu$^{4,*}$, Jiaxi~Huang$^{5}$, Liangyu~Qin$^{6}$,\\[1.5pt]
    Xiaofan~Li$^{7}$, Tianyue~Zhan$^{1,2}$, Haoyang~Li$^{1,2}$, Liyun~Yan$^{1,2}$, Yang~Zhang$^{1}$,\\[1.5pt]
    Keqi~Zhu$^{5,2}$, Yizhi~Chen$^{8,2}$, Shengcheng~Fu$^{8,2}$, Chuxuan~Huang$^{9,2}$, Jiangwei~Zhong$^{10}$,\\[1.5pt]
    Qiao~Sun$^{10}$, Chen~Zhang$^{10}$, Hanqing~Cui$^{11,\dagger}$, Yufei~Jia$^{12,\dagger}$, and Yue~Gao$^{1,2,\dagger,\ddagger}$\par}
  \vspace{0.55em}
  {\footnotesize\color{fbInkSub}
    $^{1}$Shanghai Jiao Tong University\quad
    $^{2}$Shanghai Innovation Institute\\[1.5pt]
    $^{3}$Institute for AI Industry Research (AIR), Tsinghua University\quad
    $^{4}$University of California, Berkeley\\[1.5pt]
    $^{5}$Zhejiang University\quad
    $^{6}$Beihang University\quad
    $^{7}$Northeastern University\quad
    $^{8}$Tongji University\\[1.5pt]
    $^{9}$Fudan University\quad
    $^{10}$Lenovo Research\quad
    $^{11}$Motphys\quad
    $^{12}$Tsinghua University\par}
  \vspace{0.45em}
  {\footnotesize\color{fbInkSub}
    $^{*}$Core contributors.\quad
    $^{\dagger}$Project advising.\quad
    $^{\ddagger}$Corresponding author: \href{mailto:yuegao@sjtu.edu.cn}{\texttt{yuegao@sjtu.edu.cn}}.\par}
  \vspace{0.35em}
  {\small\textbf{Project Page:}\;\href{https://flashmimic.github.io}{\textcolor{labaccent}{\texttt{https://flashmimic.github.io}}}\par}
\end{center}
\vspace{-0.15em}

% Abstract card (reuses shared Sections/0_Abstract.tex verbatim)
\begin{abstract}\boldmath
Generalist humanoid whole-body tracking seeks one onboard controller for hundred-thousand-clip motion libraries. Differentiable world-model reinforcement learning (MBRL) has compressed such training from week-long GPU clusters to a single GPU, but learned dynamics surrogates trade fidelity for speed: prediction errors can compound into closed-loop global drift, and discontinuous contacts, strong domain randomization, non-flat terrain, and new morphologies strain surrogate accuracy. We ask whether off-policy model-free RL (MFRL), trained directly inside rigid-body physics, can reach the same single-GPU regime. We present \methodname{}, an algorithm--system co-design that pairs a batch-independent residual policy and per-channel distributional value decomposition with single-process dual-stream CUDA graphs and host-pinned zero-copy motion storage. Trained for $1.5\,\text{h}$ on one H200 GPU, \methodname{} completes $\fmUni\%$ of a $129\text{k}$-clip library fall-free with sub-centimeter local error and $\fmVsPartyDriftDropPct\%$ lower mean root drift than the equal-budget PartyMimic world model; it generalizes to $\numCleanFlatTestActors$ held-out actors ($\tbfmEmaTestStr\%$ strict), training-excluded LAFAN1 ($\fmStrictPct\%$ strict), and unseen MotionDecode-$\numMotionDecodeClips$ with the lowest root drift among compared methods. World models retain higher survival on supine floor recovery, while in controlled same-engine experiments our MFRL agent tracked more accurately than our own world-model implementation on flat ground, sharp-edge terrain, multi-contact recovery, and unobservable disturbances. The same framework trains unsharded on consumer GPUs, extends to elevation-aware terrain and a second humanoid morphology\ifrealrobot, and a hardware-randomized variant runs on a physical Unitree~G1 without real-world fine-tuning\else, and supports real-time onboard deployment\fi.
\end{abstract}

\vspace{0.15em}
% Teaser Figure 1 on Page 1 (reuses shared Assets/Figures/0_Teaser.tex verbatim)
\begingroup\centering
\resizebox{\textwidth}{!}{%
\begin{tikzpicture}[fbfig,
  every node/.style={inner sep=0pt,text=fbInk},
  title/.style={anchor=west,font=\sffamily\small},
  matched/.style={circle,minimum size=5.6pt,fill=fbNavy},
  other/.style={circle,minimum size=5pt,draw=fbInkSub,line width=.9pt,fill=white},
  direct/.style={font=\sffamily\scriptsize,align=left,fill=white,inner xsep=2pt,inner ysep=1.6pt},
  tick/.style={text=fbInkSub,font=\sffamily\scriptsize}]
\definecolor{fmSea}{HTML}{006D70}

\node[title] at (0,5.25) {\textbf{(a)}\, Whole-body tracking across skills and robots};
\fbphoto{0}{1.05}{9.70}{3.88}{\teaserImgDir/teaser_hero}{1pt}
\foreach \xa/\xb/\col in {0/3.36/fbNavy,3.49/6.98/fmSea,7.11/9.70/fbCyan}
  \draw[\col,line width=1.05pt] (\xa,.94) -- (\xb,.94);
\node[align=center] at (1.68,.45) {\textbf{\color{fbNavy}Unitree G1}\\[2pt]Rise, flip and kick};
\node[align=center] at (5.235,.45) {\textbf{\color{fmSea}\methodterrain}\\[2pt]Stepping stones and stairs};
\node[align=center] at (8.405,.45) {\textbf{\color{fbCyan}EngineAI T800}\\[2pt]Hip-hop and sprint};

\node[title] at (10.06,5.25) {\textbf{(b)}\, Local error and root drift by training budget};
\node[anchor=west,text=fbInkSub] at (10.06,4.79) {\numCleanFlatClips{} clean clips};
\node[matched] at (12.60,4.79) {};
\node[matched,rectangle,rotate=45,minimum size=5pt] at (12.87,4.79) {};
\node[anchor=west,text=fbInkSub] at (13.08,4.79) {\pgfmathprintnumber[assume math mode]{\fmWall}\,h on H200};
\node[other] at (15.11,4.79) {};
\node[anchor=west,text=fbInkSub] at (15.31,4.79) {Other};
\node[anchor=east,text=fmSea,font=\sffamily\bfseries\footnotesize] at (17.97,4.79) {Better $\nearrow$};

\begin{scope}[shift={(10.95,.70)},x=-.275cm,y=-.031cm]
  \begin{scope}[shift={(-30,-160)}]
    \foreach \x in {25,20,15,10}
      \draw[fbGrid,line width=.35pt] (\x,160) -- (\x,40);
    \foreach \y in {140,120,100,80,60,40}
      \draw[fbGrid,line width=.35pt] (30,\y) -- (5,\y);
    \draw[fbStone,line width=.5pt] (30,40) -- (30,160) -- (5,160);
    \foreach \x in {30,25,20,15,10,5}
      \node[tick,anchor=north,yshift=-2.5pt] at (\x,160) {\x};
    \foreach \y in {160,140,120,100,80,60,40}
      \node[tick,anchor=east,xshift=-2.5pt] at (30,\y) {\y};
    \node[rotate=90,yshift=21pt,font=\sffamily\footnotesize] at (30,100) {Global Root Drift (mm)};
    \node[anchor=north,yshift=-12pt,font=\sffamily\footnotesize] at (17.5,160) {Local L-MPJPE (mm)};

    \coordinate (fm) at (\fmMpjpeL,\fmDrift);
    \fill[fmSea!12] (fm) circle (8pt);
    \draw[fmSea!60,line width=.65pt] (fm) circle (6pt);
    \fill[fmSea] (fm) circle (3.6pt);
    \node[direct,anchor=east,xshift=-9pt,text=fmSea] at (fm)
      {{\footnotesize\textbf{\methodname}}\\[1.5pt]\pgfmathprintnumber[assume math mode]{\fmWall}\,h, 1$\times$H200};
    \node[matched] (party) at (\partyMpjpeL,\partyDrift) {};
    \node[direct,anchor=north east,xshift=22pt,yshift=0.3pt,inner ysep=0.5pt] at (party.south)
      {\textbf{PartyMimic}\\[0.4pt]{\color{fbInkSub}\pgfmathprintnumber[assume math mode]{\partyWall}\,h, 1$\times$H200}};
    \node[matched,rectangle,rotate=45,minimum size=5pt] (world) at (\usmDrMpjpeL,\usmDrDrift) {};
    \node[direct,anchor=west,xshift=4.0pt,yshift=-1.5pt] at (world.center)
      {\textbf{Uni-SuperMimic}\\[1.5pt]{\color{fbInkSub}\pgfmathprintnumber[assume math mode]{\usmDrWall}\,h, 1$\times$H200}};
    \node[matched,rectangle,rotate=45,minimum size=5pt] (smoff) at (\smOffPropMpjpeL,\smOffPropDrift) {};
    \draw[fbInkSub,line width=.45pt] (smoff) -- (19.6,86.5) coordinate (smofflbl);
    \node[direct,anchor=west,xshift=1.5pt] at (smofflbl)
      {\textbf{SuperMimic (Official)}\\[1.5pt]{\color{fbInkSub}Proprio, \pgfmathprintnumber[assume math mode]{\smOffPropWall}\,h, 1$\times$H200}};

    \node[other] (ppo) at (\ppoMpjpeL,\ppoDrift) {};
    \node[direct,anchor=west,xshift=3.5pt,yshift=-4.0pt] at (ppo.east)
      {\textbf{Same-MDP PPO}\\[1.5pt]{\color{fbInkSub}\pgfmathprintnumber[assume math mode]{\ppoWall}\,h, 1$\times$H200}};
    \node[other] (sonic) at (\sonicMpjpeL,\sonicDrift) {};
    \node[direct,anchor=north west,xshift=-3.5pt,yshift=-3.5pt] at (sonic.south)
      {\textbf{SONIC}\\[1.5pt]{\color{fbInkSub}\sonicWall\,h, $\approx\!\sonicGpuhK$ GPU-h}};
    \node[other] (mn) at (\mimicNowAMpjpeL,\mimicNowADrift) {};
    \node[direct,anchor=south,xshift=4.0pt,yshift=3.5pt] at (mn.north)
      {\textbf{MimicNow}\\[1.5pt]{\color{fbInkSub}\mimicNowAWall\,h, 1$\times$RTX 5090}};
  \end{scope}
\end{scope}
\end{tikzpicture}}

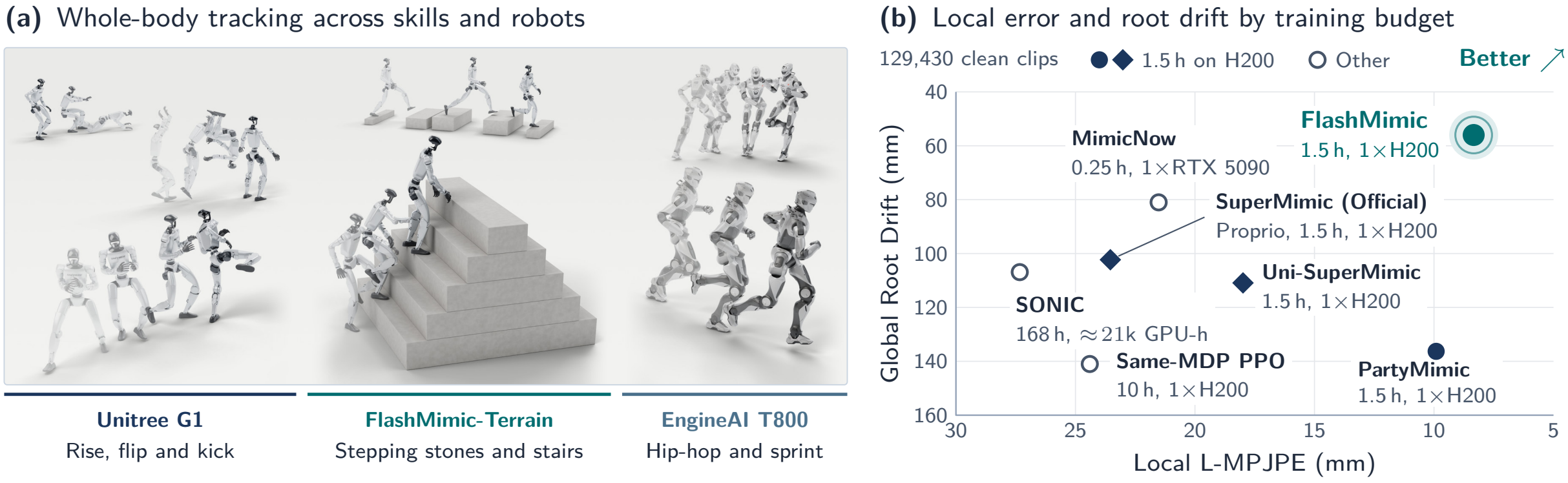
\captionof{figure}{\textbf{Single-GPU tracking with \methodname.} \emph{(a)} Selected poses from seven independent closed-loop simulations across three policies, rendered from a single camera (opacity increases with time; kick, flip, floor recovery, and hip-hop use horizontal display offsets). \emph{(b)} Both errors decrease toward the upper right. At equal time on one H200, \methodname{} achieves $\fmMpjpeL\,\text{mm}$ local error and $\fmDrift\,\text{mm}$ root drift, $\fmVsPartyDriftDropPct\%$ less drift than PartyMimic (Table~\ref{tab:main}).}
\label{fig:teaser}
\par\endgroup

\vspace{0.4em}

% Main body sections (shared verbatim with Wave 3)
\section{Introduction}
\label{sec:intro}

\IEEEPARstart{G}{eneralist} humanoid whole-body motion tracking (WBT) seeks a single onboard controller capable of reproducing a broad repertoire of human motions (locomotion, sprinting, jumps, expressive dancing, high kicks, and floor recovery) as a motor foundation for teleoperation and loco-manipulation~\cite{ji2024exbody2,chen2025gmt,ze2025twist,luo2025sonic}. Operating outside motion-capture arenas requires tracking purely from noisy onboard proprioception and reference motion cues without external root-pose or linear-velocity estimators, leaving small tracking errors prone to compounding into long-horizon global drift. At the same time, a single policy must handle impact-rich contacts, underactuated flight phases, and asymmetric balances across diverse skills while remaining robust under sim-to-real domain randomization (DR) over link masses, friction, actuation, latency, and external pushes~\cite{tobin2017dr,peng2018dr,radosavovic2024humanoid}.

Prior generalist WBT systems have advanced along two primary paradigms. On-policy proximal policy optimization (PPO)~\cite{schulman2017ppo} trackers, including ExBody2~\cite{ji2024exbody2}, GMT~\cite{chen2025gmt}, TWIST~\cite{ze2025twist}, and SONIC~\cite{luo2025sonic}, optimize directly inside standard non-differentiable rigid-body simulators under full DR. Because policy updates interact directly with exact contact physics without a learned transition model, PPO scales reliably to broad skill libraries and strong physical perturbations. However, discarding rollout data after each update limits sample efficiency, historically requiring multi-node GPU clusters and days of compute (e.g., $\sim\!\sonicGpuhK\,\text{GPU-h}$ for SONIC) while converging slowly on tight kinematic precision on one GPU. Substantially lowering training compute, model-based reinforcement learning (MBRL) using online differentiable world models (SuperMimic~\cite{liao2026supermimic} and subsequent variants~\cite{motphys2026unisupermimic,roboparty2026partymimic,wang2026mimicnow}) alongside differentiable rigid-body physics ($\nabla\text{Mimic}$~\cite{lu2026nablamimic}) compressed generalist training from week-long clusters to minutes or a few hours on one GPU with high fall-free coverage. Yet backpropagating through dynamics entails inherent tradeoffs~\cite{liao2026supermimic,roboparty2026partymimic,lu2026nablamimic}: learned world models introduce surrogate approximation error that can compound into closed-loop global root drift, and accurately capturing discontinuous impacts, aggressive physical randomization, non-flat terrain geometry, or distinct robot morphologies places steep demands on the learned model; conversely, differentiating directly through contact-rich rigid-body physics avoids learned-model bias but remains vulnerable to noisy contact gradients over long horizons.

As a complementary scientific path, we study purely model-free off-policy reinforcement learning (MFRL)~\cite{haarnoja2018sac,kim2026flashsac,seo2025fastsac,wu2026warpsac} directly inside standard rigid-body physics. By reusing experience across updates without a learned dynamics surrogate, off-policy MFRL can potentially combine the contact fidelity and broad adaptability of direct physical simulation with single-GPU training efficiency. Realizing this potential at generalist scale has been held back by two tightly coupled bottlenecks. Algorithmically, non-stationary multi-skill replay mixes stale trajectories from heterogeneous motion families, causing batch-dependent policy normalization to lag live closed-loop rollouts; overly long discount horizons amplify value-estimation variance when reference previews already supply phase guidance; scalar critics conflate disparate tracking, clearance, and smoothness objectives; and wide tracking kernels lose gradient sensitivity at fine alignment scales. System-wise, coupling massively parallel GPU physics with large-batch off-policy updates through conventional multi-process or eager execution loops suffers from cross-process resource contention, host-side kernel-dispatch and synchronization stalls, and prohibitive GPU memory demand from storing entire motion corpora and replay buffers on device.

To resolve both bottlenecks jointly, we introduce \methodname{}, an algorithm--system co-design framework for single-GPU generalist humanoid WBT (Fig.~\ref{fig:teaser}). Our three main contributions are:

\begin{itemize}
  \item \textbf{Single-GPU Low-Drift Model-Free Tracking:} Trained in $\fmWall\,\text{h}$ on one H200, \methodname{} reaches $\fmUni\%$ fall-free full-library completion with sub-centimeter local error, cuts mean global root drift by $\fmVsPartyDriftDropPct\%$ versus equal-budget PartyMimic, and generalizes to $\numCleanFlatTestActors$ held-out actors ($\tbfmEmaTestStr\%$ strict), unseen MotionDecode-$\numMotionDecodeClips$ with the lowest root drift among compared methods, and training-excluded LAFAN1 ($\fmStrictPct\%$ strict), while characterizing complementary world-model survival strengths.

  \item \textbf{Algorithm--System Co-Design:} We combine batch-independent actor normalization, per-channel decoupled distributional critics, dual-scale tracking kernels, and graph-safe GPU prioritized replay with race-free dual-stream CUDA graphs and host-pinned zero-copy motion storage, enabling unsharded full-library training on both data-center and consumer single GPUs.

  \item \textbf{Terrain, Morphology, and Hardware Extensibility:} The same framework extends via analytical elevation perception and annealed schedules to stairs and platforms while limiting clean flat-library coverage loss to $\trAnnTaxPp\,\text{pp}$, adapts from scratch to distinct humanoid morphologies (Unitree~G1 and EngineAI~T800)\ifrealrobot, and a hardware-randomized variant (\methodreal{}: $88\,\text{Nm}$ hip-pitch limit, actuation-delay, proportional-derivative (PD) gain, and contact randomization) deploys on a physical Unitree~G1 without real-world weight fine-tuning\else{} with late-window high-frequency action smoothing\fi.
\end{itemize}

\section{Related Work}
\label{sec:related}

\subsection{Humanoid Whole-Body Motion Tracking}
\label{sec:rel_wbt}

Physics-based motion imitation originated with single-skill tracking in DeepMimic~\cite{peng2018deepmimic} and scaled to large repositories---including AMASS~\cite{mahmood2019amass}, LAFAN1~\cite{harvey2020lafan1}, BONES-SEED~\cite{bones2026seed}, and MotionDecode~\cite{cmrobot2026motiondecode}---in simulated avatars via PHC~\cite{luo2023phc} and MaskedMimic~\cite{tessler2024maskedmimic}. On physical humanoids, H2O~\cite{he2024h2o}, OmniH2O~\cite{he2024omnih2o}, ExBody~\cite{cheng2024exbody}, HOVER~\cite{he2025hover}, ASAP~\cite{he2025asap}, BeyondMimic~\cite{liao2025beyondmimic}, and HiWET~\cite{cao2026hiwet} advanced teleoperation, dynamics alignment, guided control, and hierarchical long-horizon end-effector tracking, while ExBody2~\cite{ji2024exbody2}, GMT~\cite{chen2025gmt}, TWIST~\cite{ze2025twist}, KungfuBot~\cite{xie2025kungfubot}, VideoMimic~\cite{allshire2025videomimic}, Any2Track~\cite{zhang2025any2track}, and SONIC~\cite{luo2025sonic} scaled on-policy PPO~\cite{schulman2017ppo} across dynamic skills, contextual scene interaction, disturbance resilience, and massive skill corpora. On the reference-data side, OmniRetarget~\cite{yang2025omniretarget} and LeanRetarget~\cite{yu2026leanretarget} showed that interaction-, kinematics-, and actuator-aware references strengthen downstream RL, echoing our emphasis on clean corpora and lean off-policy tracking. These works define the onboard full-DR setting, yet cluster-scale on-policy compute ($\sim\!\sonicGpuhK\,\text{GPU-h}$ for SONIC) constrains single-GPU iteration. Adopting the same onboard problem definition, \method{} evaluates how far off-policy MFRL can push precision, drift, and robustness on one GPU.

\subsection{Differentiable World Models and Differentiable Physics}
\label{sec:rel_wm}

World models~\cite{hafner2025dreamerv3,hansen2024tdmpc2} and differentiable physics~\cite{xu2022shac,ren2023diffmimic} accelerate optimization via analytic or learned dynamics gradients. In generalist humanoid WBT, SuperMimic~\cite{liao2026supermimic} showed that an online differentiable world model can train a generalist tracker on one GPU in a few hours. Follow-up systems---Uni-SuperMimic~\cite{motphys2026unisupermimic}, PartyMimic~\cite{roboparty2026partymimic}, SuperMimic-Speedrun~\cite{metacircle2026speedrun}, and concurrent MimicNow~\cite{wang2026mimicnow} (pairing a reference PD prior, curricula, and a self-contact barrier to reach near-$100\%$ fall-free coverage in minutes on a consumer GPU)---alongside differentiable rigid-body physics ($\nabla\text{Mimic}$~\cite{lu2026nablamimic} and concurrent MimicDuo~\cite{jia2026mimicduo}) established fast single-GPU training. While excelling in speed and fall-free survival, learned surrogates can accumulate closed-loop root drift or face heightened modeling strain under weakened actuator gains, complex terrain, or new morphologies, and differentiable contact physics can face high gradient variance over extended contact horizons; \method{} studies the complementary surrogate-free off-policy path and measures its accuracy, drift, and survival tradeoffs directly.

\subsection{Scalable Off-Policy Reinforcement Learning and GPU-Parallel Simulation}
\label{sec:rel_offpolicy}

Massively parallel GPU simulators---Isaac Gym~\cite{makoviychuk2021isaacgym}, Isaac Lab~\cite{mittal2025isaaclab}, Rudin \emph{et al.}~\cite{rudin2022walk}, MuJoCo~\cite{todorov2012mujoco}, MuJoCo Playground~\cite{zakka2025playground}, and MuJoCo Warp~\cite{mujocowarp2025}---together with heterogeneous CPU--GPU training infrastructures such as UniLab~\cite{motphys2025unilab} (our evaluation framework), deliver hundreds of thousands of simulation steps per second. Building on soft actor-critic (SAC)~\cite{haarnoja2018sac}, categorical distributional reinforcement learning (RL; C51)~\cite{bellemare2017c51}, prioritized experience replay (PER)~\cite{schaul2016per}, asymmetric actor--critic~\cite{pinto2018asymmetric}, and conditioning for action policy smoothness (CAPS)~\cite{mysore2021caps}, recent work enabled high-dimensional off-policy control: CrossQ~\cite{bhatt2024crossq} studied critic batch normalization (BN); SimBa~\cite{lee2025simba}, SimBaV2~\cite{lee2025simbav2}, and FlashSAC~\cite{kim2026flashsac} introduced simplicity-biased residual blocks, hyperspherical UnitLinear layers, root-mean-square normalization (RMSNorm)~\cite{zhang2019rmsnorm}, C51, and unified entropy scaling; FastTD3~\cite{seo2025fasttd3}, FastSAC~\cite{seo2025fastsac}, and WarpSAC~\cite{wu2026warpsac} scaled GPU humanoid and quadruped locomotion; and LooperMuscle~\cite{liu2026loopermuscle} applied mixture-of-experts to LAFAN1-scale tracking. Multi-critic value decomposition draws on hybrid reward architecture (HRA)~\cite{vanseijen2017hra}, MultiCriticAL~\cite{mysore2022multicritic}, and multi-critic end-effector twist tracking~\cite{vijayan2025multicritic}; horizon regularization follows~\cite{jiang2015horizon,amit2020discount}; entropy annealing~\cite{xu2021tessac} and stochastic weight averaging (SWA)~\cite{izmailov2018swa} stabilize late convergence. Building on FlashSAC/SimBaV2, \method{} targets hundred-thousand-clip non-stationary tracking on one GPU via asymmetric normalization decoupling, four-channel physical Vector-C51 entropy routing, graph-safe GPU PER, single-process dual-stream CUDA graphs, and host-pinned unified virtual addressing (UVA) zero-copy motion storage.

\subsection{Terrain Traversal and Morphology Adaptation}
\label{sec:rel_terrain_safety}

While blind proprioceptive RL has enabled real-world humanoid locomotion~\cite{radosavovic2024humanoid}, perceptive locomotion over stairs and rough terrain has been demonstrated across quadruped, parkour, and attention-decomposed humanoid terrain encoders~\cite{miki2022perceptive,zhuang2023parkour,fu2026terrain}; combining local elevation perception with hundred-thousand-clip generalist humanoid WBT requires physics-validated terrain corpora such as GRAIL~\cite{xie2026grail} and schedules that limit flat-ground accuracy loss. Across morphologies, approaches such as URMA~\cite{bohlinger2024urma} pursue one morphology-agnostic network controlling multiple embodiments simultaneously; distinctly, \method{} evaluates adapting a single model-free training framework across humanoid morphologies via declarative embodiment specifications, training dedicated onboard policies from scratch for both the compact Unitree~G1 and the heavier EngineAI~T800 (Section~\ref{sec:exp_t800}).

\section{Method: Algorithm--System Co-Design}
\label{sec:method}

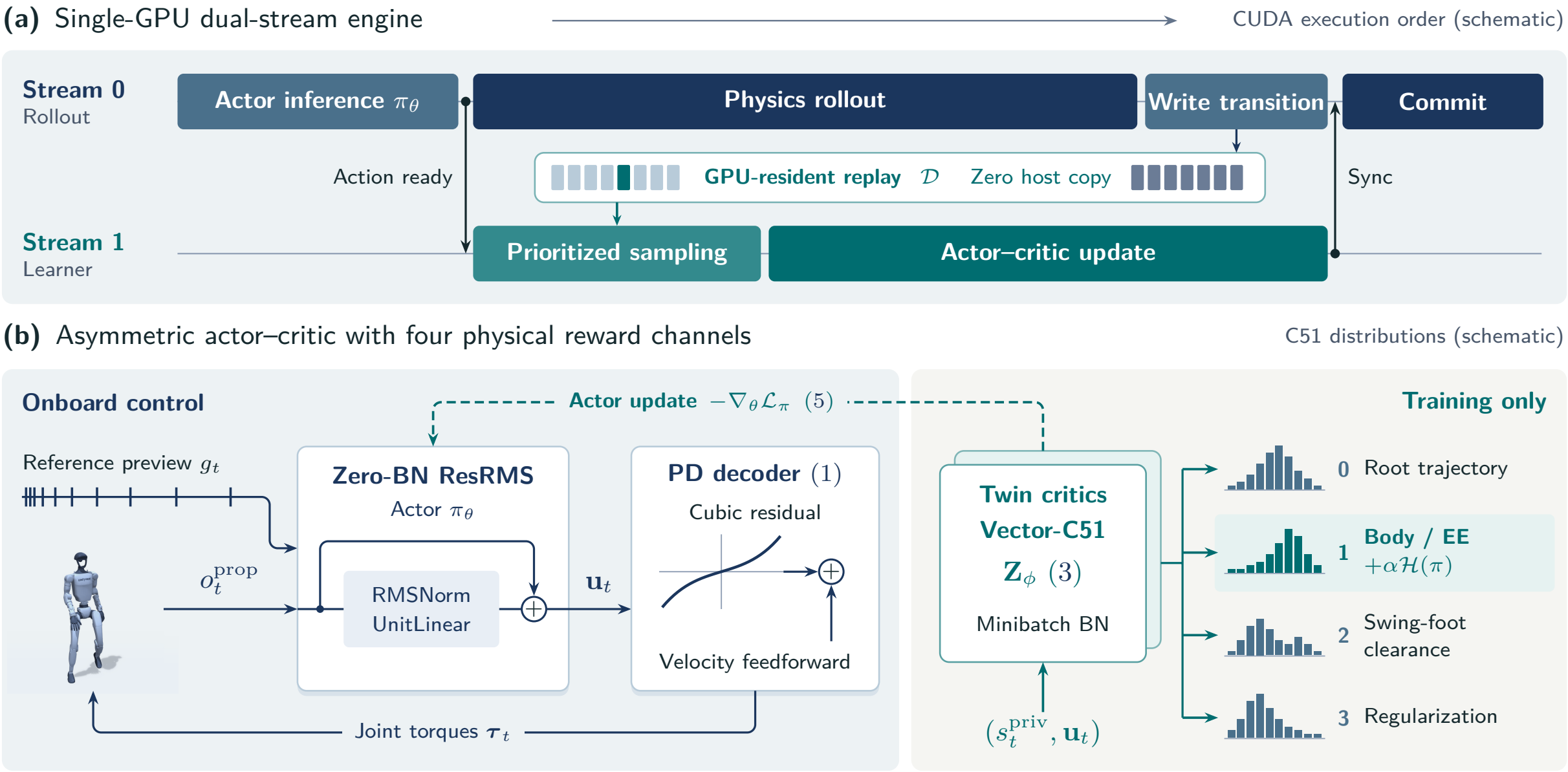
\begin{figure*}[t]
\centering
\resizebox{\linewidth}{!}{%
\begin{tikzpicture}[fbfig,
  >={Stealth[length=1.55mm,width=1.18mm]},
  every node/.style={inner sep=0pt,text=engineInk},
  heading/.style={anchor=west,font=\sffamily\small},
  labeltext/.style={font=\sffamily\bfseries\footnotesize},
  wire/.style={draw=fbNavy,line width=.68pt,rounded corners=2.6pt},
  flow/.style={wire,->},
  event/.style={flow,draw=engineSea,line width=.78pt},
  module/.style={fill=white,draw=fbIce,line width=.55pt,rounded corners=3pt},
  notch/.style={circle,fill=white,draw=fbNavy,line width=.65pt,minimum size=8pt},
  token/.style={font=\sffamily\small,text=fbNavy,inner sep=1pt}]
\definecolor{engineInk}{HTML}{14282D}
\definecolor{engineSea}{HTML}{006D70}
\definecolor{engineSlate}{HTML}{EDF2F4}
\definecolor{engineStone}{HTML}{F5F5F2}

\node[heading] at (0,8.63) {\textbf{(a)}\, Single-GPU dual-stream engine};
\node[anchor=east,text=fbInkSub] at (17.98,8.63) {CUDA execution order (schematic)};
\draw[->,fbGray,line width=.5pt] (6.33,8.63) -- (13.52,8.63);
\fill[engineSlate,rounded corners=3.5pt] (0,5.37) rectangle (18,8.29);
\foreach \y/\id/\name/\col in {7.70/0/Rollout/fbNavy,5.95/1/Learner/engineSea}{
  \node[anchor=west,text=\col,labeltext] at (.23,\y+.14) {Stream \id};
  \node[anchor=west,text=fbInkSub] at (.23,\y-.17) {\name};
  \draw[fbStone,line width=.5pt] (2.02,\y) -- (17.71,\y);
}
\foreach \xa/\xb/\y/\col/\word in {
  2.02/5.25/7.70/fbCyan/Actor inference $\pi_\theta$,
  5.42/13.06/7.70/fbNavy/Physics rollout,
  13.15/15.25/7.70/fbCyan/Write transition,
  15.42/17.73/7.70/fbNavy/Commit,
  5.42/8.73/5.95/engineSea!80/Prioritized sampling,
  8.82/15.25/5.95/engineSea/Actor--critic update}{
  \fill[\col,rounded corners=2pt] (\xa,\y-.32) rectangle (\xb,\y+.32);
  \node[labeltext,text=white] at ({(\xa+\xb)/2},\y) {\word};
}
\foreach \x/\from/\to/\lab/\side in {5.335/7.70/5.95/Action ready/east,15.335/5.95/7.70/Sync/west}{
  \draw[flow,draw=engineInk] (\x,\from) -- (\x,\to);
  \fill[engineInk] (\x,\from) circle (1.55pt);
  \node[anchor=\side,inner xsep=4pt,text=engineInk] at (\x,6.82) {\lab};
}
\draw[module,draw=engineSea!52] (6.13,6.54) rectangle (14.53,7.11);
\foreach \x in {6.32,6.51,6.70,6.89,7.08,7.27,7.46,7.65}{
  \fill[fbIce,rounded corners=.5pt] (\x,6.68) rectangle ++(.145,.29);
}
\fill[engineSea,rounded corners=.5pt] (7.08,6.68) rectangle ++(.145,.29);
\node[anchor=west,text=engineSea] at (8.07,6.82)
  {\textbf{GPU-resident replay} \, $\mathcal D$ \quad Zero host copy};
\foreach \x in {12.99,13.18,13.37,13.56,13.75,13.94,14.13}{
  \fill[fbNavy!65,rounded corners=.5pt] (\x,6.68) rectangle ++(.145,.29);
}
\draw[event,>={Stealth[length=1.24mm,width=1.0mm]}] (7.075,6.54) -- (7.075,6.27);
\draw[flow,>={Stealth[length=1.24mm,width=1.0mm]}] (14.200,7.38) -- (14.200,7.11);

\node[heading] at (0,4.99) {\textbf{(b)}\, Asymmetric actor--critic with four physical reward channels};
\node[anchor=east,text=fbInkSub] at (17.98,4.99) {C51 distributions (schematic)};
\fill[engineSlate,rounded corners=3.5pt] (0,0) rectangle (10.32,4.62);
\fill[engineStone,rounded corners=3.5pt] (10.46,0) rectangle (18,4.62);
\node[labeltext,anchor=west,text=fbNavy] at (.22,4.24) {Onboard control};
\node[labeltext,anchor=east,text=engineSea] at (17.78,4.24) {Training only};

\node[anchor=west] at (.23,3.53) {Reference preview $g_t$};
\draw[flow] (.23,3.15) -- (3.08,3.15) -- (3.08,2.56) -- (3.40,2.56);
\foreach \f in {1,2,3,5,8,12,18,26,37,50}
  \draw[fbNavy,line width=.76pt] ({.23+.048*\f},3.04) -- ++(0,.22);
\begin{scope}[blend mode=multiply]
  \fbphotobare{.06}{.79}{1.97}{1.96}{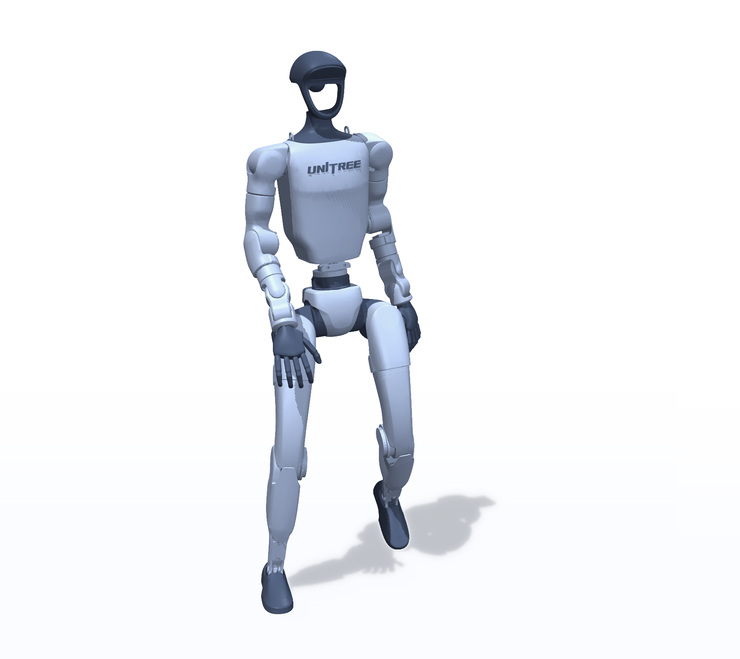}
\end{scope}
\draw[flow] (1.86,1.86) -- (3.40,1.86);
\node[token] at (2.62,2.19) {$o_t^{\mathrm{prop}}$};

\fill[fbIce!55,rounded corners=3pt] (3.40,.86) rectangle (6.52,3.67);
\draw[module] (3.40,.92) rectangle (6.52,3.73);
\node[labeltext,text=fbNavy] at (4.96,3.40) {Zero-BN ResRMS};
\node[text=fbNavy] at (4.96,3.00) {Actor $\pi_\theta$};
\fill[fbNavyTint,rounded corners=1.8pt] (3.93,1.42) rectangle (5.72,2.30);
\node[align=center,text=fbNavy] at (4.825,1.86) {RMSNorm\\[1.5pt]UnitLinear};
\node[notch] (add) at (6.12,1.86) {$+$};
\draw[wire] (3.40,1.86) -- (3.93,1.86);
\fill[fbNavy] (3.66,1.86) circle (1.25pt);
\draw[flow] (3.66,1.86) -- (3.66,2.64) -| (add.north);
\draw[wire] (5.72,1.86) -- (add.west);
\draw[flow] (add.east) -- (7.24,1.86);
\node[token] at (6.87,2.14) {$\mathbf u_t$};

\fill[fbIce!55,rounded corners=3pt] (7.24,.86) rectangle (10.09,3.67);
\draw[module] (7.24,.92) rectangle (10.09,3.73);
\node[labeltext,text=fbNavy] at (8.665,3.40) {PD decoder \eqref{eq:action_pd}};
\node at (8.665,2.98) {Cubic residual};
\draw[fbStone,line width=.42pt] (7.56,2.29) -- (8.99,2.29) (8.275,1.86) -- (8.275,2.72);
\draw[fbNavy,line width=.93pt] plot[domain=-1:1,samples=31] ({8.275+.68*\x},{2.29+.205*(\x+\x*\x*\x)});
\node[notch] (sum) at (9.54,2.29) {$+$};
\draw[flow] (8.99,2.29) -- (sum.west);
\node at (8.665,1.24) {Velocity feedforward};
\draw[flow] (9.54,1.49) -- (sum.south);
\draw[flow] (8.665,.92) -- (8.665,.44) -- (1.05,.44) -- (1.05,.92);
\node[fill=engineSlate,inner xsep=4pt,text=fbNavy] at (4.96,.44) {Joint torques $\boldsymbol{\tau}_t$};

\draw[module,draw=engineSea!50,fill=fbTealTint] (10.96,1.41) rectangle (13.33,3.68);
\draw[module,draw=engineSea!65] (10.79,1.25) rectangle (13.16,3.52);
\node[labeltext,text=engineSea,align=center] at (11.975,2.98) {Twin critics\\[2pt]Vector-C51};
\node[text=engineSea,font=\sffamily\small] at (11.975,2.27) {$\mathbf Z_\phi$ \eqref{eq:c51}};
\node at (11.975,1.69) {Minibatch BN};
\node[token,text=engineSea] (priv) at (11.975,.45) {$(s_t^{\mathrm{priv}},\mathbf u_t)$};
\draw[event] (priv.north) -- (11.975,1.25);
\draw[event,dash pattern=on 3pt off 1.6pt] (11.975,3.68) -- (11.975,4.24) -- (4.96,4.24) -- (4.96,3.73);
\node[fill=engineSlate,inner xsep=4pt,text=engineSea] at (8.05,4.24)
  {\textbf{Actor update} \,$-\nabla_\theta\mathcal L_\pi$ \,\eqref{eq:actor}};

\draw[wire,draw=engineSea] (13.33,2.39) -- (13.58,2.39) (13.58,.61) -- (13.58,3.47);
\fill[fbTealTint,rounded corners=1.8pt] (13.95,2.06) rectangle (17.86,2.95);
\foreach \y/\k/\col/\bars in {
  3.47/0/fbCyan/{1,2,4,7,10,12,9,5,3,1},
  2.51/1/engineSea/{1,1,2,3,5,8,12,10,5,2},
  1.56/2/fbCyan/{1,4,8,10,7,4,3,5,3,1},
  .61/3/fbCyan/{2,5,10,12,8,5,3,2,1,1}}{
  \draw[event] (13.58,\y) -- (13.99,\y);
  \draw[fbStone,line width=.38pt] (14.06,\y-.24) -- (15.22,\y-.24);
  \foreach \h [count=\j from 0] in \bars
    \fill[\col] ({14.10+.11*\j},\y-.23) rectangle ++(.082,{.042*\h});
  \node[anchor=west,text=\col,font=\sffamily\bfseries\scriptsize] at (15.36,\y) {\k};
}
\node[anchor=west] at (15.66,3.47) {Root trajectory};
\node[anchor=west,align=left,text=engineSea] at (15.66,2.51) {\textbf{Body / EE}\\[1pt]$+\alpha\mathcal H(\pi)$};
\node[anchor=west,align=left] at (15.66,1.56) {Swing-foot\\[1pt]clearance};
\node[anchor=west] at (15.66,.61) {Regularization};
\end{tikzpicture}}
\caption{\textbf{\methodname{} architecture.} \emph{(a)} Single-GPU dual-stream execution (Algorithm~\ref{alg:flashmimic}, lines~5--13): \emph{Action ready} releases concurrent physics stepping and learner updates; prioritized replay reads finish before new transition writes, and \emph{Sync} aligns learner priority updates before \emph{Commit} atomically advances the replay ring head. \emph{(b)} The actor combines proprioception and reference previews, while the twin critics route entropy only to the body/end-effector channel. Timing and distributions are schematic.}
\label{fig:arch}
\end{figure*}

In each \methodname{} iteration, a feed-forward actor conditioned on short onboard proprioceptive history and a future reference-motion preview generates bounded residual commands decoded into joint targets, while a training-only four-channel distributional critic updates values and policy weights concurrently inside static CUDA graphs with zero host synchronization (Fig.~\ref{fig:arch}).

\subsection{Problem Formulation}
\label{sec:formulation}

We formulate generalist humanoid WBT as a goal-conditioned partially observable Markov decision process (POMDP) $\mathcal{M} = (\mathcal{S}, \mathcal{O}, \mathcal{A}, P, \mathbf{r}, \gamma)$ for an $n_q$-degree-of-freedom ($n_q$-DoF) humanoid tracking a large-scale reference motion library under randomized rigid-body dynamics $P$. To deploy without external motion capture or linear-velocity estimators, we adopt an asymmetric observation design~\cite{pinto2018asymmetric}: the deployed policy conditions solely on an onboard proprioceptive observation $o_t^{\mathrm{prop}} \in \mathcal{O}$ (combining short inertial measurement unit [IMU] history, joint states, previous physical actions, heading-aligned root orientation, current reference pose $\mathbf{q}_f^{*}$, and multiscale future reference preview $g_t$), strictly excluding global root position, absolute height, and base linear velocity. During training only, the critic accesses a privileged state $s_t^{\mathrm{priv}} \in \mathcal{S}$ that augments $o_t^{\mathrm{prop}}$ with noiseless rigid-body kinematics and short contact-support history (CSH). Control and physics rates, exact observation dimensions, and lookahead offsets are given in Section~\ref{sec:eval_proto} and Appendix~\ref{app:obs} (Table~\ref{tab:app_obs}).

Departing from linear reference-residual interfaces, we introduce two physically motivated mappings from bounded dimensionless policy outputs $\mathbf{u}_t \in [-1, 1]^{n_q}$ to desired joint positions $\mathbf{q}_t^{\mathrm{cmd}}$: (i)~cubic residual shaping $\mathbf{a}_t^{\mathrm{res}}$ preserves fine torque resolution near nominal balance via linear slope $c_1$ while providing high authority for jumps, kicks, and push recovery via the cubic term $c_3 \mathbf{u}_t^{\odot 3}$ without amplifying quiet-stance action noise; and (ii)~a next-step reference velocity feedforward (VFF) term $\kappa_{\mathrm{vff}}\dot{\mathbf{q}}^{*}_{\min(f+1, f_{\mathrm{last}})}$ compensates the first-order phase lag of implicit PD tracking during rapid limb swings:
\begin{equation}
\begin{aligned}
\mathbf{a}_t^{\mathrm{res}} &= c_1 \mathbf{u}_t + c_3 \mathbf{u}_t^{\odot 3}, \\
\mathbf{q}_t^{\mathrm{cmd}} &= \mathbf{q}_f^{*} + \kappa_{\mathrm{vff}}\,\dot{\mathbf{q}}^{*}_{\min(f+1, f_{\mathrm{last}})} + \mathbf{s}_a \odot \mathbf{a}_t^{\mathrm{res}},
\end{aligned}
\label{eq:action_pd}
\end{equation}
where $\mathbf{q}_f^{*}$ is the current reference pose at frame $f$, $\dot{\mathbf{q}}^{*}_{\min(f+1, f_{\mathrm{last}})}$ is the next-step reference velocity (clamped at clip end $f_{\mathrm{last}}$), $\mathbf{s}_a$ is the per-joint action scale, and $(c_1, c_3, \kappa_{\mathrm{vff}})$ are shaping and feedforward gains (training constants in Table~\ref{tab:app_rewards}; hardware VFF scaling in Section~\ref{sec:exp_realrobot}). Subject to per-joint action clipping, $\mathbf{q}_t^{\mathrm{cmd}}$ is tracked by a torque-limited implicit PD actuator producing joint torques $\boldsymbol{\tau}_t$ (clipping convention and actuator parameters in Appendices~\ref{app:obs}--\ref{app:stress}, Tables~\ref{tab:app_rewards}--\ref{tab:app_stress}). Under randomized dynamics $P$, with per-channel discounts $\boldsymbol{\gamma}=(\gamma_0,\dots,\gamma_{K-1})\in(0, 1)^K$, channel scales $\mathbf{s}\in\mathbb{R}_{>0}^K$, and adaptive entropy temperature $\alpha > 0$, the policy maximizes the multi-horizon maximum-entropy discounted return over $K\!=\!4$ physical reward channels $\mathbf{r}_t \in \mathbb{R}^K$ along trajectories $\xi \sim \pi_\theta$:
\begin{equation}
\begin{aligned}
\max_{\theta}\; J(\theta) = \mathbb{E}_{\xi \sim \pi_\theta}\!\Bigg[\sum_{t=0}^{T-1}\Bigg(&\sum_{k=0}^{K-1} s_k\,\gamma_k^t\,r_k(s_t, \mathbf{u}_t, g_t) \\[-2pt]
&+ \gamma_1^t\,\alpha \mathcal{H}\big(\pi_\theta(\cdot \mid o_t^{\mathrm{prop}})\big)\Bigg)\Bigg].
\end{aligned}
\label{eq:obj}
\end{equation}

\subsection{Off-Policy Algorithmic Co-Design}
\label{sec:algo}

Atop FlashSAC~\cite{kim2026flashsac} (SimBaV2~\cite{lee2025simbav2} UnitLinear layers and C51~\cite{bellemare2017c51}), our algorithmic co-design resolves off-policy scaling bottlenecks through five coupled mechanisms (Fig.~\ref{fig:arch}b).

\textbf{Asymmetric Normalization.} Under hundred-thousand-clip off-policy training, non-stationary replay mixes stale policy trajectories across heterogeneous skill families, causing actor BN running statistics to lag live closed-loop rollouts. Our deployed actor therefore uses a strictly sample-independent Zero-BN pre-RMSNorm residual multilayer perceptron (MLP, denoted ResRMS) with UnitLinear layers behind an evaluation-frozen Welford input normalizer. Because the training-only privileged critic ingests disparate physical scales (contact forces, body velocities, and CSH) without facing train--test shift at deployment, we retain minibatch BN inside the critic for feature preconditioning.

\textbf{Per-Channel Decoupled Vector-C51.} Because the multiscale preview $g_t$ supplies explicit phase guidance, larger uniform discounts extend the effective horizon $\Delta t/(1-\gamma)$ well beyond our $1.0\,\text{s}$ preview and empirically increase value variance while degrading fine local tracking (Section~\ref{sec:exp_ablation}). Moreover, a scalar critic conflates disparate physical reward scales. Consistent with horizon regularization~\cite{jiang2015horizon,amit2020discount} and multi-critic decomposition~\cite{vanseijen2017hra,mysore2022multicritic,vijayan2025multicritic}, our twin critic ($c\!\in\!\{1,2\}$) decomposes value estimation across $K\!=\!4$ physical channels ($k\!\in\!\{0,1,2,3\}$: root, body/end-effector [EE], swing-foot/clearance, and regularization; Table~\ref{tab:app_rewards}) with a unified decoupled root-channel horizon: Ch.~$0$ uses a longer root horizon ($\gamma_0\!=\!0.985, s_0\!=\!0.48$, support $[-5, 12]$) to suppress long-horizon global drift, while local channels $k\!\in\!\{1,2,3\}$ keep a short horizon $\gamma_k\!=\!0.96$ ($s_k\!=\!1$, effective scale $\Delta t/(1-\gamma)\!=\!0.50\,\text{s}$ paired with the $1.0\,\text{s}$ preview), moving beyond the uniform-$\gamma$ drift--precision frontier (Section~\ref{sec:exp_ablation}). Over $N$ atoms $\{z_j^{(k)}\}_{j=1}^N \subset [v_{\min}^{(k)}, v_{\max}^{(k)}]$ on replay minibatch $\mathcal{B}=\{1,\dots,B\}$, the critic minimizes importance-weighted $m_i$-step projected Bellman cross-entropy:
\begin{equation}
\begin{aligned}
\mathcal{L}_{\mathrm{C51}}(\phi) &= -\frac{1}{2K}\sum_{c=1}^{2}\sum_{k=0}^{K-1}\mathbb{E}_{\mathcal{B}\sim\mathcal{D}_{\mathrm{PER}}}\!\Bigg[\frac{1}{B}\sum_{i=1}^{B}\omega_i \\[-2pt]
&\quad\times \sum_{j=1}^{N}\big(\Phi_k \hat{\mathcal{T}}_k \bar{p}_i^{(k)}\big)_j \log p_{\phi_c}^{(k)}\!\big(z_j^{(k)} \mid s_{t_i}^{\mathrm{priv}}, \mathbf{u}_{t_i}\big)\Bigg],
\end{aligned}
\label{eq:c51}
\end{equation}
where $\omega_i$ is the self-normalized PER importance weight and $\bar{p}_i^{(k)} = \frac{1}{2}\big(p_{\bar\phi_1}^{(k)} + p_{\bar\phi_2}^{(k)}\big)\big(\cdot \mid s_{t_i+m_i}^{\mathrm{priv}}, \tilde{\mathbf{u}}_{t_i+m_i}\big)$ is the probability-space arithmetic mean of the twin exponential moving average (EMA) targets at current-policy actions $\tilde{\mathbf{u}}_{t_i+m_i} \sim \pi_\theta(\cdot \mid o_{t_i+m_i}^{\mathrm{prop}})$ after $m_i\!\le\!n$ valid steps (truncating upon early termination and bootstrapping on clip timeouts). Given the $m_i$-step channel-discounted return $R_{t_i}^{(m_i,k)} = \sum_{l=0}^{m_i-1}\gamma_k^l r_{t_i+l}^{(k)}$, the distributional Bellman operator $\hat{\mathcal{T}}_k$ shifts each atom to $R_{t_i}^{(m_i,k)} + b_{t_i} \gamma_k^{m_i} \big(z_j^{(k)} - w_k \alpha \log \pi_\theta(\tilde{\mathbf{u}}_{t_i+m_i} \mid o_{t_i+m_i}^{\mathrm{prop}})\big)$ before $\Phi_k$ linearly projects onto $[v_{\min}^{(k)}, v_{\max}^{(k)}]$, with bootstrap mask $b_{t_i}\!=\!\mathrm{clip}(1 - d_{t_i} + \iota_{t_i}^{\mathrm{trunc}}, 0, 1)$ zeroed only on true falls ($d_{t_i}\!=\!1, \iota_{t_i}^{\mathrm{trunc}}\!=\!0$). Routing the entropy bonus solely to Ch.~$1$ via $\mathbf{w}\!=\![0,1,0,0]$ keeps the value supports of the root, clearance, and regularization channels uncontaminated by exploration-entropy shifts while counting the bonus exactly once in the weighted sum. Each critic's expected value is $Q_{\phi_c}(s_t^{\mathrm{priv}}, \mathbf{u}_t) = \sum_{k=0}^{K-1} s_k \sum_{j=1}^{N} z_j^{(k)} p_{\phi_c}^{(k)}(z_j^{(k)} \mid s_t^{\mathrm{priv}}, \mathbf{u}_t)$, and actor updates use the twin minimum.

\textbf{Dual-Scale Kernels and Resampling.} A single broad Gaussian kernel provides recovery gradients from large deviations but flattens once local tracking error reaches the centimeter scale. We combine root tracking kernels in Ch.~$0$ with body, multiscale, and distal wrist/ankle kernels in Ch.~$1$, alongside $3\text{D}$ swing-foot clearance (Ext3D) in Ch.~$2$. For squared error $d^2$ (squared Euclidean distance $\|\Delta\mathbf{p}\|_2^2$ for positions or squared geodesic angle for orientations), our dual-scale kernel blends wide and narrow Gaussians:
\begin{equation}
k_{\mathrm{dual}}(d^2) = \beta_w \exp\!\big(-d^2 / \sigma_w^2\big) + (1 - \beta_w)\exp\!\big(-d^2 / \sigma_n^2\big),
\label{eq:dual_kernel}
\end{equation}
where wide bandwidth $\sigma_w$ preserves recovery gradients under large errors and narrow bandwidth $\sigma_n$ (tightened further on distal wrists and ankles; Table~\ref{tab:app_rewards}) sharpens sub-centimeter alignment. Distinct from replay sampling, \emph{Prototype Critical Resampling} governs episode initializations: starting from a kinematically diverse core prototype subset avoids early overfitting to easy standing frames before smoothly annealing to full-corpus plus hard-tail coverage; clips are binned temporally by visit-normalized failure rate (with a uniform floor and coverage balance) and rewound slightly prior to failing bins so rollouts directly practice the pre-failure recovery window (parameters in Table~\ref{tab:app_rewards}).

\textbf{Graph-Safe GPU PER and Mirroring.} Sum-tree PER~\cite{schaul2016per} requires dynamic tree maintenance incompatible with static CUDA graphs. Our \emph{static-graph GPU PER} instead maintains a flat device priority vector, draws $M_{\mathrm{per}}B$ ring candidates per update, deduplicates in $O(M_{\mathrm{per}}B)$ without sorting, and samples $B$ transitions without replacement to compute self-normalized importance weights $\omega_i$ in Eq.~(\ref{eq:c51}); resulting per-sample C51 losses scatter back into the priority vector in place with zero host synchronization (kernel details and schedules in Appendix~\ref{app:algo}, Table~\ref{tab:app_rewards}). \emph{Direct Symmetry Mirroring} applies exact sagittal left--right permutations and sign reflections in place to half of each fixed-size batch buffer, doubling symmetric coverage without extra simulation steps or batch-memory growth.

\textbf{Late-Window Smoothing and DR.} Given replay states $(s_t^{\mathrm{priv}}, o_t^{\mathrm{prop}}, o_{t+1}^{\mathrm{prop}})$ and reparameterized current-policy actions $\tilde{\mathbf{u}}_t \sim \pi_\theta(\cdot \mid o_t^{\mathrm{prop}})$, the actor minimizes negative twin-minimum privileged $Q_\phi^{\min}\!=\!\min_{c\in\{1,2\}} Q_{\phi_c}$ plus CAPS temporal smoothness on deterministic means $\boldsymbol{\mu}_\theta$~\cite{mysore2021caps}:
\begin{equation}
\begin{aligned}
\mathcal{L}_{\pi}(\theta) = \mathbb{E}_{\mathcal{B},\,\tilde{\mathbf{u}}_t \sim \pi_\theta}\!\Big[&\alpha \log \pi_\theta(\tilde{\mathbf{u}}_t \mid o_t^{\mathrm{prop}}) - Q_\phi^{\min}(s_t^{\mathrm{priv}}, \tilde{\mathbf{u}}_t) \\[-1pt]
&+ \lambda_{\mathrm{TS}}\big\|\boldsymbol{\mu}_\theta(o_t^{\mathrm{prop}}) - \boldsymbol{\mu}_\theta(o_{t+1}^{\mathrm{prop}})\big\|_2^2\Big].
\end{aligned}
\label{eq:actor}
\end{equation}
Penalizing second-order differences of the cubic residual action $\|\Delta^2 \mathbf{a}_t^{\mathrm{res}}\|_2^2$ (Eq.~\ref{eq:action_pd}) early suppresses exploration; \emph{Late-Window $\Delta^2 a$} instead activates this Ch.~$3$ penalty smoothly during the late training window without graph recompilation, modulated by a reference-acceleration gate to preserve burst authority during high-dynamic frames (alongside $3\text{D}$ excursion-weighted initialization; Table~\ref{tab:app_rewards}), and paired with regularization scaling and target-entropy annealing~\cite{xu2021tessac} to attenuate high-frequency chatter. Default \methodname{} applies stratified ground friction, wrist payloads, and periodic velocity pushes at zero action delay; within the identical architecture, \methodstrongdr{} progressively ramps control-delay probability alongside stronger low-friction and wrist-load strata once nominal kinematics stabilize (schedules in Table~\ref{tab:app_rewards}).

\subsection{Single-GPU Algorithm--System Co-Design}
\label{sec:systems}

\textbf{Performance Bottleneck Model.} Coupling massively parallel GPU physics worlds with large-batch off-policy updates across separate processes or serial eager loops yields additive iteration time $T_{\mathrm{it}} = T_{\mathrm{sim}} + T_{\mathrm{disp}} + T_{\mathrm{sync}} + T_{\mathrm{learn}}$, bottlenecked by Multi-Process Service (MPS) contention, host-side kernel-dispatch stalls ($T_{\mathrm{disp}}$), synchronization overhead ($T_{\mathrm{sync}}$), and GPU video random-access memory (VRAM) exhaustion from on-device motion corpora and replay buffers. Fig.~\ref{fig:arch}a resolves these walls via four abstract systems principles (profiled in Section~\ref{sec:exp_systems}):

\textbf{1. Dual-Stream Static CUDA Graphs.} To prevent read--write races on actor parameters $\theta$, the main rollout stream executes the low-precision exploration graph first to write $\mathbf{u}_t$; the learner stream waits on a device event and then overlaps its update on idle streaming multiprocessors (SMs) with the main stream's static physics step graph (Algorithm~\ref{alg:flashmimic}). Device-side CUDA events coordinate replay sampling and ring-buffer writes with zero host synchronization and zero graph recaptures across resets or schedules, while matching the transition-to-update ratio $S_{\mathrm{upd}}\!=\!N_{\mathrm{env}}/u$ across hardware tiers.

\textbf{2. Direct Environment Wrapping.} Exposing read-only native physics handles, expanding only randomized fields across parallel worlds, and providing a direct whole-step graph entry allow the graphed engine to integrate into standard vectorized environment registries with negligible runtime overhead (measured in Section~\ref{sec:exp_systems}).

\textbf{3. Host-Pinned UVA Motion Store.} Because each step gathers only sparse per-environment reference slices, keeping the full motion library in host-pinned memory accessed via UVA inside captured physics graphs removes nearly all on-device motion VRAM with exact numerical parity. Pairing UVA storage with compact half-precision floating point (FP16) replay rings and pre-write sanitization (replacing not-a-number [NaN] entries with zero and saturating infinities and out-of-range values at per-field bounds, Table~\ref{tab:app_rewards}) enables unsharded full-library training on consumer GPUs while holding $S_{\mathrm{upd}}$ fixed (ring capacity and wall-clock time scale with hardware tier).

\textbf{4. Optional Dual-GPU Extension (Split2G).} On dual-GPU workstations, Split2G separates physics rollouts and learner updates across two devices via double-buffered asynchronous peer-to-peer transfers, further reducing iteration latency (Section~\ref{sec:exp_systems}).

\subsection{Generalization Extensions}
\label{sec:extensions}

\textbf{Perceptive Terrain (\methodterrain{}).} To extend tracking to stairs, curbs, and platforms under strict privilege isolation, we represent local obstacles as analytical oriented bounding boxes (OBBs; disabled at zero cost in flat mode). The deployed actor appends only a pelvis-yaw-aligned local relative elevation scan $\mathbf{h}_t$ through a zero-initialized residual gate (never observing box primitives or global height), while the privileged critic receives noise-free $\mathbf{h}_t$ and body-frame box features (Table~\ref{tab:app_obs}). A fused GPU ray--OBB kernel executes inside the static step graph. To prevent aggressive terrain sampling ramps from eroding flat-corpus accuracy, a graph-safe piecewise-linear schedule $p_{\mathrm{terr}}(\rho)$ limits clean flat-library coverage loss to $\trAnnTaxPp\,\text{pp}$ while passing terrain evaluation scenes (Table~\ref{tab:app_rewards}).

\textbf{Declarative Morphology Adaptation.} Encapsulating joint/policy orderings, actuator parameters, tracked bodies, morphology-derived foot-height offsets, sagittal symmetry operators (with symmetric clamping for asymmetric joints), and contact sets in an immutable declarative embodiment specification decouples the training pipeline from robot-specific wiring. Switching this specification automatically derives the corresponding actor/critic layouts and mirror operators, letting the identical algorithm and single-GPU budget train dedicated onboard policies from scratch across distinct humanoid morphologies (evaluated on Unitree~G1 and EngineAI~T800 in Section~\ref{sec:exp_t800}, distinct from single-policy cross-embodiment control).

\begin{table*}[t]
\centering
\caption{Main benchmark on LAFAN1-$\numLafanClips$ (cross-dataset dev) and clean full-library coverage ($\numCleanFlatClips$ clips).}
\label{tab:main}
\vspace{-0.35em}
\setlength{\tabcolsep}{3.0pt}
\renewcommand{\arraystretch}{1.04}
\scriptsize
\begin{tabular}{@{}lcccccccccc@{}}
\toprule
& \textbf{Compute} & \multicolumn{5}{c}{\textbf{LAFAN1-$\numLafanClips$ (Cross-Dataset Dev, Default Scene)}} & \multicolumn{4}{c}{\textbf{Clean Full-Library Coverage ($\numCleanFlatClips$)}} \\
\cmidrule(lr){3-7}\cmidrule(l){8-11}
& \textbf{HW $\cdot$ Wall} & \textbf{Pass} & \textbf{Strict} & \textbf{L-MPJPE} & \textbf{Drift} & \textbf{Jerk} & \textbf{Uni} & \textbf{Strict} & \textbf{L-MPJPE} & \textbf{Drift} \\
\textbf{Method (Weights, Seeds)} & (GPU-h) & (/862)$\uparrow$ & (/862)$\uparrow$ & (mm)$\downarrow$ & (mm)$\downarrow$ & ($\mathrm{m/s^3}$) & (\%)$\uparrow$ & (\%)$\uparrow$ & (mm)$\downarrow$ & (mm)$\downarrow$ \\
\midrule
\multicolumn{11}{@{}l}{\textit{External, Cluster, and Other Single-GPU Budget References}} \\
SONIC (Official, $n{=}1$)$^\dagger$~\cite{luo2025sonic} & $128{\times}$L40 $\cdot$ $168\,\text{h}$ ($\sim\!\sonicGpuhK$) & \sonicSm & \sonicStrict & \sonicLafLoc & \sonicLafDrift & \sonicLafJerk & \sonicUni & \sonicNat & \sonicMpjpeL & \sonicDrift \\
MimicNow (WM, Official, $n{=}1$)~\cite{wang2026mimicnow} & $1{\times}$5090 $\cdot$ $\mimicNowWall\,\text{h}$ & \mimicNowSm & \mimicNowStrict & \mimicNowLafLoc & \mimicNowLafDrift & \mimicNowLafJerk & \mimicNowUni & \mimicNowNat & \mimicNowMpjpeL & \mimicNowDrift \\
MimicNow (WM, Clean, $n{=}3$)~\cite{wang2026mimicnow} & $1{\times}$5090 $\cdot$ $\mimicNowAWall\,\text{h}$ & \mimicNowASm & \mimicNowAStrict & \mimicNowALafLoc & \mimicNowALafDrift & \mimicNowALafJerk & \mimicNowAUni & \mimicNowANat & \mimicNowAMpjpeL & \mimicNowADrift \\
Uni-SuperMimic (WM, native gains, $n{=}2$)~\cite{motphys2026unisupermimic} & $1{\times}$H200 $\cdot$ $\usmNatWall\,\text{h}$ & \usmNatSm & \usmNatStrict & \usmNatLafLoc & \usmNatLafDrift & \usmNatLafJerk & \usmNatUni & \usmNatNat & \usmNatMpjpeL & \usmNatDrift \\
SuperMimic-Speedrun (WM, PD-Align, $n{=}2$)~\cite{metacircle2026speedrun} & $1{\times}$H200 $\cdot$ $\smSrWall\,\text{h}$ & \smSrSm & \smSrStrict & \smSrLafLoc & \smSrLafDrift & \smSrLafJerk & \smSrUni & \smSrNat & \smSrMpjpeL & \smSrDrift \\
Same-MDP PPO ($10\,\text{h}$, $n{=}1$)$^\ddagger$ & $1{\times}$H200 $\cdot$ $\ppoWall\,\text{h}$ & \ppoSm & \ppoStrict & \ppoLafLoc & \ppoLafDrift & \ppoLafJerk & \ppoUni & \ppoNat & \ppoMpjpeL & \ppoDrift \\
\midrule
\multicolumn{11}{@{}l}{\textit{Equal-Budget Single-H200 Primary Comparison ($1.50\,\text{h}$, clean $\numCleanFlatClips$ corpus; bold = group best)}} \\
Same-MDP PPO ($1.5\,\text{h}$ ckpt, $n{=}1$)$^\ddagger$ & $1{\times}$H200 $\cdot$ $\ppoOneFiveWall\,\text{h}$ & \ppoOneFiveSm & \ppoOneFiveStrict & \ppoOneFiveLafLoc & \ppoOneFiveLafDrift & \ppoOneFiveLafJerk & \ppoOneFiveUni & \ppoOneFiveNat & \ppoOneFiveMpjpeL & \ppoOneFiveDrift \\
SuperMimic (Official, Proprio, $n{=}2$)$^\S$~\cite{liao2026supermimic} & $1{\times}$H200 $\cdot$ $\smOffPropWall\,\text{h}$ & \smOffPropSm & \smOffPropStrict & \smOffPropLafLoc & \smOffPropLafDrift & \smOffPropLafJerk & \smOffPropUni & \smOffPropNat & \smOffPropMpjpeL & \smOffPropDrift \\
SuperMimic (Official, Priv., $n{=}2$)$^\S$~\cite{liao2026supermimic} & $1{\times}$H200 $\cdot$ $\smOffPrivWall\,\text{h}$ & \smOffPrivSm & \smOffPrivStrict & \smOffPrivLafLoc & \smOffPrivLafDrift & \smOffPrivLafJerk & \smOffPrivUni & \smOffPrivNat & \smOffPrivMpjpeL & \smOffPrivDrift \\
Uni-SuperMimic (WM, Full-DR, $n{=}3$)~\cite{motphys2026unisupermimic} & $1{\times}$H200 $\cdot$ $\usmDrWall\,\text{h}$ & \usmDrSm & \usmDrStrict & \usmDrLafLoc & \usmDrLafDrift & \textbf{\usmDrLafJerk} & \usmDrUni & \usmDrNat & \usmDrMpjpeL & \usmDrDrift \\
PartyMimic (WM, PD-Align, $n{=}3$)~\cite{roboparty2026partymimic} & $1{\times}$H200 $\cdot$ $\partyWall\,\text{h}$ & \textbf{\partySm} & \partyStrict & \partyLafLoc & \partyLafDrift & \partyLafJerk & \textbf{\partyUni} & \partyNat & \partyMpjpeL & \partyDrift \\
\methodname{} (+Strong-DR, EMA, $n{=}2$) & $1{\times}$H200 $\cdot$ $\fmRobWall\,\text{h}$ & \fmRobSm & \fmRobStrict & \fmRobLafLoc & \fmRobLafDrift & \fmRobLafJerk & \textbf{\fmRobUni} & \fmRobNat & \fmRobMpjpeL & \fmRobDrift \\
\textbf{\methodname{} (Default, EMA, $n{=}3$)} & $1{\times}$H200 $\cdot$ $\fmWall\,\text{h}$ & \fmSm & \textbf{\fmStrict} & \textbf{\fmLafLoc} & \textbf{\fmLafDrift} & \fmLafJerk & \fmUni & \textbf{\fmNat} & \textbf{\fmMpjpeL} & \textbf{\fmDrift} \\
\midrule
\multicolumn{11}{@{}l}{\textit{Single-H200 Compute-Budget Anchors (\methodname{}, EMA, $n{=}2$; full scaling curve incl.\ $6.0\,\text{h}$ in Fig.~\ref{fig:scaling}a)}} \\
\methodname{} ($0.25\,\text{h}$, EMA) & $1{\times}$H200 $\cdot$ $\fmFifteenWall\,\text{h}$ & \fmFifteenSm & \fmFifteenStrict & \fmFifteenLafLoc & \fmFifteenLafDrift & \fmFifteenLafJerk & \fmFifteenUni & \fmFifteenNat & \fmFifteenMpjpeL & \fmFifteenDrift \\
\methodname{} ($3.00\,\text{h}$, EMA) & $1{\times}$H200 $\cdot$ $\fmThreeHWall\,\text{h}$ & \fmThreeHSm & \fmThreeHStrict & \fmThreeHLafLoc & \fmThreeHLafDrift & \fmThreeHLafJerk & \fmThreeHUni & \fmThreeHNat & \fmThreeHMpjpeL & \fmThreeHDrift \\
\bottomrule
\end{tabular}\par\vspace{0.30em}
\begin{minipage}{0.96\textwidth}
\scriptsize All non-official rows train on the clean $\numCleanFlatClips$-clip library under locked deterministic evaluation (seed/reset protocol in Appendix~\ref{app:paired}). LAFAN1-$\numLafanClips$ columns use the evaluator's default scene friction; the stress suite (Table~\ref{tab:stress}), ablations (Table~\ref{tab:ablations}), and discount sweep (Fig.~\ref{fig:scaling}b) instead override floor and foot-contact friction to $\mu\!=\!1.0$ for nominal C0, shifting the identical checkpoints from $\fmStrict$ to $\stFmCZero$ Strict for \methodname{} (SONIC: $\sonicStrict$ to $\stSonicCZero$). The $\fmVsPartyDriftDropPct\%$ drift reduction vs.\ PartyMimic uses unrounded means ($136.32$ vs.\ $56.01\,\text{mm}$). $^\dagger$Official $611\,\text{h}$ motion-corpus release; external world-model (WM) rows in the frozen simulator use PD-Align (PartyMimic native-engine vs.\ PD-Align sanity bound in Table~\ref{tab:app_stress}). $^\ddagger$Intermediate checkpoint of the single $10\,\text{h}$ Same-MDP PPO run. $^\S$Official SuperMimic (run unmodified for $1.50\,\text{h}$ pure training on $1{\times}\text{H200}$, $\approx\!44\text{k}$--$46\text{k}$ steps, $n{=}2$) is evaluated natively in its original simulator and evaluator under nominal DR, zero observation/action noise, and deterministic frame-$0$ resets using identical kinematic and $30$-body jerk definitions (Priv.\ uses privileged state input); note cross-simulator parity relative to frozen-simulator rows. Bold marks best strictly within the equal-budget $1.50\,\text{h}$ H200 frozen-simulator proprioceptive group (paired $\Delta$drift CIs in Fig.~\ref{fig:stress_pareto}b, Table~\ref{tab:app_paired}).
\end{minipage}
\vspace{-0.65em}
\end{table*}

\section{Experiments}
\label{sec:exp}

\subsection{Experimental Setup, Benchmark Protocol, and PD Alignment}
\label{sec:eval_proto}

\textbf{Benchmarks, Formal Metrics, and Timing.} Unless noted otherwise, all flat Unitree~G1 ($n_q\!=\!29$ DoF, $35.0\,\text{kg}$) runs operated at $50\,\text{Hz}$ control ($\Delta t\!=\!20\,\text{ms}$) over $200\,\text{Hz}$ rigid-body physics, pairing a $\actorDimGOne\text{D}$ proprioceptive actor ($1.0\,\text{s}$ multiscale lookahead) with a $\criticDimGOne\text{D}$ privileged critic (full layouts and hyperparameters in Tables~\ref{tab:app_obs}--\ref{tab:app_rewards}). Evaluation spans five suites: (i)~\textbf{Clean Full-Library Coverage} from BONES-SEED~\cite{bones2026seed} ($\numCleanFlatClips$ flat clips, unified across the main benchmark, ablations, terrain, and consumer-GPU rows; EngineAI~T800 and workstation tiers use an earlier $129{,}780$-clip corpus snapshot in Tables~\ref{tab:t800} and~\ref{tab:app_workstation}; corpus summary in Table~\ref{tab:app_reference}); (ii)~\textbf{$\numCleanFlatActors$-Actor Unseen-Actor Split} ($\numCleanFlatTrainActors$ train / $\numCleanFlatValActors$ val / $\numCleanFlatTestActors$ unseen test actors; zero actor, clip-ID, or mirror-family overlap); (iii)~\textbf{LAFAN1-$\numLafanClips$ (Training-Excluded Dev)}, chunked into $10\,\text{s}$ windows from $\numLafanRawClips$ clips (dropping $\lafanTailDropPct\%$ tails) and marked \emph{dev} because it guided $\gamma$ and budget selection; (iv)~\textbf{Out-of-Distribution (OOD) Suites}, comprising un-chunked \textbf{LAFAN-$\numLafanRawClips$} ($102$--$273\,\text{s}$, zero resets) and unseen external \textbf{MotionDecode-$\numMotionDecodeClips$}~\cite{cmrobot2026motiondecode} ($228$ clips with file-integrity SHA-256 verification and distinct-source/motion-name deduplication confirming zero overlap with BONES-SEED or LAFAN1); and (v)~a \textbf{Ten-Condition Stress Suite} (C0--C7, with C1 and C5 split into a/b; Table~\ref{tab:app_stress}) reusing LAFAN1-$\numLafanClips$ windows. Formally, \emph{fall-free completion} (Uni\% / Pass) requires $|\Delta z_{\mathrm{root}}|\!\le\!0.25\,\text{m}$ and pelvis-tilt $|R_{\mathrm{pelvis}}[2,2] - R_{\mathrm{ref}}[2,2]|\!\le\!0.8$ on every step; \emph{strict kinematic completion} (Strict\%) additionally bounds vertical error ($\le\!0.15\,\text{m}$ upright; $\le\!0.75\,\text{m}$ when EMA reference height $<\!0.5\,\text{m}$), root orientation squared angle ($\le\!0.2$), and $3\text{D}$ foot error ($\le\!0.20\,\text{m}$). Over each clip's surviving prefix $\mathcal{T}_{\mathrm{surv}}$ (excluding any failing step), pelvis-frame $14$-body local error $\mathrm{L\text{-}MPJPE}\!=\!|\mathcal{T}_{\mathrm{surv}}|^{-1}\sum_{t}\frac{1}{14}\sum_{b}\|\mathbf{p}_{t,b}^{\mathrm{loc}}-\mathbf{p}_{t,b}^{\mathrm{loc}*}\|_2$, $3\text{D}$ global root drift $\mathrm{Drift}\!=\!|\mathcal{T}_{\mathrm{surv}}|^{-1}\sum_{t}\|\mathbf{p}_{t}^{\mathrm{root}}-\mathbf{p}_{t}^{\mathrm{root}*}\|_2$ (with terminal value reported as Drift End), and $30$-body $3\text{D}$ jerk ($\mathrm{m/s^3}$) are averaged per clip and then equally across clips. Except where explicitly marked for the original SuperMimic native-simulator rows, all main and OOD rows execute locked deterministic rollouts under a frozen UniLab simulator~\cite{motphys2025unilab} averaged over $n$ training seeds (seed/reset protocol and software stack in Appendix~\ref{app:paired} and Table~\ref{tab:app_reference}). Pure training wall-clock time excludes data loading, CUDA-graph compilation, warm-up, and offline evaluation (total wall time is also listed for consumer runs). Table~\ref{tab:main} evaluates LAFAN1-$\numLafanClips$ under the evaluator's default scene friction, whereas the stress suite (Table~\ref{tab:stress}), ablations (Table~\ref{tab:ablations}), and discount sweep (Fig.~\ref{fig:scaling}b) explicitly override floor and foot-contact friction to $\mu\!=\!1.0$ for nominal C0, shifting the identical checkpoints from $\fmStrict$ to $\stFmCZero$ Strict for \methodname{} (SONIC: $\sonicStrict$ to $\stSonicCZero$). Earlier-snapshot training studies are reported in separate tables, while cached earlier-snapshot baseline trajectories appear only where marked in paired CIs (Table~\ref{tab:app_paired}).

\textbf{PD Alignment and Actuator Torque Contract.} Evaluating external checkpoints on our frozen engine without matching training gains and action scales artificially depressed strict coverage by $7$--$14$ percentage points (pp) in archived diagnostics (PartyMimic dropped from $\legPartyPdNat\%$ to $\legPartyUnalignedNat\%$, and Uni-SuperMimic Full-DR from $\legUsmDrPdNat\%$ to $\legUsmDrUnalignedNat\%$). Our PD-Align protocol maps per-joint action scales so one unit action produces each baseline's native $K_p \cdot s_a$ torque increment while preserving its native $K_p$, $K_d$, torque limits $\boldsymbol{\tau}_{\max}$, and rotor armatures. On the archived $\numBonesClips$-clip corpus ($1.50\,\text{h}$, $n{=}2$), PartyMimic evaluated in its native engine versus PD-Aligned UniLab agreed within $0.21\,\text{pp}$ Strict ($\partyNatEngStr\%$ vs.\ $\partyArchPdStr\%$) and $0.8\,\text{mm}$ drift ($\partyNatEngDrift$ vs.\ $\partyArchPdDrift\,\text{mm}$; and $\partyNatEngLafStr$ vs.\ $\partyArchPdLafStr$ Strict on LAFAN1-$\numLafanClips$; Table~\ref{tab:app_stress}), confirming that PD-Align does not artificially inflate drift. One hardware-relevant asymmetry must be disclosed explicitly: our frozen simulation benchmark inherits the SONIC/SuperMimic G1 actuator specification ($139\,\text{Nm}$ hip pitch, $50\,\text{Nm}$ ankle/waist), whereas external world-model baselines ($88\,\text{Nm}$ hip pitch) and official Unitree~G1 29-DoF physical hardware ($88\,\text{Nm}$ hip pitch, $35\,\text{Nm}$ single-axis parallel ankle/waist rating) use lower torque ratings (Table~\ref{tab:app_stress}). Unit-action torque increments on hip pitch are $34.8\,\text{Nm}$ ($139\,\text{Nm}$ limit) versus $22.0\,\text{Nm}$ ($88\,\text{Nm}$ limit), both $\approx\!25\%$ of their respective ceilings; while PD-Align removes scaling mismatch, the $139$ vs.\ $88\,\text{Nm}$ authority asymmetry remains part of cross-codebase differences and informs our physical deployment design (Section~\ref{sec:exp_realrobot}).

\subsection{Main Benchmark, Stress Tests, OOD, and Unseen Actors}
\label{sec:exp_main}

\begin{figure*}[t]
\centering
\includegraphics[width=\textwidth]{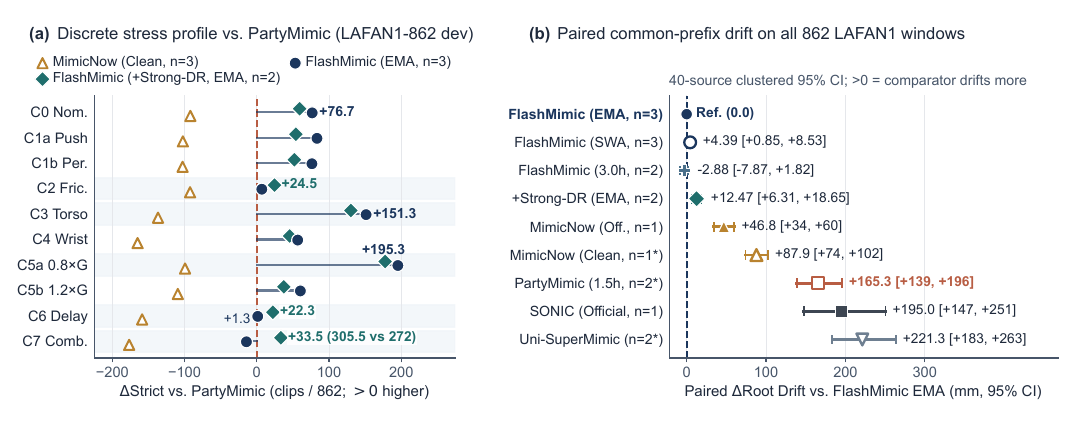}
\vspace{-1.4em}
\caption{\textbf{Discrete ten-condition stress deltas and paired LAFAN1-$\numLafanClips$ root-drift forest plot.} \emph{(a)} Strict completion delta vs.\ equal-budget PartyMimic ($n{=}3$) across C0--C7 (Table~\ref{tab:stress}): default \methodname{} EMA ($n{=}3$) leads on $8/10$ conditions ($+\fmVsPartyCFiveAGain$ on C5a, $+\fmVsPartyCThreeGain$ on C3, coinciding with the $139$ vs.\ $88\,\text{Nm}$ actuator asymmetry), ties on C6 ($+1.3$, within PartyMimic's seed range), and trails on C7, whereas \methodname{} (+Strong-DR, EMA, $n{=}2$) leads across all $10/10$ conditions ($+\robVsPartyCTwoGain$ on C2, $+\robVsPartyCSixGain$ on C6 with zero seed overlap, and $+\robVsPartyCSevenGain$ on C7; PartyMimic retains slightly higher C7 fall-free Uni\%: $\stPtwoCSevenUniPct\%$ vs.\ $\stRobECSevenUniPct\%$). \emph{(b)} Paired common-prefix $\Delta$root drift ($40$-source clustered $95\%$ CI) on all $\numLafanClips$ windows ($^\ast$cached deterministic baseline subset, Table~\ref{tab:app_paired}): PartyMimic drifts $\lEightpartyPtwoPwDrift\,\text{mm}$ $[\lEightpartyPtwoPwDriftLo, \lEightpartyPtwoPwDriftHi]$ more than \methodname{} EMA ($n{=}3$).}
\label{fig:stress_pareto}
\vspace{-0.5em}
\end{figure*}

\textbf{Equal-Budget Coverage and Complementarity.} At matched single-GPU compute, off-policy MFRL inside rigid-body physics achieves tighter spatial tracking and lower root drift than equal-budget world models, while world models retain complementary advantages in rapid initial coverage and supine floor recovery (Table~\ref{tab:main}, Fig.~\ref{fig:teaser}b, Fig.~\ref{fig:stress_pareto}b). Across the clean $\numCleanFlatClips$-clip library in $\fmWall\,\text{h}$ on one H200, \methodname{} EMA ($n{=}3$) reaches $\fmUni\%$ fall-free completion, $\fmNat\%$ strict coverage, $\fmMpjpeL\,\text{mm}$ local error, and $\fmFlipFortyTwo/42$ acrobatic flips while cutting mean global root drift by $\fmVsPartyDriftDropPct\%$ relative to equal-budget PartyMimic ($\fmDrift$ vs.\ $\partyDrift\,\text{mm}$), and well below Official SuperMimic (proprio $\smOffPropMpjpeL / \smOffPropDrift\,\text{mm}$, privileged $\smOffPrivMpjpeL / \smOffPrivDrift\,\text{mm}$ in its native evaluator), $1.00\,\text{h}$ SuperMimic-Speedrun ($\smSrMpjpeL / \smSrDrift\,\text{mm}$), and Uni-SuperMimic Full-DR ($\usmDrMpjpeL / \usmDrDrift\,\text{mm}$). On LAFAN1-$\numLafanClips$, it adds $+\fmVsPartyStrictGain$ strict completions over PartyMimic with a common-prefix paired drift gap of $\lEightpartyPtwoPwDrift$ $[\lEightpartyPtwoPwDriftLo, \lEightpartyPtwoPwDriftHi]\,\text{mm}$ (cached baseline subset; Fig.~\ref{fig:stress_pareto}b, Table~\ref{tab:app_paired}). By contrast, single-GPU Same-MDP PPO (hyperparameters tuned via a $12$-run RTX~4090 sweep; Table~\ref{tab:app_rewards}) reaches $\ppoOneFiveNat\%$ strict coverage at $1.5\,\text{h}$ and $\ppoNat\%$ after $10\,\text{h}$. Conversely, PartyMimic ties $+$Strong-DR at $\partyUni\%$ fall-free coverage with slightly higher LAFAN Pass, while $15\,\text{min}$ clean MimicNow on one RTX~5090 ($6\times$ shorter wall-clock budget) also reaches $\mimicNowAUni\%$ fall-free coverage at higher local error and drift.

\textbf{Confounders.} Table~\ref{tab:main}'s global root-drift gap reflects the complete system recipe rather than an isolated model-free versus model-based effect because three confounders co-vary across codebases: (i)~\methodname{} includes explicit root XY displacement and velocity terms in Ch.~$0$ whose weighting differs across external codebases; (ii)~cross-simulator contact differences remain even though PD-Align agrees within $0.8\,\text{mm}$ of PartyMimic's native engine (Table~\ref{tab:app_stress}); and (iii)~the $139$ vs.\ $88\,\text{Nm}$ hip-pitch torque-limit difference grants higher peak authority to our frozen benchmark. Even after removing all three confounders under the matched same-engine flat anchor in Section~\ref{sec:exp_controlled_wm} (Table~\ref{tab:controlled_wm}, $n{=}2$), \methodname{} retains $40\%$ lower root drift than World Model $+$ BPTT ($\cwFlatMfDrift\pm\cwFlatMfDriftHr$ vs.\ $\cwFlatWmDrift\pm\cwFlatWmDriftHr\,\text{mm}$, and below the faster un-gated WM reference's $\cwLegFlatWmDrift\,\text{mm}$); because an initial uniform-discount MF run drifted $\cwLegFlatMfDrift\,\text{mm}$, low flat-ground drift combines direct rigid-body rollouts with decoupled root-channel discounting, whereas the model-free margin widens further under discontinuous contacts and unobservable disturbances.

\textbf{Perturbation Stress Suite.} Applying identical physical perturbations across all methods over ten conditions (C0--C7, with C1 and C5 split into a/b and nominal C0 overriding floor/foot friction to $\mu\!=\!1.0$) reveals both disturbance resilience and clear attribution boundaries (Table~\ref{tab:stress}, Fig.~\ref{fig:stress_pareto}a). Under weakened actuator gains (C5a, $0.8\times$) and torso overload (C3), PartyMimic, MimicNow, and SuperMimic-Speedrun drop by $32\%$--$53\%$ on C5a (while Uni-SuperMimic changes by only $3.5\%$ from a lower nominal C0), whereas default \methodname{} EMA leads equal-budget PartyMimic on $8/10$ conditions ($+\fmVsPartyCFiveAGain$ clips on C5a, $+\fmVsPartyCThreeGain$ on C3), is statistically tied on C6 ($+1.3$, within PartyMimic's $487$--$503$ seed range), and trails under compound stress (C7). The C5a/C3 margins coincide with the actuator-specification asymmetry of Section~\ref{sec:eval_proto} ($139$ vs.\ $88\,\text{Nm}$ hip pitch; $K_p\!=\!99.1$ vs.\ $40.2\,\text{Nm/rad}$): SONIC, which shares our $139\,\text{Nm}$ specification, likewise degrades only $9\%$ on C5a ($\stSonicCZero\!\to\!\stSonicCFiveA$), so these margins should not be attributed to the learning paradigm alone. Compared against the cluster-trained official SONIC release ($\sim\!\sonicGpuhK\,\text{GPU-h}$, $611\,\text{h}$ corpus), SONIC retains higher strict completion on $8/10$ conditions, whereas single-GPU $1.5\,\text{h}$ \methodname{} leads on delay (C6: $\stFmCSix$ vs.\ $\stSonicCSix$) and compound stress (C7: $\stFmCSeven$ vs.\ $\stSonicCSeven$). Activating \methodstrongdr{} (jointly widening low-friction and wrist-load randomization alongside curriculum control delay within the identical architecture) leads equal-budget PartyMimic across all $10/10$ conditions ($91.0\%$ EMA / $91.4\%$ SWA mean $10$-condition fall-free completion; C6 $\stRobECSix$ [seeds $516$--$522$] cleanly above PartyMimic $\stPtwoCSix$ [$487$--$503$]; C7 $\stRobECSeven$ EMA / $\stRobSCSeven$ SWA vs.\ $\stPtwoCSeven$), with PartyMimic retaining a small edge only in C7 fall-free survival ($\stPtwoCSevenUniPct\%$ vs.\ $\stRobECSevenUniPct\%$ EMA / $\stRobSCSevenUniPct\%$ SWA; SONIC $\stSonicCSevenUniPct\%$).

\begin{table*}[t]
\centering
\caption{Ten-condition perturbation stress suite on LAFAN1-$\numLafanClips$ (dev, Strict completions / $\numLafanClips$, clean corpus).}
\label{tab:stress}
\vspace{-0.35em}
\setlength{\tabcolsep}{3.0pt}
\renewcommand{\arraystretch}{1.03}
\scriptsize
\begin{tabular}{@{}llccccccccccc@{}}
\toprule
& \textbf{Weights} & & \textbf{C0} & \textbf{C1a} & \textbf{C1b} & \textbf{C2} & \textbf{C3} & \textbf{C4} & \textbf{C5a} & \textbf{C5b} & \textbf{C6} & \textbf{C7} \\
\textbf{Method (Budget)} & \textbf{/ Protocol} & $n$ & Nom. & Push & Per. & Fric. & Torso & Wrist & $0.8\times$G & $1.2\times$G & Delay & Comb. \\
\midrule
SONIC (Official, $21\text{k}$ GPU-h)$^\ddagger$~\cite{luo2025sonic} & Release & $1$ & \stSonicCZero & \stSonicCOneA & \stSonicCOneB & \stSonicCTwo & \stSonicCThree & \stSonicCFour & \stSonicCFiveA & \stSonicCFiveB & \stSonicCSix & \stSonicCSeven \\
\midrule
Same-MDP PPO ($1.5\,\text{h}$ ckpt) & Frozen & $1$ & \stPpoOneFiveCZero & \stPpoOneFiveCOneA & \stPpoOneFiveCOneB & \stPpoOneFiveCTwo & \stPpoOneFiveCThree & \stPpoOneFiveCFour & \stPpoOneFiveCFiveA & \stPpoOneFiveCFiveB & \stPpoOneFiveCSix & \stPpoOneFiveCSeven \\
Same-MDP PPO ($10.0\,\text{h}$) & Frozen & $1$ & \stPpoTenCZero & \stPpoTenCOneA & \stPpoTenCOneB & \stPpoTenCTwo & \stPpoTenCThree & \stPpoTenCFour & \stPpoTenCFiveA & \stPpoTenCFiveB & \stPpoTenCSix & \stPpoTenCSeven \\
Uni-SuperMimic (WM, Full-DR, $1.5\,\text{h}$) & PD-Align & $3$ & \stUsmDrCZero & \stUsmDrCOneA & \stUsmDrCOneB & \stUsmDrCTwo & \stUsmDrCThree & \stUsmDrCFour & \stUsmDrCFiveA & \stUsmDrCFiveB & \stUsmDrCSix & \stUsmDrCSeven \\
SuperMimic-Speedrun (WM, $1.0\,\text{h}$) & PD-Align & $2$ & \stSmSrCZero & \stSmSrCOneA & \stSmSrCOneB & \stSmSrCTwo & \stSmSrCThree & \stSmSrCFour & \stSmSrCFiveA & \stSmSrCFiveB & \stSmSrCSix & \stSmSrCSeven \\
MimicNow (WM, Clean, $0.25\,\text{h}$, 5090) & PD-Align & $3$ & \stMnACZero & \stMnACOneA & \stMnACOneB & \stMnACTwo & \stMnACThree & \stMnACFour & \stMnACFiveA & \stMnACFiveB & \stMnACSix & \stMnACSeven \\
PartyMimic (WM, $1.5\,\text{h}$) & PD-Align & $3$ & \stPtwoCZero & \stPtwoCOneA & \stPtwoCOneB & \stPtwoCTwo & \stPtwoCThree & \stPtwoCFour & \stPtwoCFiveA & \stPtwoCFiveB & \stPtwoCSix & \stPtwoCSeven \\
\midrule
\textbf{\methodname{} (Default, $1.5\,\text{h}$)} & EMA & $3$ & \stFmCZero & \textbf{\stFmCOneA} & \stFmCOneB & \stFmCTwo & \textbf{\stFmCThree} & \stFmCFour & \stFmCFiveA & \textbf{\stFmCFiveB} & \stFmCSix & \stFmCSeven \\
\methodname{} (Default, $1.5\,\text{h}$) & SWA & $3$ & \textbf{\stFmsCZero} & \stFmsCOneA & \textbf{\stFmsCOneB} & \stFmsCTwo & \stFmsCThree & \textbf{\stFmsCFour} & \textbf{\stFmsCFiveA} & \textbf{\stFmsCFiveB} & \stFmsCSix & \stFmsCSeven \\
\textbf{\methodname{} (+Strong-DR, $1.5\,\text{h}$)} & EMA & $2$ & \stRobECZero & \stRobECOneA & \stRobECOneB & \stRobECTwo & \stRobECThree & \stRobECFour & \stRobECFiveA & \stRobECFiveB & \textbf{\stRobECSix} & \stRobECSeven$^\dagger$ \\
\methodname{} (+Strong-DR, $1.5\,\text{h}$) & SWA & $2$ & \stRobSCZero & \stRobSCOneA & \stRobSCOneB & \textbf{\stRobSCTwo} & \stRobSCThree & \stRobSCFour & \stRobSCFiveA & \stRobSCFiveB & \stRobSCSix & \textbf{\stRobSCSeven}$^\dagger$ \\
\midrule
\methodname{} ($3.0\,\text{h}$, scaling anchor) & EMA & $2$ & \stFmThreeHCZero & \stFmThreeHCOneA & \stFmThreeHCOneB & \stFmThreeHCTwo & \stFmThreeHCThree & \stFmThreeHCFour & \stFmThreeHCFiveA & \stFmThreeHCFiveB & \stFmThreeHCSix & \stFmThreeHCSeven \\
\bottomrule
\end{tabular}\par\vspace{0.30em}
\begin{minipage}{0.94\textwidth}
\scriptsize One deterministic pass per training seed (seed/reset protocol in Appendix~\ref{app:paired}; C1a averages $+X,-X,+Y$) with floor and foot-contact friction explicitly overridden to $\mu\!=\!1.0$ for nominal C0, shifting the identical checkpoints from Table~\ref{tab:main}'s default-scene scores ($\fmStrict\!\to\!\stFmCZero$ for \methodname{}; $\sonicStrict\!\to\!\stSonicCZero$ for SONIC). Bold marks best strictly within equal-budget $1.5\,\text{h}$ single-GPU rows ($^\ddagger$cluster-trained SONIC release, C7 fall-free Uni $\stSonicCSevenUniPct\%$, and $3.0\,\text{h}$ anchor excluded). C5a/C3 margins over external WMs coincide with the $139$ vs.\ $88\,\text{Nm}$ ($K_p$ $99.1$ vs.\ $40.2$) actuator asymmetry (Section~\ref{sec:eval_proto}); on C6 delay, default EMA ($\stFmCSix$) ties PartyMimic ($\stPtwoCSix$, seed range $487$--$503$), whereas $+$Strong-DR EMA ($\stRobECSix$, seeds $516$--$522$) separates cleanly above it. $^\dagger$On C7 fall-free Uni\%, PartyMimic retains $\stPtwoCSevenUniPct\%$ vs.\ $+$Strong-DR EMA $\stRobECSevenUniPct\%$ / SWA $\stRobSCSevenUniPct\%$ ($10$-condition mean Uni\% $91.0\%$ EMA / $91.4\%$ SWA; parameters in Table~\ref{tab:app_stress}).
\end{minipage}
\vspace{-0.65em}
\end{table*}

\textbf{OOD and Unseen-Actor Generalization.} Across multi-minute rollouts, unseen external corpora, and held-out actors, \methodname{} sustains the lowest global root drift while world models retain higher survival on supine floor recovery (full breakdowns in Appendix~\ref{app:paired}, Tables~\ref{tab:unseen_actor}--\ref{tab:long_ood}). On un-chunked LAFAN-$\numLafanRawClips$, \methodstrongdr{} EMA reaches $\lFourfmRobEmaUni\%$ fall-free completion ($\lFourfmRobEmaSurv\,\text{s}$ mean survival, exceeding equal-budget PartyMimic $\lFourpartyPtwoUni\%$ and clean MimicNow $\lFourmimicNowAUni\%$, and comparable to official MimicNow $\lFourmimicNowUni\%$), default EMA achieves the highest clean single-GPU Strict completion ($\lFourfmEmaStr\%$), and default SWA attains the lowest local error ($\lFourfmSwaLoc\,\text{mm}$) and terminal drift ($\lFourfmSwaDriftEnd\,\text{mm}$). On unseen MotionDecode-$\numMotionDecodeClips$, default EMA achieves the lowest overall root drift among all compared methods ($\mdfmEmaDrift$ vs.\ $330$--$1{,}008\,\text{mm}$; $\mdFmVsPartyDriftRatio\times$ below equal-budget PartyMimic's $\mdpartyPtwoDrift\,\text{mm}$; \methodstrongdr{} reaches $\mdfmRobEmaDrift\,\text{mm}$ drift and $\mdfmRobEmaLoc\,\text{mm}$ L-MPJPE); at the same time, flat-trained \methodname{}'s overall MotionDecode-$\numMotionDecodeClips$ macro fall-free survival ($\mdfmEmaMacUni\%$) trails the world-model baselines ($\mdmimicNowAMacUni\%$--$\mdpartyPtwoMacUni\%$), pulled down primarily by supine/kneeling Ground-$60$ recovery ($\mdfmEmaGround\%$ EMA / $\mdfmRobSwaGround\%$ $+$Strong-DR SWA vs.\ PartyMimic $\mdpartyPtwoGround\%$ and clean MimicNow $\mdmimicNowAGround\%$; Section~\ref{sec:exp_controlled_wm} separately examines floor recovery under a matched same-engine, self-collision-enabled protocol). On the $\numCleanFlatActors$-actor zero-leak split ($\numCleanFlatTestActors$ unseen test actors, $\numCleanFlatTestClips$ clips), \methodname{} reaches $\tbfmEmaTestUni\%$ EMA / $\tbfmSwaTestUni\%$ SWA fall-free completion, $\tbfmEmaTestStr\%$ strict completion, $\tbfmEmaTestLoc\,\text{mm}$ L-MPJPE, and $\tbFmVsPartyDriftRatio\times$ lower drift ($\tbfmEmaTestDrift$ vs.\ $\tbpartyTestDrift\,\text{mm}$; recomputing aggregate coverage weights from training clips alone shifts the normalized bin distribution by $\trackbMcTv$ in total variation [TV], Appendix~\ref{app:paired}).

\subsection{Compute--Quality Curve, Discount Sweep, and Ablations}
\label{sec:exp_ablation}

\begin{figure*}[t]
\centering
\includegraphics[width=\textwidth]{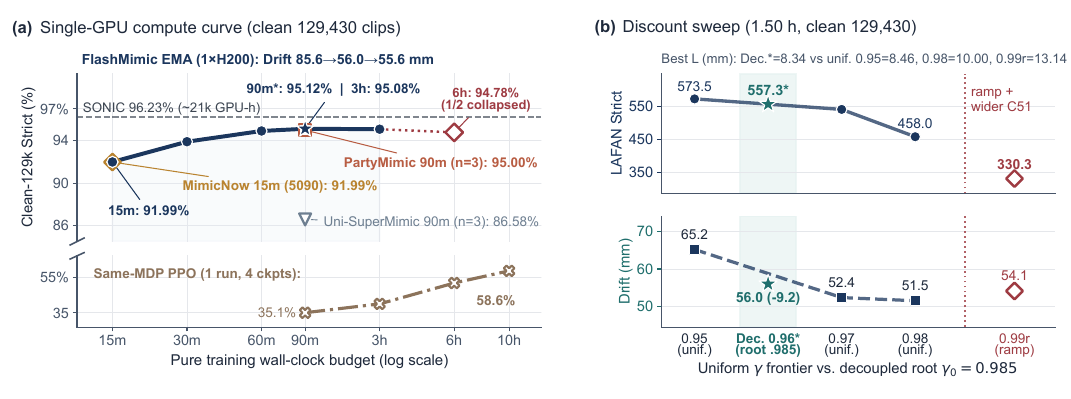}
\vspace{-1.4em}
\caption{\textbf{Single-GPU compute--quality curve and clean-corpus discount sweep ($1{\times}\text{H200}$).} \emph{(a)} Clean-corpus ($\numCleanFlatClips$ clips) Strict\% vs.\ pure wall-clock budget (broken lower band: four checkpoints from one $10\,\text{h}$ Same-MDP PPO run, $\ppoOneFiveNat\%\!\to\!\ppoNat\%$): \methodname{} EMA rises cleanly from $\fmFifteenNat\%$ ($15\,\text{min}$) to $\fmNat\%$ ($90\,\text{min}$, $n{=}3$) and $\fmThreeHNat\%$ ($3\,\text{h}$, $n{=}2$; drift $\fmFifteenDrift\!\to\!\fmDrift/\fmThreeHDrift\,\text{mm}$). At $6\,\text{h}$, the hollow diamond marks the $1/2$ healthy seed ($\fmSixHHealthyUni\%$ Uni / $\fmSixHHealthyNat\%$ Strict) while the other $1/2$ seed destabilized at late-window smoothing ramp onset ($\fmSixHCollapsedUni\%$ Uni), identifying $1.5$--$3.0\,\text{h}$ as the efficiency--stability sweet spot alongside PartyMimic ($n{=}3$), Uni-SuperMimic (Full-DR, $n{=}3$), MimicNow ($1{\times}\text{RTX~5090}$, $n{=}3$), and SONIC ($\sim\!\sonicGpuhK\,\text{GPU-h}$, $168\,\text{h}$ wall). \emph{(b)} Clean-corpus ($\numCleanFlatClips$ clips) $1.50\,\text{h}$ discount sweep ($n{=}2$ EMA; LAFAN1-$\numLafanClips$ at $\mu\!=\!1.0$): uniform scalar $\gamma\in\{0.95, 0.97, 0.98, 0.99\text{r}\}$ ($0.99\text{r}$ co-varies a ramp with widened C51 supports) traces the drift--precision tradeoff, while the decoupled root-channel star ($\gamma_0{=}0.985$ co-varied with $s_0{=}0.48$; local $\gamma{=}0.96$) moves beyond the uniform-$\gamma$ drift--precision frontier, cutting $-\uDecDriftDropVsNineFive\,\text{mm}$ drift vs.\ $\gamma{=}0.95$ with the lowest L-MPJPE ($\uNineSixMpjpe\,\text{mm}$; uniform $\gamma{=}0.95$ retains higher LAFAN1-$\numLafanClips$ Strict, $\uNineFiveStrict$ vs.\ $\uNineSixStrict$).}
\label{fig:scaling}
\vspace{-0.5em}
\end{figure*}

\textbf{Compute Frontier and Discount Sweep.} Off-policy sample reuse produces a steep single-GPU compute frontier, while per-channel horizon decoupling substantially improves the local-precision--root-drift tradeoff over uniform scalar discounts (Fig.~\ref{fig:scaling}). At $15\,\text{min}$ on one higher-throughput H200 ($\approx\!2.1\times$ the RTX~5090 update rate in Table~\ref{tab:rtx4090}), \methodname{} matches $15\,\text{min}$ RTX~5090 MimicNow on clean strict coverage ($\fmFifteenNat\%$ vs.\ $\mimicNowANat\%$) at less than half the local error ($\fmFifteenMpjpeL$ vs.\ $\mimicNowAMpjpeL\,\text{mm}$), rises monotonically to $\fmNat\%$ at $1.50\,\text{h}$ ($\fmDrift\,\text{mm}$ drift), and stays stable at $3.00\,\text{h}$ ($\fmThreeHUni\%$ Uni / $\fmThreeHNat\%$ Strict / $\fmThreeHDrift\,\text{mm}$ drift, $42/42$ flips), establishing $1.5$--$3.0\,\text{h}$ as the efficiency--stability sweet spot. Extending single-stage annealing to $6.00\,\text{h}$ revealed an important instability boundary: $1/2$ seeds converged cleanly ($\fmSixHHealthyUni\%$ Uni / $\fmSixHHealthyNat\%$ Strict, $\fmSixHMpjpeL\,\text{mm}$ L-MPJPE, $\fmSixHDrift\,\text{mm}$ drift) while the other $1/2$ destabilized immediately after late-window smoothing ramp onset ($\fmSixHCollapsedUni\%$ Uni; marked explicitly in Fig.~\ref{fig:scaling}a, with Table~\ref{tab:main} reporting the zero-collapse $0.25\,\text{h}$ and $3.00\,\text{h}$ anchors). Across the clean $\numCleanFlatClips$-clip $1.50\,\text{h}$ discount sweep (Fig.~\ref{fig:scaling}b), uniform scalar $\gamma\in\{0.95, 0.97, 0.98, 0.99\text{r}\}$ ($n{=}2$; $0.99\text{r}$ co-varies a ramp with widened C51 supports) traces the classical horizon tradeoff: increasing scalar $\gamma$ lowers root drift from $\uNineFiveDrift$ to $\uNineEightDrift\,\text{mm}$ ($\gamma\!=\!0.98$) at the cost of LAFAN1-$\numLafanClips$ Strict ($\uNineFiveStrict\!\to\!\uNineEightStrict$ / $\uNineNineStrict$) and local error ($\uNineFiveMpjpe\!\to\!\uNineEightMpjpe$ / $\uNineNineMpjpe\,\text{mm}$). Decoupling the root channel to $\gamma_0\!=\!0.985$ together with $s_0\!=\!0.48$ while keeping local channels at short $\gamma\!=\!0.96$ ($\Delta t/(1-\gamma)\!=\!0.50\,\text{s}$, paired with the $1.0\,\text{s}$ lookahead $g_t$) moves beyond the uniform-$\gamma$ frontier in the drift--precision plane, cutting $-\uDecDriftDropVsNineFive\,\text{mm}$ root drift versus uniform $\gamma\!=\!0.95$ ($\uNineSixDrift$ vs.\ $\uNineFiveDrift\,\text{mm}$) with the lowest local error of all five settings ($\uNineSixMpjpe\,\text{mm}$), whereas uniform $\gamma\!=\!0.95$ retains higher LAFAN1-$\numLafanClips$ Strict ($\uNineFiveStrict$ vs.\ $\uNineSixStrict$) and clean Strict ($\uNineFiveNat\%$ vs.\ $\uNineSixNat\%$); because $s_0\!=\!0.48$ co-varies with $\gamma_0\!=\!0.985$, this arm tests the joint root-channel design rather than $\gamma_0$ alone.

\textbf{Nine-Arm Component Ablations.} Controlled $1.50\,\text{h}$ contrasts on the clean $\numCleanFlatClips$-clip library show how distinct algorithmic and systems mechanisms jointly support fine tracking, acrobatic skill coverage, and single-GPU speed (Table~\ref{tab:ablations}). Among the seven single-component toggles, removing Prototype Hard-Tail resampling collapses completion on the $42$-clip acrobatic flip subset completely from $\abRefFlip/42$ to $\abProtoFlip/42$ (while lowering LAFAN1-$\numLafanClips$ Pass by $11.5$ clips); removing Eq.~(\ref{eq:dual_kernel})'s dual-scale kernel causes the steepest kinematic precision drop ($+\abDualMpjpeDelta\,\text{mm}$ clean L-MPJPE to $\abDualMpjpe\,\text{mm}$, $-\abDualLafDelta$ LAFAN1-$\numLafanClips$ Strict clips), though \emph{w/o Dual-Scale Kernel} achieves lower LAFAN drift ($168.1$ vs.\ $213.4\,\text{mm}$) and lower paired jerk ($140.4\,\mathrm{m/s^3}$), confirming that the narrow kernel trades LAFAN drift and smoothness for local precision; collapsing four-channel Vector-C51 to a scalar critic incurs the largest clean root-drift penalty ($+\abVecDriftDelta\,\text{mm}$ to $\abVecDrift\,\text{mm}$, $-11.7$ LAFAN Strict); and disabling UnitLinear or multiscale lookahead forfeits $15.2$ and $11.3$ LAFAN Strict clips respectively (with lookahead also dropping Flips to $\abLookFlip/42$). Removing GPU-PER or Late-Window $\Delta^2 a$ leaves nominal EMA metrics within seed spread (clean Strict $+0.10/+0.12\,\text{pp}$, LAFAN Strict $-0.7/-0.8$; $-3.8/-9.0$ under SWA); we therefore retain GPU-PER primarily for static-graph compatibility, training stability, and throughput rather than nominal accuracy gains, and Late-Window $\Delta^2 a$ for high-frequency smoothness (Section~\ref{sec:exp_smoothness}). For the two bundled contrasts, dropping friction/wrist DR and regularization scaling $\eta_{\mathrm{reg}}$ trades disturbance robustness for nominal-only gains, whereas disabling bundled systems optimizations (\emph{w/o FastSys}) slows update throughput by $\abFastSysSpeedupX\times$ from $\abRefUps$ to $\abFastSysUps$ updates per second (UPS) ($\abRefUpdK\text{k}\!\to\!\abFastSysUpdK\text{k}$ updates) and adds $+3.3\,\text{mm}$ drift at fixed wall clock.

\begin{table*}[t]
\centering
\caption{Nine-arm mechanism ablations and equal-wall-clock systems contrast on the clean $\numCleanFlatClips$-clip library ($1.50\,\text{h}$, $1{\times}\text{H200}$, EMA).}
\label{tab:ablations}
\vspace{-0.35em}
\setlength{\tabcolsep}{3.6pt}
\renewcommand{\arraystretch}{1.03}
\scriptsize
\begin{tabular}{@{}lcccccccc@{}}
\toprule
& \multicolumn{3}{c}{\textbf{Clean Full Library ($\numCleanFlatClips$)}} & \textbf{Flips} & \multicolumn{3}{c}{\textbf{LAFAN1-$\numLafanClips$ (Dev, $\mu{=}1$)$^\dagger$}} & \textbf{Speed} \\
\cmidrule(lr){2-4}\cmidrule(lr){6-8}
\textbf{Intervention (vs.\ Full \methodname{} $1.50\,\text{h}$)} & \textbf{Strict\%}$\uparrow$ & \textbf{L-MPJPE (mm)}$\downarrow$ & \textbf{Drift (mm)}$\downarrow$ & \textbf{(/42)}$\uparrow$ & \textbf{Pass}$\uparrow$ & \textbf{Strict}$\uparrow$ & \textbf{L (mm)}$\downarrow$ & \textbf{UPS}$\uparrow$ \\
\midrule
\textbf{Full \methodname{} ($1.50\,\text{h}$, $n{=}3$, $\abRefUpdK\text{k}$ upd, ref.)} & \abRefNat & \abRefMpjpe & \abRefDrift & \abRefFlip & \abRefSm & \abRefStrict & \abRefLafLoc & \abRefUps \\
\midrule
\multicolumn{9}{@{}l}{\textit{Single-Component Algorithmic Toggles ($n{=}2$ EMA)}} \\
\emph{w/o Dual-Scale Kernel} (wide kernel only) & \abDualNat & \abDualMpjpe & \abDualDrift & \textbf{\abDualFlip} & \abDualSm & \abDualStrict & \abDualLafLoc & \abDualUps \\
\emph{w/o Prototype Hard-Tail} (uniform/basic init.\ sampling) & \abProtoNat & \abProtoMpjpe & \abProtoDrift & \abProtoFlip & \abProtoSm & \abProtoStrict & \abProtoLafLoc & \abProtoUps \\
\emph{w/o Multiscale Lookahead} ($10$ offsets $1$--$10$) & \abLookNat & \abLookMpjpe & \abLookDrift & \abLookFlip & \abLookSm & \abLookStrict & \abLookLafLoc & \abLookUps \\
\emph{w/o Vector-C51} (scalar single-channel C51 critic) & \abVecNat & \abVecMpjpe & \abVecDrift & \textbf{\abVecFlip} & \abVecSm & \abVecStrict & \abVecLafLoc & \abVecUps \\
\emph{w/o Hyperspherical Norm} (UnitLinear off; Zero-BN ret.) & \abSimbaNat & \abSimbaMpjpe & \abSimbaDrift & \textbf{\abSimbaFlip} & \abSimbaSm & \abSimbaStrict & \abSimbaLafLoc & \abSimbaUps \\
\emph{w/o GPU-PER} (uniform replay sampling) & \abPerNat & \abPerMpjpe & \abPerDrift & \textbf{\abPerFlip} & \abPerSm & \abPerStrict & \abPerLafLoc & \abPerUps \\
\emph{w/o Late-Window $\Delta^2 a$} (no late residual-acc.\ penalty) & \abDtwoANat & \abDtwoAMpjpe & \abDtwoADrift & \abDtwoAFlip & \abDtwoASm & \abDtwoAStrict & \abDtwoALafLoc & \abDtwoAUps \\
\midrule
\multicolumn{9}{@{}l}{\textit{Combined DR + Regularization Contrast (Nominal-Only Lift at Cost of Robustness; $n{=}2$ EMA)}} \\
\emph{w/o Friction/Wrist DR + Reg} ($\eta_{\mathrm{reg}}: 1.35\!\to\!1.0$) & \textbf{\abDRNat} & \textbf{\abDRMpjpe} & \textbf{\abDRDrift} & \textbf{\abDRFlip} & \textbf{\abDRSm} & \textbf{\abDRStrict} & \textbf{\abDRLafLoc} & \textbf{\abDRUps} \\
\midrule
\multicolumn{9}{@{}l}{\textit{Equal-Wall-Clock Bundled Systems Contrast (Changes Optimizations, Schedules, and Updates at $1.50\,\text{h}$; $n{=}2$ EMA)}} \\
\emph{w/o FastSys} (bundled sys./sched.; $\abFastSysUpdK\text{k}$ vs.\ $\abRefUpdK\text{k}$ upd) & \abFastSysNat & \abFastSysMpjpe & \abFastSysDrift & \textbf{\abFastSysFlip} & \abFastSysSm & \abFastSysStrict & \abFastSysLafLoc & \abFastSysUps \\
\bottomrule
\end{tabular}\par\vspace{0.30em}
\begin{minipage}{0.92\textwidth}
\scriptsize All arms train for $1.50\,\text{h}$ on the clean $\numCleanFlatClips$-clip library ($1{\times}\text{H200}$; decoupled-horizon reference anchor $n{=}3$, each ablation $n{=}2$ EMA) under the frozen evaluator. \emph{Flips} counts fall-free completions over $42$ high-dynamic flip clips in the clean corpus (\emph{w/o Prototype Hard-Tail} collapses from $\abRefFlip/42$ to $\abProtoFlip/42$). \emph{w/o FastSys} cuts update throughput $\abFastSysSpeedupX\times$ ($\abFastSysUps$ vs.\ $\abRefUps\,\text{UPS}$; $\abFastSysUpdK\text{k}$ vs.\ $\abRefUpdK\text{k}$ updates). $^\dagger$LAFAN1-$\numLafanClips$ columns override floor and foot-contact friction to $\mu{=}1.0$ (matching Table~\ref{tab:stress} C0): the $n{=}3$ reference anchor uses one deterministic pass per training seed ($\abRefStrict$ Strict; its $\abRefLafLoc\,\text{mm}$ L-MPJPE is from Table~\ref{tab:main}'s default-scene evaluation), while each $n{=}2$ ablation arm averages $3$ evaluation seeds. \emph{w/o Dual-Scale Kernel} yields lower LAFAN drift ($168.1$ vs.\ $213.4\,\text{mm}$) at the cost of precision ($+\abDualMpjpeDelta\,\text{mm}$ clean L-MPJPE, $-\abDualLafDelta$ Strict); under EMA, \emph{w/o GPU-PER} and \emph{w/o Late-Window $\Delta^2 a$} lie within seed spread (under SWA they drop to $555.8$ and $550.7$ vs.\ anchor $559.7$).
\end{minipage}
\vspace{-0.55em}
\end{table*}

\subsection{Terrain-Aware Whole-Body Tracking (\methodterrain)}
\label{sec:exp_terrain}

\begin{table*}[t]
\centering
\caption{Terrain-aware tracking (\methodterrain) across four disjoint scene strata and clean flat coverage ($1.50\,\text{h}$, $1\times\text{H200}$).}
\label{tab:terrain}
\vspace{-0.35em}
\setlength{\tabcolsep}{3.1pt}
\renewcommand{\arraystretch}{1.04}
\scriptsize
\begin{tabular}{@{}lcccccccccc@{}}
\toprule
& \multicolumn{5}{c}{\textbf{CPU MuJoCo Terrain Suite ($\numTerrainClips$ scenes, 4 strata)}} & \multicolumn{5}{c}{\textbf{Clean Flat ($\numCleanFlatClips$) / LAFAN-862}} \\
\cmidrule(lr){2-6}\cmidrule(l){7-11}
& \textbf{Novel} & \textbf{Shared} & \textbf{50\,cm} & \textbf{Flat} & \textbf{Total} & \textbf{Strict} & \textbf{L-MPJPE} & \textbf{Drift} & \textbf{Pass} & \textbf{Strict} \\
\textbf{Method / Schedule (EMA)} & (/12) & (/8) & (/10) & (/8) & (/38) & (\%) & (mm) & (mm) & (/862) & (/862) \\
\midrule
Flat-Trained \methodname{} ($n{=}3$)$^\star$ & $2$ & $4$ & $5$ & $8$ & $\trFlatZeroTot^\star$ & \textbf{\fmNat} & \textbf{\fmMpjpeL} & \textbf{\fmDrift} & \textbf{\fmSm} & \textbf{\fmStrict} \\
Unannealed Terrain ($n{=}2$, $15\!\to\!50\%$ ramp) & \textbf{12.0} & $\trUnanShared$ & \textbf{10.0} & $\trUnanFlat$ & $\trUnanTot$ & \trUnanNat & \trUnanMpjpe & \trUnanDrift & \trUnanSm & \trUnanStrict \\
\midrule
\textbf{\methodterrain{} (Annealed, $n{=}2$)} & $\trAnnNovel$ & \textbf{\trAnnShared} & \textbf{10.0} & \textbf{8.0} & \textbf{\trAnnTot}$^\dagger$ & \trAnnNat & \trAnnMpjpe & \trAnnDrift & \trAnnSm & \trAnnStrict \\
\quad $\hookrightarrow$ Zeroed Scan (Seed A, B) & $\trBlindSNineNov, \trBlindSTenNov$ & $\trBlindSNineShr, \trBlindSTenShr$ & $\trBlindSNinePlat, \trBlindSTenPlat$ & $\trBlindSNineFlat, \trBlindSTenFlat$ & $\trBlindSNineTot, \trBlindSTenTot$ & -- & -- & -- & -- & -- \\
\bottomrule
\end{tabular}\par\vspace{0.30em}
\begin{minipage}{0.92\textwidth}
\scriptsize Native CPU MuJoCo ($50\,\text{Hz}$) suite splits into $12$ GRAIL novel-asset ($7$ unseen terrain assets; heights overlap training), $8$ GRAIL shared-asset (combined GRAIL-$20$: $19.5/20$ [$97.5\%$] Annealed, $19.5{\pm}0.5/20$ Unannealed), $10$ BONES $50\,\text{cm}$ platforms (excluded from terrain training), and $8$ flat retention scenes; used for annealing selection rather than a blind test. Flat columns evaluate the clean $\numCleanFlatClips$-clip corpus (Uni: Annealed $\trAnnUni\%$, Unannealed $\trUnanUni\%$) and $3$-eval-seed LAFAN1-$\numLafanClips$. $^\star$Flat-trained terrain columns evaluate one flat checkpoint ($n{=}1$, $19/38$; the $10$ platforms appear in flat-only pools), while its right columns report the $n{=}3$ default EMA mean. $^\dagger\trAnnDualPass/\trAnnDualN$ ($37/38, 38/38$; Unannealed $74/76$: $37/38, 37/38$, LAFAN Pass $788.7{\pm}2.7$ [$91.49\%$], Strict $478.7{\pm}4.3$ [$55.53\%$]); annealing cuts the clean-flat tax from $-\trUnanTaxPp$ to $-\trAnnTaxPp\,\text{pp}$ ($\trTaxRemovedPct\%$ removed). Zeroed-scan cells list per-seed counts (GRAIL-$20$: $15, 11$; flat: $8\!\to\!2, 2$).
\end{minipage}
\vspace{-0.65em}
\end{table*}

\begin{figure*}[t]
\centering
\resizebox{\textwidth}{!}{%
\begin{tikzpicture}[
  fbfig,
  failtag/.style={
    anchor=north east,
    fill=fbBurgTint, fill opacity=0.95, text opacity=1.0,
    draw=fbVermilion!85, line width=.50pt,
    text=fbVermilion, rounded corners=1.2pt,
    inner xsep=3.6pt, inner ysep=1.5pt,
    font=\sffamily\bfseries\scriptsize
  },
  passtag/.style={
    anchor=north east,
    fill=fbTealTint, fill opacity=0.95, text opacity=1.0,
    draw=fbTeal!85, line width=.50pt,
    text=fbTeal, rounded corners=1.2pt,
    inner xsep=3.8pt, inner ysep=1.5pt,
    font=\sffamily\bfseries\scriptsize
  },
]

\node[anchor=west,inner sep=0pt,font=\sffamily\footnotesize,text=fbInk] at (0.00,7.96)
  {\textbf{(a)}\; Novel-asset terrain rollouts in CPU MuJoCo (tag = first failure step; snapshots at common frame, root $|\Delta z|\!>\!0.25\,\text{m}$)};

\node[anchor=south,font=\sffamily\bfseries\scriptsize,text=fbInkSub] at (3.44,7.32) {\methodname{} (Flat-Trained)};
\node[anchor=south,font=\sffamily\bfseries\scriptsize,text=fbVermilion] at (9.24,7.32) {\methodterrain{} (Zeroed Scan)};
\node[anchor=south,font=\sffamily\bfseries\scriptsize,text=fbTeal] at (15.04,7.32) {\methodterrain{} (Scan On)};

\node[rotate=90,anchor=center,align=center,font=\sffamily\bfseries\scriptsize,text=fbInk] at (0.28,5.42) {Stair Ascent\\[-1pt]{\normalfont\color{fbInkSub}(f\,=\,367)}};
\fbphoto{0.64}{3.67}{5.60}{3.50}{\terrainImgDir/fig5_stair_up_flat}{1.0pt}
\fbphoto{6.44}{3.67}{5.60}{3.50}{\terrainImgDir/fig5_stair_up_blind}{1.0pt}
\fbphoto{12.24}{3.67}{5.60}{3.50}{\terrainImgDir/fig5_stair_up_terrain}{1.0pt}
\node[failtag] at (6.12,7.05) {FAIL $\cdot$ step 287};
\node[failtag] at (11.92,7.05) {FAIL $\cdot$ step 335};
\node[passtag] at (17.72,7.05) {PASS};

\node[rotate=90,anchor=center,align=center,font=\sffamily\bfseries\scriptsize,text=fbInk] at (0.28,1.76) {Curb Step\\[-1pt]{\normalfont\color{fbInkSub}(f\,=\,393)}};
\fbphoto{0.64}{0.01}{5.60}{3.50}{\terrainImgDir/fig5_curb_flat}{1.0pt}
\fbphoto{6.44}{0.01}{5.60}{3.50}{\terrainImgDir/fig5_curb_blind}{1.0pt}
\fbphoto{12.24}{0.01}{5.60}{3.50}{\terrainImgDir/fig5_curb_terrain}{1.0pt}
\node[failtag] at (6.12,3.39) {FAIL $\cdot$ step 361};
\node[failtag] at (11.92,3.39) {FAIL $\cdot$ step 347};
\node[passtag] at (17.72,3.39) {PASS};

\end{tikzpicture}}
\vspace{0.18em}
\begin{tikzpicture}[fbfig]
  \node[anchor=west,inner sep=0pt,font=\sffamily\footnotesize,text=fbInk] at (0.00,0.0)
    {\textbf{(b)}\; Four-stratum pass rates ($38$-scene selection suite), zeroed-scan input dependence, and relative flat retention};
\end{tikzpicture}
\vspace{-0.15em}
\includegraphics[width=\textwidth]{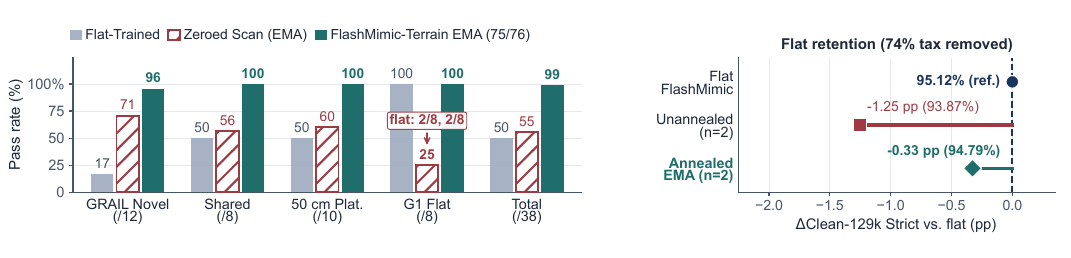}
\vspace{-1.35em}
\caption{\textbf{Terrain-aware tracking (\methodterrain), zeroed-scan input dependence, and clean flat retention.} \emph{(a)} CPU MuJoCo novel-asset snapshots rendered at common frames ($f\!=\!367$ stair ascent, $f\!=\!393$ curb step; steep descent $f\!=\!206$ likewise passes), with tags marking first failure steps ($|\Delta z_{\mathrm{root}}|\!>\!0.25\,\text{m}$). \emph{(b)} Left: across the $38$-scene annealing-selection suite (Table~\ref{tab:terrain}), dual-seed annealed EMA achieves $\trAnnDualPass/\trAnnDualN$ while zeroing the scan also drops flat retention from $8/8$ to $2/8$. Right: piecewise annealing reduces the clean-corpus flat tax from $-\trUnanTaxPp$ to $-\trAnnTaxPp\,\text{pp}$ ($\trTaxRemovedPct\%$ removed).}
\label{fig:terrain}
\vspace{-0.45em}
\end{figure*}

\textbf{Terrain Suite and Scan Ablation.} Representing local geometry via analytical OBBs and annealing terrain density enables elevation-aware traversal while limiting clean flat-library coverage loss to only $\trAnnTaxPp\,\text{pp}$ at low step-time overhead (Table~\ref{tab:terrain}, Fig.~\ref{fig:terrain}). Up to $12$ analytical OBBs plus the fused GPU $121\text{D}$ relative elevation scan add $+\trTaxPct\%$ step time, with the fused GPU ray kernel running in $\trRayUs\,\mu\text{s}$ at $\trRayErrUm\,\mu\text{m}$ max error versus CPU raycasting. On the $\numTerrainClips$-scene CPU MuJoCo suite across four disjoint strata ($12$ GRAIL novel-asset, $8$ shared-asset, $10$ excluded $50\,\text{cm}$ platforms, and $8$ flat retention scenes; used for annealing selection rather than a blind test), piecewise-linear annealing (ramping terrain sampling from $15\%$ to $30\%$ and back to $8\%$) passes $\trAnnDualPass/\trAnnDualN$ dual-seed EMA rollouts ($37/38, 38/38$; GRAIL-$20$ $19.5/20$, $50\,\text{cm}$ platforms $10/10$, flat $8/8$, vs.\ $\trFlatZeroTot/38$ for flat-trained) and retains $\trAnnUni\%$ Uni / $\trAnnNat\%$ Strict coverage on the clean $\numCleanFlatClips$-clip library, cutting $\trTaxRemovedPct\%$ of the $-\trUnanTaxPp\,\text{pp}$ flat tax incurred by an unannealed $15\%$--$50\%$ ramp ($n{=}2$, $74/76$ scenes, $\trUnanUni\%$ Uni / $\trUnanNat\%$ Strict) while raising LAFAN1-$\numLafanClips$ Strict from $\trUnanStrict$ to $\trAnnStrict$ (Pass $\trUnanSm\!\to\!\trAnnSm$). Zeroing the elevation scan collapses both terrain and flat passes (Table~\ref{tab:terrain}, Fig.~\ref{fig:terrain}), confirming strong reliance on elevation inputs without isolating obstacle-shape generalization from zero-input distribution shift.

\subsection{Scratch Retraining on EngineAI T800}
\label{sec:exp_t800}

Swapping only the declarative embodiment specification (specifying joints, tracked bodies, morphology-derived foot-height offsets, and symmetry operators) transfers the identical framework and $\tEightWall\,\text{h}$ single-H200 budget to train dedicated policies from scratch for the $\tEightDof$-DoF, $\tEightMass\,\text{kg}$ EngineAI~T800 ($2.4\times$ Unitree~G1's total mass; full side-by-side breakdown in Appendix~\ref{app:deploy}, Table~\ref{tab:t800}, distinct from single-policy cross-embodiment control). With auto-derived $\actorDimTEight\text{D}$ proprioceptive inputs and $25\text{D}$ actions, dual-seed throughput reaches $\tEightFpsLo\text{k}$--$\tEightFpsHi\text{k}$ frames per second (FPS). Trained on $\tEightBonesTrainClips$ clean clips and scored across all $\numTZeroBonesClips$ archived BONES clips, the $2$-seed EMA mean achieves $\tEightBonesSm\%$ fall-free and $\tEightBonesStrict\%$ strict coverage ($\tEightMpjpe\,\text{mm}$ L-MPJPE, $\tEightDrift\,\text{mm}$ drift) and $\tEightLafanSmPct\%$ ($\tEightLafanSmCnt/\numLafanClips$) Pass / $\tEightLafanStrictPct\%$ ($\tEightLafanStrictCnt/\numLafanClips$) Strict on LAFAN1-$\numLafanClips$ (measuring post-retargeting transfer because LAFAN1 guided T800 arm-clearance selection, never policy training). Isolating morphology parameters inside a declarative specification thus enables the same model-free rigid-body pipeline to train on a heavier, different-DoF humanoid without retuning algorithmic hyperparameters or fitting an embodiment-specific dynamics surrogate.

\subsection{Consumer Single-GPU Reproduction and Systems Microbenchmarks}
\label{sec:exp_systems}

\begin{figure*}[t]
\centering
\includegraphics[width=\textwidth]{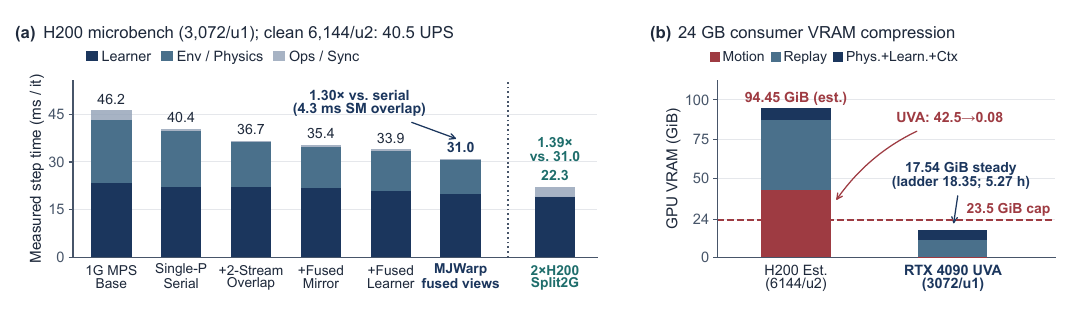}
\vspace{-1.4em}
\caption{\textbf{Single-GPU systems microbenchmark and $24\,\text{GB}$ consumer VRAM compression.} \emph{(a)} H200 $1{,}000$-step ladder ($N_{\mathrm{env}}\!=\!3{,}072, u\!=\!1$; actual measured wall time): MuJoCo Warp $+$ fused views reaches $31.0\,\text{ms/it}$ ($1.30\times$ vs.\ serial, $4.3\,\text{ms}$ overlapped), Split2G reaches $\splitTwoGStepMs\,\text{ms/it}$ ($1.39\times$ vs.\ $31.0\,\text{ms/it}$ single-GPU graphs; $1.81\times$ vs.\ serial), and full $6{,}144/u{=}2$ H200 training on the clean $90\,\text{min}$ recipe logged $\abRefUpdK\text{k}$ updates / $5{,}400\,\text{s}$ ($\fmFpsK\text{k}\,\text{FPS}$ / $\fmUps\,\text{UPS}$; Tables~\ref{tab:ablations}, \ref{tab:rtx4090}). \emph{(b)} UVA cuts motion VRAM $42.49\!\to\!\rtxUvaMotionGib\,\text{GiB}$, lowering the H200 config estimate ($\rtxHtwoVram\,\text{GiB}$) to $\rtxSteadyVram\,\text{GiB}$ steady on RTX~4090 ($\rtxWallH\,\text{h}$ wall / $5.21\,\text{h}$ train, $\rtxFpsK\text{k}\,\text{FPS}$; ladder peak $\rtxLadderVram\,\text{GiB}$ in Appendix~\ref{app:deploy}).}
\label{fig:systems_vram}
\vspace{-0.5em}
\end{figure*}

\textbf{Systems Microbenchmarks.} Eliminating cross-process contention and capturing dual-stream static CUDA graphs substantially reduces per-iteration wall time and eager kernel launches (Fig.~\ref{fig:systems_vram}a). On our $1{,}000$-step H200 microbenchmark ladder ($N_{\mathrm{env}}\!=\!3{,}072, u\!=\!1$, distinct from $6{,}144/u{=}2$ full training), iteration time falls from cross-process MPS ($46.2\,\text{ms/it}$) and single-process serial ($40.4\,\text{ms/it}$) to $31.04\,\text{ms/it}$ under MuJoCo Warp with fused views and dual-stream static graphs ($1.30\times$ vs.\ serial, including $4.27\,\text{ms}$ SM overlap and $-\kernelsDropPct\%$ eager launches), while $2{\times}\text{H200}$ Split2G reaches $\splitTwoGStepMs\,\text{ms/it}$ ($1.39\times$ vs.\ $31.0\,\text{ms/it}$ single-GPU graphs; $1.81\times$ vs.\ serial). A separate $120\,\text{s}$ RTX~4090 benchmark measured a $+\torchEnvOverheadPct\%$ end-to-end tax from our direct vectorized environment wrapper (software stack in Table~\ref{tab:app_reference}).

\textbf{Consumer Single-GPU Reproduction.} Moving the motion library out of GPU VRAM via host-pinned UVA enables unsharded full-library training on $24$--$32\,\text{GB}$ consumer GPUs with high coverage and sub-centimeter local tracking accuracy (Fig.~\ref{fig:systems_vram}b; full breakdown in Appendix~\ref{app:deploy}, Table~\ref{tab:rtx4090}). Host-pinned UVA shrinks the $\numBonesFramesM\text{M}$-frame motion store by $99.8\%$ (from $42.49$ to $\rtxUvaMotionGib\,\text{GiB}$, $0.0$ max diff). Holding $S_{\mathrm{upd}}\!=\!3{,}072$, two single-GPU $32\,\text{GB}$ RTX~5090 runs averaged $\rFiveUpd$ clean-corpus updates ($\rFiveFpsK\text{k}\,\text{FPS}$ / $\rFiveUps\,\text{UPS}$) in $\rFiveWallTotal\,\text{h}$ wall / $\rFiveWallTrain\,\text{h}$ pure training at $\rFiveVram\,\text{GiB}$ peak driver VRAM with verified ONNX export parity ($\le\!\rFiveGateOne$); the $2$-seed EMA achieves $\rFiveEmaCleanUni\%$ fall-free and $\rFiveEmaCleanStr\%$ strict coverage ($\rFiveEmaCleanLoc\,\text{mm}$ L-MPJPE, $\rFiveEmaCleanDrift\,\text{mm}$ drift; SWA $\rFiveSwaCleanStr\%$ / $\rFiveSwaCleanDrift\,\text{mm}$) on the clean $\numCleanFlatClips$-clip library, and $\rFiveEmaLafStrPct\%$ Strict ($\rFiveEmaLafLoc\,\text{mm}$ L-MPJPE) on LAFAN1-$\numLafanClips$. On the same clean library, a $24\,\text{GB}$ RTX~4090 ($n{=}1$, $1.50\,\text{h}$ train / $\rFourCleanWall\,\text{h}$ wall) completed $\rFourCleanUpd$ updates at $\rFourCleanVram\,\text{GiB}$ peak VRAM ($\rFourCleanUps\,\text{UPS}$, exported ONNX parity $\rFourCleanGateOne$), with its EMA reaching $\rFourCleanUni\%$ Uni / $\rFourCleanStr\%$ Strict / $\rFourCleanLoc\,\text{mm}$ L-MPJPE / $\rFourCleanDrift\,\text{mm}$ drift across all $\numCleanFlatClips$ clean clips and $\rFourCleanLafUniPct\%$ Uni / $\rFourCleanLafStrPct\%$ Strict on LAFAN1-$\numLafanClips$. Because $\rFourCleanUpd$ updates is $28\%$ of H200's $\abRefUpdK\text{k}$ updates, this $1.50\,\text{h}$ consumer point sits directly on the H200 compute curve between the $15$ and $30\,\text{min}$ anchors of Fig.~\ref{fig:scaling}a (while $3.0\,\text{h}$ RTX~5090 reaches $\rFiveEmaCleanStr\%$ at $\rFiveUpd$ updates), confirming that UVA does not degrade tracking accuracy. An earlier-snapshot $129{,}780$-clip $5.27\,\text{h}$ equal-update RTX~4090 reference at $\rtxSteadyVram\,\text{GiB}$ steady VRAM and extended workstation tiers appear in Table~\ref{tab:app_workstation}, while Appendix~\ref{app:optin_systems} (Table~\ref{tab:app_optin_systems}) documents an opt-in lower-VRAM replay and $1{:}2$ actor-update variant leaving Table~\ref{tab:main}, Table~\ref{tab:rtx4090}, and default recipes unchanged.

\subsection{Frequency-Selective Action Smoothness}
\label{sec:exp_smoothness}

\begin{figure*}[t]
\centering
\includegraphics[width=\textwidth]{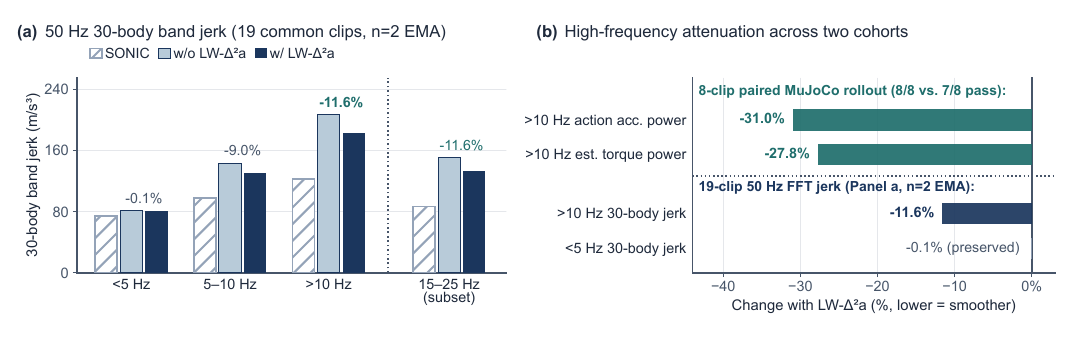}
\vspace{-1.4em}
\caption{\textbf{Frequency-selective Late-Window $\Delta^2 a$ smoothing across two archived cohorts.} \emph{(a)} Archived $50\,\text{Hz}$ $30$-body band RMS jerk over $19$ common surviving clips ($n{=}2$, $360\text{k}$-update EMA under an earlier penalty schedule; $15$--$25\,\text{Hz}$ is a nested subset of $>10\,\text{Hz}$): Late-Window $\Delta^2 a$ lowers $>10\,\text{Hz}$ jerk from $206.8$ to $182.7\,\mathrm{m/s^3}$ ($-\ddGtTenDropPct\%$, $-11.6\%$ at one decimal; $15$--$25\,\text{Hz}$: $150.7\!\to\!133.2\,\mathrm{m/s^3}$, $-11.6\%$) while leaving $<5\,\text{Hz}$ jerk virtually unchanged ($81.4\!\to\!81.3\,\mathrm{m/s^3}$, $-\ddLtFiveDropPct\%$). \emph{(b)} Separate cohort summary: top bars show an independent $8$-clip paired MuJoCo rollout cohort ($>10\,\text{Hz}$ action-acceleration power $-\simDtwoActDropPct\%$, estimated torque power $-\simDtwoTauDropPct\%$, $8/8$ vs.\ $7/8$ nominal pass); bottom bars summarize Panel~\emph{(a)}'s $19$-clip FFT cohort.}
\label{fig:spectral_safety}
\vspace{-0.5em}
\end{figure*}

\textbf{Spectral Action Smoothness.} Activating second-order cubic-residual action regularization during the late training window (Late-Window $\Delta^2 a$) attenuates high-frequency jitter in the current recipe and selectively suppresses $>10\,\text{Hz}$ power in supporting spectral diagnostics while leaving $<5\,\text{Hz}$ motion nearly unchanged (Fig.~\ref{fig:spectral_safety}). Within Table~\ref{tab:ablations}'s current clean-corpus ablation suite ($\mu\!=\!1.0$ paired LAFAN1-$\numLafanClips$ $30$-body jerk), removing Late-Window $\Delta^2 a$ raises paired jerk to $171.9\,\mathrm{m/s^3}$ versus $165.5$--$168.5\,\mathrm{m/s^3}$ across the other $n{=}2$ arms ($+2\%$--$4\%$). Even with Late-Window $\Delta^2 a$, however, \methodname{}'s $30$-body jerk on LAFAN1-$\numLafanClips$ ($\fmLafJerk\,\mathrm{m/s^3}$, Table~\ref{tab:main}) remains higher than SONIC ($\sonicLafJerk$), Official SuperMimic ($\smOffPrivLafJerk$--$\smOffPropLafJerk$), and MimicNow ($\mimicNowLafJerk$--$\mimicNowALafJerk$), leaving further smoothness improvement for future work. As supporting frequency-resolved evidence from an earlier penalty schedule (Fig.~\ref{fig:spectral_safety}, $360\text{k}$-update EMA), Late-Window $\Delta^2 a$ cuts $>10\,\text{Hz}$ $50\,\text{Hz}$ $30$-body fast Fourier transform (FFT) root-mean-square (RMS) jerk by $\ddGtTenDropPct\%$ over $19$ common surviving clips while changing $<5\,\text{Hz}$ jerk by only $-\ddLtFiveDropPct\%$, and on a separate $8$-clip paired MuJoCo rollout cohort reduces $>10\,\text{Hz}$ action-acceleration power by $\simDtwoActDropPct\%$ and estimated torque power by $\simDtwoTauDropPct\%$ (resolving a nominal jump fall, $8/8$ vs.\ $7/8$). Signal-theoretically, the discrete second difference $\Delta^2 \mathbf{a}_t^{\mathrm{res}}$ weights power spectral density exactly by $16\sin^4(\omega/2)$ for normalized angular frequency $\omega \in [0,\pi]$ ($\omega^4$ holds only at low frequency), increasing monotonically toward the Nyquist band and applying progressively heavier weight to high-frequency oscillations.

\subsection{Controlled Same-Engine Model-Free vs.\ World-Model Comparison}
\label{sec:exp_controlled_wm}

\begin{table*}[t]
\centering
\caption{Controlled same-engine matched-MDP comparison of \methodname{} vs.\ World Model $+$ BPTT on one H200 ($n{=}2$, equal post-compile clock).}
\label{tab:controlled_wm}
\vspace{-0.35em}
\setlength{\tabcolsep}{1.9pt}
\renewcommand{\arraystretch}{1.04}
\scriptsize
\begin{tabular}{@{}llcccccc@{}}
\toprule
& & \textbf{Uni} & \textbf{Strict} & \textbf{L-MPJPE} & \textbf{Drift} & \textbf{Self-Contact} & \textbf{WM 8-Step} \\
\textbf{Regime (Clock, Clips, $n{=}2$)} & \textbf{Method (Same Engine)} & (\%)$\uparrow$ & (\%)$\uparrow$ & (mm)$\downarrow$ & (mm)$\downarrow$ & Mean$^\dagger$$\downarrow$ & \textbf{MSE}$^\ddagger$ \\
\midrule
Flat Anchor ($30\,\text{min}$, $32$, $0$-DR) & \textbf{\methodname{} (MFRL)} & $\cwFlatMfUni\pm\cwFlatMfUniHr$ & {\boldmath$\cwFlatMfStr\pm\cwFlatMfStrHr$} & {\boldmath$\cwFlatMfLoc\pm\cwFlatMfLocHr$} & {\boldmath$\cwFlatMfDrift\pm\cwFlatMfDriftHr$} & \cwFlatMfSc & -- \\
\quad \emph{(same $32$ clips; smooth flat baseline)} & World Model $+$ BPTT & $\cwFlatWmUni\pm\cwFlatWmUniHr$ & $\cwFlatWmStr\pm\cwFlatWmStrHr$ & $\cwFlatWmLoc\pm\cwFlatWmLocHr$ & $\cwFlatWmDrift\pm\cwFlatWmDriftHr$ & \textbf{\cwFlatWmSc} & $1.00\times$ \\
\midrule
Sharp-Edge Terrain ($60\,\text{min}$, $36$) & \textbf{\methodname{} (MFRL)} & {\boldmath$\cwTerrMfUni\pm\cwTerrMfUniHr$} & {\boldmath$\cwTerrMfStr\pm\cwTerrMfStrHr$} & {\boldmath$\cwTerrMfLoc\pm\cwTerrMfLocHr$} & {\boldmath$\cwTerrMfDrift\pm\cwTerrMfDriftHr$} & \cwTerrMfSc & -- \\
\quad \emph{($121\text{D}$ scan; $16$ edge / $13$ unseen / $7$ val)} & World Model $+$ BPTT & $\cwTerrWmUni\pm\cwTerrWmUniHr$ & $\cwTerrWmStr\pm\cwTerrWmStrHr$ & $\cwTerrWmLoc\pm\cwTerrWmLocHr$ & $\cwTerrWmDrift\pm\cwTerrWmDriftHr$ & \textbf{\cwTerrWmSc} & $\cwTerrWmMseX\times$ \\
\midrule
Multi-Contact Floor ($60\,\text{min}$, $12$) & \textbf{\methodname{} (MFRL)} & {\boldmath$\cwMcMfUni\pm\cwMcMfUniHr$} & {\boldmath$\cwMcMfStr\pm\cwMcMfStrHr$} & {\boldmath$\cwMcMfLoc\pm\cwMcMfLocHr$} & {\boldmath$\cwMcMfDrift\pm\cwMcMfDriftHr$} & \textbf{\cwMcMfSc} & -- \\
\quad \emph{($48/12$ held-out, self-coll.\ ON)} & World Model $+$ BPTT & $\cwMcWmUni\pm\cwMcWmUniHr$ & $\cwMcWmStr\pm\cwMcWmStrHr$ & $\cwMcWmLoc\pm\cwMcWmLocHr$ & $\cwMcWmDrift\pm\cwMcWmDriftHr$ & \cwMcWmSc & $\cwMcWmMseX\times$ \\
\midrule
Unobservable Dyn.\ ($60\,\text{min}$, $32$) & \textbf{\methodname{} (MFRL)} & {\boldmath$\cwUnobsMfUni\pm\cwUnobsMfUniHr$} & {\boldmath$\cwUnobsMfStr\pm\cwUnobsMfStrHr$} & {\boldmath$\cwUnobsMfLoc\pm\cwUnobsMfLocHr$} & {\boldmath$\cwUnobsMfDrift\pm\cwUnobsMfDriftHr$} & \cwUnobsMfSc & -- \\
\quad \emph{(same $32$; pushes, $\mu{=}0.15$, load, delay)} & World Model $+$ BPTT (Std.)$^\S$ & $\cwUnobsWmUni\pm\cwUnobsWmUniHr$ & $\cwUnobsWmStr\pm\cwUnobsWmStrHr$ & $\cwUnobsWmLoc\pm\cwUnobsWmLocHr$ & $\cwUnobsWmDrift\pm\cwUnobsWmDriftHr$ & \textbf{\cwUnobsWmSc} & $\cwUnobsWmMseX\times$ \\
\midrule
Unobs.\ Dyn., $0$-Delay ($60\,\text{min}$, $32$) & \textbf{\methodname{} (MFRL)} & {\boldmath$\cwNdMfUni\pm\cwNdMfUniHr$} & {\boldmath$\cwNdMfStr\pm\cwNdMfStrHr$} & {\boldmath$\cwNdMfLoc\pm\cwNdMfLocHr$} & {\boldmath$\cwNdMfDrift\pm\cwNdMfDriftHr$} & \cwNdMfSc & -- \\
\quad \emph{(same $32$; pushes, $\mu{=}0.15$, payloads)} & World Model $+$ BPTT (Std.) & $\cwNdWmUni\pm\cwNdWmUniHr$ & $\cwNdWmStr\pm\cwNdWmStrHr$ & $\cwNdWmLoc\pm\cwNdWmLocHr$ & $\cwNdWmDrift\pm\cwNdWmDriftHr$ & \textbf{\cwNdWmSc} & $\cwNdWmMseX\times$ \\
\bottomrule
\end{tabular}\par\vspace{0.30em}
\begin{minipage}{0.96\textwidth}
\scriptsize Abbreviations: WM = world model, BPTT = backpropagation through time, MSE = mean squared error. All five regimes use $n{=}2$ seeds across $\cwFullRuns$ single-H200 runs ($\cwPureTrainH$ pure / $\cwContainerH$ container GPU-h; $0$ NaN aborts, $0$ skipped updates). Both arms share identical MuJoCo Warp evaluation physics (self-collision enabled), base observations, $24$-term step rewards, $3\text{D}$ excursion initialization, symmetric late-window acceleration gating, Eq.~(\ref{eq:action_pd}) PD decoding, and perturbation schedules (both arms' architectures, hyperparameters, and tuning budgets in Table~\ref{tab:app_reference}, Part~D; learner discounting uses $\boldsymbol{\gamma}\!=\![0.985,0.96_{1:3}]$, $\mathbf{s}\!=\![0.48,1_{1:3}]$ in \methodname{} vs.\ scalar $\gamma\!=\!0.96$ GAE in WM; terrain imagination uses oracle ray--OBB queries). Flat and unobservable regimes train and evaluate on the same $32$ clips (fitting/robustness fidelity); terrain and floor use zero-leak held-out splits. First four columns report $2$-seed mean $\pm$ half-range; Self-Contact reports the seed mean. \methodname{} reports default EMA (raw un-averaged weights confirm the same margin: Strict $\cwLiveFlatStr / \cwLiveTerrStr / \cwLiveMcStr / \cwLiveUnobsStr / \cwLiveNdStr\%$, flat drift $\cwLiveFlatDrift\,\text{mm}$); WM$+$BPTT follows its reference recipe without policy EMA. Per-step gating inside WM's Python BPTT loop lowers WM iterations by $\sim\!30\%$--$34\%$ versus a faster un-gated WM reference ($n{=}1$ flat/0-delay, $n{=}2$ others: Strict $\cwUngFlatStr / \cwUngTerrStr / \cwUngMcStr / \cwUngUnobsStr / \cwUngNdStr\%$, flat drift $\cwLegFlatWmDrift\,\text{mm}$, floor Uni $\cwUngMcUni\%$), which \methodname{} still outperforms across all five regimes (Section~\ref{sec:exp_controlled_wm}). $^\dagger$Step-start active-masked accumulation (including failing step), distinct from Section~\ref{sec:eval_proto}. $^\ddagger$Training-replay WM eighth-step MSE normalized to Flat Anchor ($\cwFlatWmMse$; multi-step cosine $+\cwFlatWmCos$). $^\S$Standard WM shown (earlier $3$-step action-history test dropped to $\cwUnobsWmAhUni\%$ Uni / $\cwUnobsWmAhStr\%$ Strict).
\end{minipage}
\vspace{-0.65em}
\end{table*}

\textbf{Controlled Matched-MDP Protocol and Flat Anchor.} To eliminate simulator, step-reward, initialization, and interface confounders, we compared off-policy MFRL against an online differentiable world model (WM) trained via backpropagation through time (BPTT) inside the identical MuJoCo Warp rigid-body evaluation engine (self-collision enabled), base observation layout, $24$-term step reward, $3\text{D}$ excursion initialization, symmetric late-window acceleration gating, Eq.~(\ref{eq:action_pd}) bounded PD decoding, and identical perturbation schedules at matched post-compilation pure training clocks across all five regimes ($n{=}2$): $\cwFullRuns$ single-H200 runs ($\cwPureTrainH$ pure / $\cwContainerH$ container GPU-h; Table~\ref{tab:controlled_wm}; both arms' architectures, hyperparameters, and tuning budgets in Table~\ref{tab:app_reference}, Part~D). Three protocol boundaries are stated explicitly: (i)~while single-step physics and rewards are identical, learner-side discounting uses four-channel decoupled horizons ($\boldsymbol{\gamma}\!=\![0.985,0.96,0.96,0.96]$, $\mathbf{s}\!=\![0.48,1,1,1]$) in \methodname{} versus scalar $\gamma\!=\!0.96$ generalized advantage estimation (GAE) in WM$+$BPTT, and during imagination rollouts WM approximates peak contact force and $5\,\text{ms}$ substep ankle acceleration via a foot-height proxy and $20\,\text{ms}$ finite differences while using oracle ray--OBB height queries on terrain; (ii)~at equal wall clocks, \methodname{} consumed $\approx\!236\text{M}$ ($30\,\text{min}$) and $429$--$479\text{M}$ ($60\,\text{min}$) environment steps versus $9.6\text{M}$ and $15.4$--$17.5\text{M}$ real steps (plus $10{\times}2{,}048$ dynamics updates and $H{=}32$ imagined rollouts per iteration) for WM$+$BPTT; and (iii)~flat and unobservable regimes train and evaluate on the same $32$ clips (testing fitting and disturbance fidelity), whereas terrain and multi-contact floor use zero-leak held-out splits. The five policy metrics are evaluated directly in the shared rigid-body simulator, while the final column reports WM's eighth-step training-replay MSE normalized to the flat anchor ($\cwFlatWmMse$; gradient cosine $+\cwFlatWmCos$ is likewise a training diagnostic); L-MPJPE, Drift, and Self-Contact use step-start active-masked accumulation (including the failing step). On the zero-DR flat anchor ($30\,\text{min}$, $32$ clips, $n{=}2$), World Model $+$ BPTT achieves $\cwFlatWmUni\%$ fall-free completion, $\cwFlatWmStr\pm\cwFlatWmStrHr\%$ strict coverage, and $\cwFlatWmLoc\pm\cwFlatWmLocHr\,\text{mm}$ L-MPJPE (gradient cosine $+\cwFlatWmCos$), indicating adequate flat-ground calibration, while \methodname{} matches fall-free completion, completes one additional clip under Strict ($\cwFlatMfStr$ vs.\ $\cwFlatWmStr\%$ of $32$), and lowers L-MPJPE ($\cwFlatMfLoc\pm\cwFlatMfLocHr$ vs.\ $\cwFlatWmLoc\pm\cwFlatWmLocHr\,\text{mm}$) and drift ($\cwFlatMfDrift\pm\cwFlatMfDriftHr$ vs.\ $\cwFlatWmDrift\pm\cwFlatWmDriftHr\,\text{mm}$). Note two tuning and throughput disclosures: the MF arm received one recipe revision (root-channel discount) after an initial run (flat drift $\cwLegFlatMfDrift\,\text{mm}$) whereas the WM arm used one locked reference configuration (plus an earlier $3$-step action-history test); and evaluating symmetric per-step gating inside WM's Python BPTT loop lowers WM iterations by $\sim\!30\%$--$34\%$ versus an earlier un-gated WM reference (flat drift $\cwLegFlatWmDrift\,\text{mm}$, Strict $\cwUngFlatStr/\cwUngTerrStr/\cwUngMcStr/\cwUngUnobsStr/\cwUngNdStr\%$, Table~\ref{tab:controlled_wm} footnote), which both EMA and un-averaged raw \methodname{} weights (flat drift $\cwLiveFlatDrift\,\text{mm}$) still outperform across all five regimes.

\textbf{Discontinuous-Contact and Unobservable Regimes.} Moving to discontinuous contact geometry, unavoidable self-colliding contacts, or unobservable physical shifts at matched $60\,\text{min}$ clocks raises WM training-replay eighth-step MSE to $\cwTerrWmMseX\times$--$\cwUnobsWmMseX\times$ above flat ground while \methodname{} maintains substantially higher tracking fidelity and lower drift across all regimes (Table~\ref{tab:controlled_wm}). On the $36$-scene composite sharp-edge terrain evaluation ($16$ held-out sharp-edge, $13$ unseen-asset, and $7$ validation/selection scenes), \methodname{} achieves $\cwTerrMfStr\pm\cwTerrMfStrHr\%$ vs.\ $\cwTerrWmStr\pm\cwTerrWmStrHr\%$ Strict and $\cwTerrMfDrift\pm\cwTerrMfDriftHr$ vs.\ $\cwTerrWmDrift\pm\cwTerrWmDriftHr\,\text{mm}$ drift overall (including $\cwTerrEdgeMfStr\%$ vs.\ $\cwTerrEdgeWmStr\%$ Strict and $\cwTerrEdgeMfDrift$ vs.\ $\cwTerrEdgeWmDrift\,\text{mm}$ drift on the $16$ held-out sharp-edge scenes, and $\cwTerrNovMfUni\%$ vs.\ $\cwTerrNovWmUni\%$ Uni, $\cwTerrNovMfSurv\%$ vs.\ $\cwTerrNovWmSurv\%$ mean survival, and $\cwTerrNovMfDrift$ vs.\ $\cwTerrNovWmDrift\,\text{mm}$ drift on the $13$ unseen-asset scenes), while WM eighth-step MSE reaches $\cwTerrWmMseX\times$ flat ground and one-step vertical-velocity error on high-relief ($>\!0.15\,\text{m}$) regions is $+\cwTerrWmVzPct\%$ higher than on remaining regions. On $12$ held-out multi-contact floor-recovery clips (self-collision enabled, zero-leak $48/12$ split), \methodname{} reaches $\cwMcMfUni\pm\cwMcMfUniHr\%$ vs.\ $\cwMcWmUni\pm\cwMcWmUniHr\%$ fall-free completion and $\cwMcMfStr\pm\cwMcMfStrHr\%$ vs.\ $\cwMcWmStr\pm\cwMcWmStrHr\%$ Strict (WM MSE $\cwMcWmMseX\times$) while also recording lower active-masked self-contact ($\cwMcMfSc$ vs.\ $\cwMcWmSc$). Under unobservable pushes, $\mu\!=\!0.15$ ice, payloads, and $20$--$60\,\text{ms}$ variable delay, \methodname{} sustains $\cwUnobsMfUni\pm\cwUnobsMfUniHr\%$ Uni and $\cwUnobsMfStr\pm\cwUnobsMfStrHr\%$ vs.\ $\cwUnobsWmStr\pm\cwUnobsWmStrHr\%$ Strict (WM MSE $\cwUnobsWmMseX\times$; appending $3$-step action history degraded an earlier un-gated WM comparison to $\cwUnobsWmAhUni\%$ / $\cwUnobsWmAhStr\%$), and the dual-seed zero-delay ablation shows a similar separation ($\cwNdMfStr\pm\cwNdMfStrHr\%$ vs.\ $\cwNdWmStr\pm\cwNdWmStrHr\%$ Strict, WM MSE $\cwNdWmMseX\times$).

\textbf{Scope and Complementarity.} All five regimes in this controlled matrix use dual seeds ($n{=}2$). These multi-contact floor-recovery outcomes are not directly comparable with Table~\ref{tab:long_ood}'s Ground-$60$ results: here both controlled arms train for $60\,\text{min}$ on only $48$ floor clips with self-collision enabled and are scored on $12$ held-out clips (even the faster un-gated WM reference reached only $\cwUngMcUni\%$ Uni / $\cwUngMcStr\%$ Strict), whereas external pipelines train on the full corpus for $1.5\,\text{h}$ in their native recipes. The controlled study therefore isolates paradigm sensitivity under matched, low-data conditions rather than claiming that our WM$+$BPTT implementation matches the absolute performance of tuned external world models. Table~\ref{tab:controlled_wm} also shows that while \methodname{} attains lower active-masked self-contact on held-out multi-contact floor recovery, its active-masked self-contact remains higher than World Model $+$ BPTT on flat, terrain, and unobservable regimes (this gap persists on the flat anchor where both arms survive $100\%$, reflecting a policy-level difference rather than survival length; broader safety boundaries in Section~\ref{sec:limitations}). Viewed alongside Tables~\ref{tab:main} and~\ref{tab:long_ood}, external world-model pipelines excel on rapid initial recall, multi-minute fall-free survival, and supine floor recovery, whereas in our matched study \methodname{} maintained stronger tracking fidelity than our WM$+$BPTT implementation across flat, discontinuous-terrain, multi-contact, and unobservable regimes; whether this gap persists against more heavily engineered world models remains open.

\ifrealrobot
  \subsection{Physical Unitree~G1 Hardware Validation (\methodreal)}
\label{sec:exp_realrobot}

\begin{figure*}[t]
\centering
\resizebox{\textwidth}{!}{%
\begin{tikzpicture}[fbfig]
  \fbhead{0.00}{0}{15.96}{a}{Physical 29-DoF Unitree~G1 rollouts: zero-overlap strobes (top) and 5-frame motion strips (middle; 120\,fps, flat ground, slack tether)}
  \node[anchor=north west,inner sep=0pt] at (0.00,15.44)
    {\includegraphics[width=18.04cm]{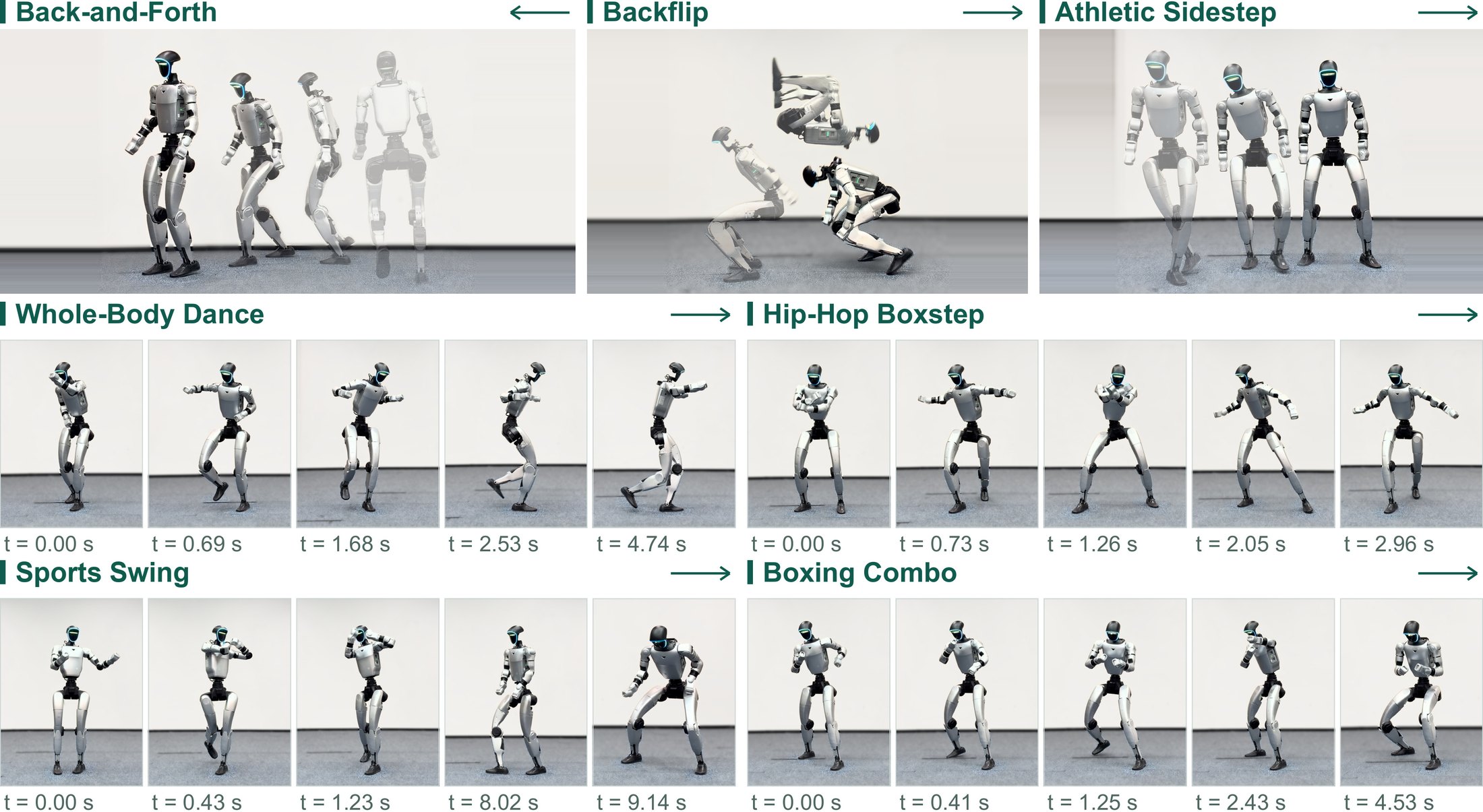}};

  \draw[fbGrayLight,line width=.45pt] (0.00,5.44) -- (18.04,5.44);

  \node[anchor=north west,inner sep=0pt] at (0.00,5.36)
    {\includegraphics[width=18.04cm]{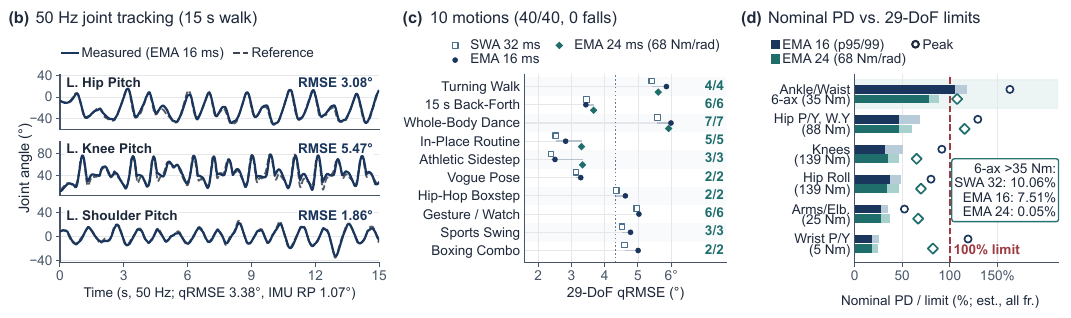}};
\end{tikzpicture}}
\vspace{-0.45em}
\caption{Physical 29-DoF Unitree~G1 validation of \methodreal{} without weight fine-tuning on flat ground under a slack safety tether (primary featured profile: EMA, $16\,\text{ms}$ VFF; backgrounds are desaturated for visibility, while the robot and tether are unedited). \textbf{(a)}~$120\,\text{fps}$ footage ($4\text{K}$ and $1080\text{p}$) arranged as three zero-overlap stroboscopic sequences (back-and-forth walk, backflip, and athletic sidestep) and four five-frame strips (whole-body dance, hip-hop boxstep, sports swing, and boxing combo). \textbf{(b)--(d)}~Quantitative $50\,\text{Hz}$ telemetry across the $\realCompleteRuns/\realTotalRuns$ trials over $\realMotionCount$ logged motions ($0$ falls; Table~\ref{tab:real_robot}): \textbf{(b)}~reference vs.\ measured trajectories from a separate $15\,\text{s}$ back-and-forth walk trial (29-DoF qRMSE $\realFeatQrmse^\circ$, IMU roll/pitch $\realFeatRp^\circ$); \textbf{(c)}~motion-equal-weighted 29-DoF qRMSE across all $\realMotionCount$ logged motions; \textbf{(d)}~all-frame (including settle) estimated nominal PD demand envelopes ($K_p(q_{\mathrm{target}}\!-\!q)\!-\!K_d\dot{q}$, not measured motor phase current) across six official 29-DoF actuator tiers, showing six-axis ankle/waist $>35\,\text{Nm}$ frame fractions of $\realSixAxSwaFullPct\%$ (SWA $32\,\text{ms}$), $\realSixAxEmaFullPct\%$ (EMA $16\,\text{ms}$), and $\realSixAxHpFullPct\%$ (EMA $24\,\text{ms}$, $68\,\text{Nm/rad}$ hip).}
\label{fig:real_robot}
\vspace{-0.45em}
\end{figure*}

\begin{table*}[t]
\centering
\caption{Physical 29-DoF Unitree~G1 closed-loop telemetry without weight fine-tuning across $\realTotalRuns$ flat-ground trials ($50\,\text{Hz}$, $\realMotionCount$ motions).}
\label{tab:real_robot}
\vspace{-0.35em}
\setlength{\tabcolsep}{3.0pt}
\renewcommand{\arraystretch}{1.04}
\scriptsize
\begin{tabular}{@{}lccccccccc@{}}
\toprule
& & \textbf{Motion} & \textbf{29-DoF} & \textbf{Legs} & \textbf{Arms} & \textbf{IMU RP} & \textbf{Tgt.\ Acc.} & \textbf{Nom.\ PD} & \textbf{Nom.\ PD} \\
\textbf{Deployed Profile (\methodreal)} & \textbf{Trials} & \textbf{Frames} & \textbf{qRMSE} ($^\circ$)$\downarrow$ & ($^\circ$)$\downarrow$ & ($^\circ$)$\downarrow$ & ($^\circ$)$\downarrow$ & (rad/s$^2$)$\downarrow$ & 5--10\,Hz (Nm$^2$)$\downarrow$ & $>10$\,Hz (Nm$^2$)$\downarrow$ \\
\midrule
\multicolumn{10}{@{}l}{\textbf{Panel A: Complete 10-Motion Paired Comparison (Motion-Equal-Weighted over Full Motion Segments)}} \\
SWA ($32\,\text{ms}$ VFF) & $\realTenSwaN$ & $\realTenSwaMFrames$ & \textbf{\realTenSwaQrmse} & \textbf{\realTenSwaLegs} & \textbf{\realTenSwaArms} & \textbf{\realTenSwaRp} & \realTenSwaAcc & \realTenSwaPdFiveTen & \realTenSwaPdGtTen \\
EMA ($16\,\text{ms}$ VFF) & $\realTenEmaN$ & $\realTenEmaMFrames$ & \realTenEmaQrmse & \realTenEmaLegs & \realTenEmaArms & \realTenEmaRp & \textbf{\realTenEmaAcc} & \textbf{\realTenEmaPdFiveTen} & \textbf{\realTenEmaPdGtTen} \\
\midrule
\multicolumn{10}{@{}l}{\textbf{Panel B: Shared 5-Motion Three-Configuration Comparison (Motion-Equal-Weighted)}} \\
SWA ($32\,\text{ms}$ VFF) & $\realFiveSwaN$ & $\realFiveSwaMFrames$ & \textbf{\realFiveSwaQrmse} & \textbf{\realFiveSwaLegs} & \textbf{\realFiveSwaArms} & \textbf{\realFiveSwaRp} & \realFiveSwaAcc & \realFiveSwaPdFiveTen & \realFiveSwaPdGtTen \\
EMA ($16\,\text{ms}$ VFF) & $\realFiveEmaN$ & $\realFiveEmaMFrames$ & \realFiveEmaQrmse & \realFiveEmaLegs & \realFiveEmaArms & \realFiveEmaRp & \textbf{\realFiveEmaAcc} & \textbf{\realFiveEmaPdFiveTen} & \textbf{\realFiveEmaPdGtTen} \\
EMA ($24\,\text{ms}$ VFF, $68\,\text{Nm/rad}$ hip)$^\dagger$ & $\realFiveHpN$ & $\realFiveHpMFrames$ & \realFiveHpQrmse & \realFiveHpLegs & \realFiveHpArms & \realFiveHpRp & \realFiveHpAcc & \realFiveHpPdFiveTen & \realFiveHpPdGtTen \\
\midrule
\multicolumn{10}{@{}l}{\textbf{Panel C: Same-Motion Steady-State $[50, N)$ Sim-vs-Real Gap (CPU MuJoCo $15/20\,\text{ms}$ Delay, $n{=}3$ Seeds, vs.\ Hardware)$^\ddagger$}} \\
& \textbf{Cohort} & \textbf{Sim 15\,ms} & \textbf{Sim 20\,ms} & \textbf{Real SS} & \textbf{$\Delta$\,15\,ms} & \textbf{$\Delta$\,20\,ms} & \textbf{Sim RP} & \textbf{Real SS RP} & \textbf{Sim Falls} \\
\cmidrule(lr){2-10}
SWA ($32\,\text{ms}$ VFF) & $10$ mot. & $\realTenSwaSimFifteenQrmse^\circ$ & $\realTenSwaSimTwentyQrmse^\circ$ & $\realTenSwaSsRealQrmse^\circ$ & $\realTenSwaGapFifteenQrmse^\circ$ & $\realTenSwaGapTwentyQrmse^\circ$ & $\realTenSwaSimFifteenRp^\circ/\realTenSwaSimTwentyRp^\circ$ & $\realTenSwaSsRealRp^\circ$ & $0/60$ \\
EMA ($16\,\text{ms}$ VFF) & $10$ mot. & $\realTenEmaSimFifteenQrmse^\circ$ & $\realTenEmaSimTwentyQrmse^\circ$ & $\realTenEmaSsRealQrmse^\circ$ & $\realTenEmaGapFifteenQrmse^\circ$ & $\realTenEmaGapTwentyQrmse^\circ$ & $\realTenEmaSimFifteenRp^\circ/\realTenEmaSimTwentyRp^\circ$ & $\realTenEmaSsRealRp^\circ$ & $0/60$ \\
SWA ($32\,\text{ms}$ VFF) & Sh.\ $5$ & $\realFiveSwaSimFifteenQrmse^\circ$ & $\realFiveSwaSimTwentyQrmse^\circ$ & $\realFiveSwaSsRealQrmse^\circ$ & $\realFiveSwaGapFifteenQrmse^\circ$ & $\realFiveSwaGapTwentyQrmse^\circ$ & $\realFiveSwaSimFifteenRp^\circ/\realFiveSwaSimTwentyRp^\circ$ & $\realFiveSwaSsRealRp^\circ$ & $0/30$ \\
EMA ($16\,\text{ms}$ VFF) & Sh.\ $5$ & $\realFiveEmaSimFifteenQrmse^\circ$ & $\realFiveEmaSimTwentyQrmse^\circ$ & $\realFiveEmaSsRealQrmse^\circ$ & $\realFiveEmaGapFifteenQrmse^\circ$ & $\realFiveEmaGapTwentyQrmse^\circ$ & $\realFiveEmaSimFifteenRp^\circ/\realFiveEmaSimTwentyRp^\circ$ & $\realFiveEmaSsRealRp^\circ$ & $0/30$ \\
EMA ($24\,\text{ms}$ VFF, $68\,\text{Nm/rad}$ hip)$^\dagger$ & Sh.\ $5$ & $\realFiveHpSimFifteenQrmse^\circ$ & $\realFiveHpSimTwentyQrmse^\circ$ & $\realFiveHpSsRealQrmse^\circ$ & $\realFiveHpGapFifteenQrmse^\circ$ & $\realFiveHpGapTwentyQrmse^\circ$ & $\realFiveHpSimFifteenRp^\circ/\realFiveHpSimTwentyRp^\circ$ & $\realFiveHpSsRealRp^\circ$ & $0/30$ \\
\bottomrule
\end{tabular}\par\vspace{0.30em}
\begin{minipage}{0.96\textwidth}
\scriptsize Single 29-DoF Unitree~G1, flat ground, slack safety tether, deployed without weight fine-tuning: $\realCompleteRuns/\realTotalRuns$ complete trials ($\realTotalFrames$ frames / $\realTotalSec\,\text{s} = \realMotionSec\,\text{s}$ motion $+ \realSettleSec\,\text{s}$ settle), $0$ falls. Onboard $2$-thread ONNX Runtime latency: $\realInfMeanMs\,\text{ms}$ mean ($\realInfPfiveZeroMs\,\text{ms}$ p50, $\realInfPnineNineMs\,\text{ms}$ p99, $\realInfMaxMs\,\text{ms}$ max $<\!20\,\text{ms}$). Abbreviations: VFF = velocity feedforward, qRMSE = joint-angle RMSE, IMU RP = IMU roll/pitch error, SS = steady state. Panels~A--B average over full motion segments $[0,N)$; nominal PD demand is estimated from $K_p(q_{\mathrm{target}}\!-\!q)\!-\!K_d\dot{q}$ rather than measured motor current. $^\dagger$Six-axis ankle/waist $>35\,\text{Nm}$ frame fractions: $\realSixAxHpSharedPct\%$ vs.\ $\realSixAxSwaSharedPct\%$ and $\realSixAxEmaSharedPct\%$ (shared-$5$ equal-weighted full-trial), and $\realSixAxHpFullPct\%$ ($\realSixAxHpFullN$ frames) vs.\ $\realSixAxSwaFullPct\%$ and $\realSixAxEmaFullPct\%$ (all logged frames incl.\ settle). $^\ddagger$Panel~C compares the identical exported ONNX weights over the exact steady-state window $[50,N)$ (skipping the first $1.0\,\text{s}$ startup transient) between offline CPU MuJoCo ($15/20\,\text{ms}$ delay, $3$ seeds each, with deployment joint-limit clamping) and physical Unitree~G1 hardware (deltas computed from unrounded means).
\end{minipage}
\vspace{-0.65em}
\end{table*}

\textbf{Deployed Policy (\methodreal).} To bridge the gap between the simulation benchmark actuator specification ($139\,\text{Nm}$ hip pitch, $50\,\text{Nm}$ ankle/waist) and official Unitree~G1 29-DoF hardware ($88\,\text{Nm}$ hip pitch, $35\,\text{Nm}$ single-axis URDF parallel ankle/waist rating; Section~\ref{sec:eval_proto}), \methodreal{} trains the identical $\actorDimGOne\text{D}$ Zero-BN ResRMS architecture for $3.0\,\text{h}$ on one H200 over the clean $\numCleanFlatClips$-clip corpus with hardware-oriented DR: $0$--$20\,\text{ms}$ substep actuation delay, foot-contact compliance randomization, grouped PD-gain randomization (including parallel ankle/waist roll and pitch groups), a hardware-matched $88\,\text{Nm}$ hip-pitch ceiling (ankle/waist ceilings remain at the simulated $50\,\text{Nm}$ parallel-actuator limit, above the $35\,\text{Nm}$ single-axis URDF rating; nominal exceedances quantified in Fig.~\ref{fig:real_robot}d), $0$--$4\,\text{kg}$ torso loads, IMU/encoder velocity noise, and joint-rate/torque-rate smoothness penalties (summary in Table~\ref{tab:app_reference}). \methodreal{} trains with $(c_1, c_3)\!=\!(2.25, 2.25)$ and $\kappa_{\mathrm{vff}}\!=\!63.7\,\text{ms}$ (Table~\ref{tab:app_rewards}); at deployment, Eq.~(\ref{eq:action_pd}) uses attenuated cubic coefficients $(2.0, 1.2)$, reduced VFF lead $\kappa_{\mathrm{vff}}\!\in\!\{16, 24, 32\}\,\text{ms}$, and $1.70\times$ ankle-roll damping selected in closed-loop CPU MuJoCo pre-checks prior to hardware trials, forming three tested profiles (each with $0.50\,\text{s}$ closed-loop preroll and $1.50\,\text{s}$ settle): (i)~SWA ($32\,\text{ms}$ VFF) with nominal hip-pitch gains ($K_p\!=\!99.1\,\text{Nm/rad}, K_d\!=\!6.31$) and soft joint clamping off; (ii)~EMA ($16\,\text{ms}$ VFF) with nominal hip-pitch gains and soft clamping off; and (iii)~EMA ($24\,\text{ms}$ VFF, $68\,\text{Nm/rad}$ hip) with reduced hip-pitch gains ($K_p\!=\!68.0\,\text{Nm/rad}, K_d\!=\!4.33$, matched $88\,\text{Nm}$ motor armature, $s_a\!=\!0.4234\,\text{rad}$) and soft joint clamping enabled $0.02\,\text{rad}$ inside URDF bounds.

\textbf{Protocol, Coverage, and Onboard Latency.} Before physical trials, exported ONNX policies with folded input normalization passed offline numerical-parity and closed-loop CPU MuJoCo pre-checks. Without weight fine-tuning, we deployed \methodreal{} on a single $29$-DoF Unitree~G1 humanoid over flat laboratory ground under a slack safety tether (Fig.~\ref{fig:real_robot}, Table~\ref{tab:real_robot}). Quantitative $50\,\text{Hz}$ telemetry spans $\realMotionCount$ diverse whole-body motions (steady turning walk, $15\,\text{s}$ back-and-forth walk, whole-body coordinated dance, in-place routine, athletic sidestep, Vogue pose, hip-hop boxstep, arm gestures, sports swing, and a boxing combo), completing all $\realCompleteRuns/\realTotalRuns$ trials with $\realTotalFrames$ finite frames over $\realTotalSec\,\text{s}$ ($\realMotionSec\,\text{s}$ of motion plus $\realSettleSec\,\text{s}$ of settle) and zero falls. Fig.~\ref{fig:real_robot}a additionally shows a standing backflip executed by the same deployed policy on video; it was not part of the $50\,\text{Hz}$ telemetry cohort and is excluded from Table~\ref{tab:real_robot} statistics. Under the onboard two-thread ONNX Runtime CPU setting, logged inference latency across all $\realTotalFrames$ frames averages $\realInfMeanMs\,\text{ms}$ (p50 $\realInfPfiveZeroMs\,\text{ms}$, 99th-percentile [p99] $\realInfPnineNineMs\,\text{ms}$, max $\realInfMaxMs\,\text{ms}$), with zero frames reaching the $20\,\text{ms}$ ($50\,\text{Hz}$) control period.

\textbf{Profile Tradeoffs and Sim-to-Real Gap.} Physical telemetry shows a profile-level tradeoff among tracking tightness, command smoothness, and estimated nominal PD margin, while directly quantifying the steady-state sim-to-real gap on the exact same motions (Table~\ref{tab:real_robot}, Fig.~\ref{fig:real_robot}b--d). Table~\ref{tab:real_robot} Panels~A--B and Fig.~\ref{fig:real_robot}c summarize motion-equal-weighted means over full motion segments $[0,N)$; Fig.~\ref{fig:real_robot}b illustrates one $15\,\text{s}$ back-and-forth walk trial under EMA ($16\,\text{ms}$ VFF; $\realFeatQrmse^\circ$ qRMSE, $\realFeatRp^\circ$ IMU RP); and Fig.~\ref{fig:real_robot}d pools all logged frames including settle. In Panel~A ($\realMotionCount$ paired motions), $29$-DoF qRMSE is $\realTenSwaQrmse^\circ$ for SWA ($32\,\text{ms}$ VFF) versus $\realTenEmaQrmse^\circ$ for EMA ($16\,\text{ms}$ VFF)---a paired difference of $\realTenQrmseDelta^\circ$ ($95\%$ bootstrap CI $[\realTenQrmseCiLo^\circ, \realTenQrmseCiHi^\circ]$) at matched IMU RP---whereas EMA ($16\,\text{ms}$ VFF) cuts target joint acceleration by $\realTenAccDropPct\%$ and $5$--$10\,\text{Hz}$ estimated nominal PD power by $\realTenPdFiveTenDropPct\%$. On the shared $5$-motion subset (Panel~B), EMA ($24\,\text{ms}$ VFF, $68\,\text{Nm/rad}$ hip) reduces six-axis parallel ankle/waist $>35\,\text{Nm}$ nominal PD exceedances to $\realSixAxHpSharedPct\%$ (shared-$5$ equal-weighted) or $\realSixAxHpFullPct\%$ ($\realSixAxHpFullN$ frames pooled over all logged frames) versus $\realSixAxSwaSharedPct\%$ / $\realSixAxEmaSharedPct\%$ ($\realSixAxSwaFullPct\%$ / $\realSixAxEmaFullPct\%$ pooled). Because nominal PD demand is estimated from $K_p(q_{\mathrm{target}}\!-\!q)\!-\!K_d\dot{q}$ rather than measured motor current and the profiles co-vary in averaging, VFF, hip stiffness, soft clamping, and coverage, these reflect profile-level tradeoffs rather than single-factor ablations. Table~\ref{tab:real_robot} Panel~C compares the identical exported ONNX weights over the exact steady-state window $[50,N)$ (skipping the first $1.0\,\text{s}$ transient) between offline CPU MuJoCo ($15/20\,\text{ms}$ delay, $3$ seeds each, $0/60$ falls) and physical hardware: across all $10$ motions, the steady-state qRMSE sim-to-real gap is $\realTenSwaGapFifteenQrmse^\circ$ / $\realTenSwaGapTwentyQrmse^\circ$ for SWA ($32\,\text{ms}$ VFF; $\realTenSwaSimFifteenQrmse^\circ/\realTenSwaSimTwentyQrmse^\circ$ vs.\ $\realTenSwaSsRealQrmse^\circ$) and $\realTenEmaGapFifteenQrmse^\circ$ / $\realTenEmaGapTwentyQrmse^\circ$ for EMA ($16\,\text{ms}$ VFF; $\realTenEmaSimFifteenQrmse^\circ/\realTenEmaSimTwentyQrmse^\circ$ vs.\ $\realTenEmaSsRealQrmse^\circ$), with shared-$5$ gaps spanning $\realFiveSwaGapTwentyQrmse^\circ$ to $\realFiveHpGapFifteenQrmse^\circ$.

\textbf{Test Scope and Proprioceptive Drift Boundary.} These hardware trials cover $\realTotalRuns$ flat-ground runs across $\realMotionCount$ motions on one Unitree~G1 unit under a slack safety tether, demonstrating closed-loop hardware feasibility rather than general success across untested terrains or extended field operation. In addition, under purely proprioceptive closed-loop deployment without external motion capture or global odometry, absolute horizontal position is unobservable from encoders and IMU readings; slight attitude bias, sole compliance, or stance micro-slip may accumulate uncompensated across repeated footfalls and accompany gradual horizontal drift (such as slow forward creep during in-place routines), consistent with the open-loop global drift observed in simulation.

\fi

\section{Limitations and Conclusion}
\label{sec:conclusion}

\subsection{Limitations and Scientific Boundaries}
\label{sec:limitations}

While \methodname{} demonstrates competitive single-GPU model-free tracking precision, low global root drift, and cross-dataset generalization, six scientific boundaries remain:

\begin{itemize}
  \item \textbf{Attribution of the Drift Gap:} Table~\ref{tab:main}'s $\fmVsPartyDriftDropPct\%$ lower root drift versus equal-budget PartyMimic reflects the complete recipe alongside Ch.~$0$ XY rewards, cross-simulator evaluation, and the $139$ vs.\ $88\,\text{Nm}$ hip-pitch ceiling (Section~\ref{sec:exp_main}). Removing these confounders on the matched same-engine flat anchor still yields $40\%$ lower drift ($\cwFlatMfDrift$ vs.\ $\cwFlatWmDrift\,\text{mm}$, Table~\ref{tab:controlled_wm}), though flat-ground drift depends on pairing direct physics rollouts with decoupled root discounting ($\cwLegFlatMfDrift\,\text{mm}$ before decoupling), whereas discontinuous-contact and unobservable-disturbance gains are larger and less schedule-sensitive.

\ifrealrobot
  \item \textbf{Physical Hardware Scope and Proprioceptive Drift:} Physical validation currently spans $\realTotalRuns$ flat-ground trials over $\realMotionCount$ motions on one Unitree~G1 under a slack safety tether (Section~\ref{sec:exp_realrobot}), without measured motor phase current, external motion capture, or EngineAI~T800 hardware trials; under purely proprioceptive deployment without global odometry, slight attitude bias or stance micro-slip may accompany gradual horizontal drift, while long-duration outdoor wear, compliant surfaces, and thermal drift warrant broader field evaluation.
\else
  \item \textbf{Physical Hardware Verification:} Current validation in this configuration is limited to physics simulation; backlash, foot-impact compliance, voltage sag, and real IMU bias drift remain to be tested on physical Unitree~G1 and EngineAI~T800 hardware.
\fi

  \item \textbf{Floor Recovery, Self-Contact, and Motion Smoothness:} Although the unseen-actor benchmark confirms strong same-distribution generalization and \methodstrongdr{} reaches $\lFourfmRobEmaUni\%$ fall-free survival on un-chunked LAFAN-$\numLafanRawClips$, flat-trained \methodname{} trails world-model baselines in overall MotionDecode-$\numMotionDecodeClips$ macro fall-free survival ($\mdfmEmaMacUni\%$ vs.\ $\mdmimicNowAMacUni\%$--$\mdpartyPtwoMacUni\%$, driven mainly by supine Ground-$60$ recovery; Table~\ref{tab:long_ood}), motivating dedicated ground-contact recovery curricula. Moreover, controlled same-engine tests show that while \methodname{} attains lower active-masked self-contact on held-out multi-contact floor recovery ($\cwMcMfSc$ vs.\ $\cwMcWmSc$), its active-masked self-contact remains higher than World Model $+$ BPTT on flat, terrain, and unobservable regimes (Table~\ref{tab:controlled_wm}), underscoring the need for explicit self-contact penalties or safety filters prior to hardware deployment. Finally, even with Late-Window $\Delta^2 a$, \methodname{}'s $30$-body jerk on LAFAN1-$\numLafanClips$ ($\fmLafJerk\,\mathrm{m/s^3}$) exceeds SONIC ($\sonicLafJerk$), Official SuperMimic ($\smOffPrivLafJerk$--$\smOffPropLafJerk$), and MimicNow ($\mimicNowLafJerk$--$\mimicNowALafJerk$); closing this smoothness gap is future work.

  \item \textbf{Extended-Schedule Stability and Delay Bandwidth Tradeoff:} Along the single-GPU compute curve, $1.5$--$3.0\,\text{h}$ forms a zero-collapse efficiency--stability sweet spot, whereas under an extended $6.0\,\text{h}$ single-stage schedule, $1/2$ seeds reached $\fmSixHHealthyUni\%$ Uni / $\fmSixHHealthyNat\%$ Strict while the other $1/2$ destabilized at late-window smoothing ramp onset ($\fmSixHCollapsedUni\%$ Uni; Fig.~\ref{fig:scaling}a), motivating gentler smoothing ramps or rollback guards for very long runs. Likewise, Table~\ref{tab:stress} shows a single-weight bandwidth tradeoff between zero-delay sharpness (\methodname) and heavy delay/low-friction compound stress (\methodstrongdr, where PartyMimic retains slightly higher C7 fall-free survival), which lightweight online system identification could help unify.

  \item \textbf{Terrain Input Dependence and High-Level Planning:} Our terrain evaluation suite also served for annealing selection, and zeroing the elevation scan degraded flat retention as well (Table~\ref{tab:terrain}), confirming input dependence without isolating obstacle-shape generalization. Moreover, \methodname{} tracks reference trajectories rather than synthesizing semantic plans from raw vision.

  \item \textbf{Morphology-Specific Weights and Extreme Kinematics:} While our declarative embodiment specification transfers one training framework across morphologies, each humanoid uses dedicated weights rather than a single cross-embodiment policy, and extreme deep-squat contact geometries on heavier humanoids such as EngineAI~T800 motivate future contact-boundary studies.
\end{itemize}

\subsection{Conclusion}
\label{sec:final_conclusion}

We investigated whether purely model-free off-policy reinforcement learning inside rigid-body physics can train generalist humanoid whole-body trackers on one GPU without a learned dynamics surrogate. Trained in $\fmWall\,\text{h}$ on one H200 ($n{=}3$) over the clean $\numCleanFlatClips$-clip library, \methodname{} achieves $\fmUni\%$ fall-free completion with sub-centimeter local joint precision, lowers mean global root drift by $\fmVsPartyDriftDropPct\%$ relative to equal-budget PartyMimic (and $\fmVsUsmDriftDropPct\%$ relative to equal-budget Uni-SuperMimic Full-DR), and generalizes to $\numCleanFlatTestActors$ held-out actors ($\tbfmEmaTestStr\%$ strict), unseen MotionDecode-$\numMotionDecodeClips$ with the lowest root drift among compared methods ($\mdfmEmaDrift$ vs.\ $330$--$1{,}008\,\text{mm}$; $\mdFmVsPartyDriftRatio\times$ below equal-budget PartyMimic), and training-excluded LAFAN1 ($\fmStrictPct\%$ strict, $\fmLafDrift\,\text{mm}$ drift). In paired common-prefix comparisons, this drift advantage persists on unseen MotionDecode-$\numMotionDecodeClips$ against all compared baselines and on multi-minute LAFAN-$\numLafanRawClips$ against all but official MimicNow, whose $95\%$ confidence interval includes zero (Table~\ref{tab:app_paired}), whereas world models offer complementary strengths in supine floor recovery and rapid initial coverage; controlled same-engine experiments against our world-model implementation at equal training clocks further indicate that \methodname{} retains higher tracking fidelity than our WM$+$BPTT baseline across the flat anchor, sharp-edge terrain, multi-contact floor recovery, and unobservable dynamics perturbations. Jointly co-designing a batch-independent residual actor, per-channel decoupled distributional value decomposition, race-free dual-stream CUDA graphs, and a host-pinned UVA motion store enables unsharded consumer-GPU reproduction and extends to analytical terrain traversal, scratch retraining across humanoid morphologies\ifrealrobot, and closed-loop deployment on a physical Unitree~G1 humanoid via a hardware-randomized variant without real-world weight fine-tuning\fi.

% Flush all main-body floats cleanly before Acknowledgments & References
\FloatBarrier

% Acknowledgments
\ifanonymous\else
\section*{Acknowledgments}
The authors thank laboratory team members for hardware testing and safety support during physical humanoid evaluations, and acknowledge the collaborating institutions for providing computational infrastructure supporting this work. H.~Cui is affiliated with Motphys, developer of the UniLab evaluation framework and Uni-SuperMimic baseline; all benchmarks followed locked deterministic protocols.
\fi

% Bibliography (placed before Appendix per RL^2 Lab main-preprint.tex convention)
\bibliographystyle{IEEEtran}
\bibliography{references}

% Appendix: strictly natural reading order (Section title -> prose -> Algorithm/Table in place via [H])
\clearpage
\appendix
\makeatletter
\renewenvironment{table}[1][H]{\@float{table}[H]\fm@enableautofittabular}{\float@endH}
\renewenvironment{table*}[1][H]{\@float{table}[H]\fm@enableautofittabular}{\float@endH}
\renewenvironment{figure}[1][H]{\@float{figure}[H]}{\float@endH}
\renewenvironment{figure*}[1][H]{\@float{figure}[H]}{\float@endH}
\makeatother
\section{Single-Process Dual-Stream Training Algorithm}
\label{app:algo}

Algorithm~\ref{alg:flashmimic} details our single-process dual-stream loop unifying data-center ($N_{\mathrm{env}}\!=\!6{,}144, u\!=\!2$) and UVA ($3{,}072, u\!=\!1$) tiers at $S_{\mathrm{upd}}\!=\!3{,}072$, using 16-bit brain floating point (BF16) exploration, hash-based deduplication with Gumbel-Top-$B$ sampling for GPU PER, persistent device registers for recapture-free schedules, and device CUDA events for race-free, zero-host-sync replay.

\begin{algorithm}[H]
\caption{\methodname{} Single-Process Dual-Stream Off-Policy Training}
\label{alg:flashmimic}
\footnotesize
\begin{algorithmic}[1]
\Require Declarative embodiment specification, motion store (GPU or host-pinned UVA), optional terrain pack, wall-clock horizon $T_{\max}$
\State Initialize Zero-BN ResRMS actor $\pi_\theta$, EMA $\pi_{\bar\theta}$, minibatch-BN twin $4$-ch Vector-C51 critic $\mathbf{Z}_\phi$, target $\mathbf{Z}_{\bar\phi}$, $\alpha$, Welford normalizer
\State Warm up and capture exploration and physics step graphs on main stream $\mathcal{S}_{\mathrm{sim}}$, and static learner graph on worker stream $\mathcal{S}_{\mathrm{lrn}}$
\State Prefill compact FP16 ring buffer $\mathcal{D}$ with initial rollouts
\For{step $t = 1, 2, \dots$ until elapsed wall clock reaches $T_{\max}$}
  \State Update persistent device scalars at progress $\rho$: $\alpha_{\mathrm{per}}, \beta_{\mathrm{per}}, H_{\mathrm{tgt}}, \lambda_{\Delta^2 a}, p_{\mathrm{delay}}, p_{\mathrm{terr}}$ \Comment{Zero graph recapture}
  \State On $\mathcal{S}_{\mathrm{sim}}$: run exploration graph (BF16 $\pi_\theta$) to write $\mathbf{u}_t$; $\mathcal{S}_{\mathrm{lrn}}$ waits on $\mathcal{S}_{\mathrm{sim}}$ \Comment{Snapshot safe; zero $\theta$ race}
  \State \textbf{Concurrent GPU Execution:}
  \State \quad On $\mathcal{S}_{\mathrm{sim}}$: replay physics step graph (Eq.~\ref{eq:action_pd} PD decode, $4$ physics substeps, optional ray--OBB scan, $4$-ch rewards)
  \State \quad On $\mathcal{S}_{\mathrm{lrn}}$: sample first $O(B)$ GPU-PER batch $\mathcal{B}_1$ (in-place mirror), record device event $e_{\mathrm{samp}}$, then update $\mathbf{Z}_\phi$ (Eq.~\ref{eq:c51}), $\pi_\theta$ (Eq.~\ref{eq:actor}), $\alpha$, $\mathbf{Z}_{\bar\phi}$, $\pi_{\bar\theta}$, and PER priorities
  \State On $\mathcal{S}_{\mathrm{sim}}$: device-wait on $e_{\mathrm{samp}}$, apply FP16 pre-clamp and stage transition into $\mathcal{D}$; device-wait on $\mathcal{S}_{\mathrm{lrn}}$, sync max PER priority, commit ring metadata, update Prototype Critical Resampling bin failure stats
  \If{$u = 2$} \Comment{Exclusive main-stream 2nd update}
    \State Sample second mirrored PER batch $\mathcal{B}_2 \sim \mathcal{D}$; replay Learner Graph on $\mathcal{S}_{\mathrm{sim}}$; sync max PER priority
  \EndIf
  \State Save last-$5$ late-window checkpoints for spherical SWA
\EndFor
\State \Return Eval-frozen deployed policy (EMA or $5$-node SWA)
\end{algorithmic}
\end{algorithm}

\FloatBarrier
\vspace{0.6em}
\section{Observation, Privileged State, and Action Layout}
\label{app:obs}

Table~\ref{tab:app_obs} lists actor observations ($50\,\text{Hz}$ control, $200\,\text{Hz}$ physics with four $5\,\text{ms}$ substeps), normalized action clipping, and privileged critic additions.

\begin{table*}[H]
\centering
\caption{Observation, action space, and privileged state layout across Unitree~G1 and EngineAI~T800.}
\label{tab:app_obs}
\vspace{-0.45em}
\setlength{\tabcolsep}{3.0pt}
\renewcommand{\arraystretch}{1.00}
\scriptsize
\begin{tabular}{@{}lllcc@{}}
\toprule
\textbf{Channel} & \textbf{Physical Definition \& Frame} & \textbf{Train Noise / Breakdown} & \textbf{G1 ($29$)} & \textbf{T800 ($25$)} \\
\midrule
\multicolumn{5}{@{}l}{\textbf{Deployed Actor Input ($o_t^{\mathrm{prop}}$, $50\,\text{Hz}$ Onboard History $+$ $1.0\,\text{s}$ Reference Preview)}} \\
Base angular vel. & IMU $\boldsymbol{\omega}_b$ in pelvis frame ($10$-frame hist.) & Uniform $\pm$ sensor noise & $30$ & $30$ \\
Joint positions & Encoders $\mathbf{q}$ ($10$-frame hist.) & Uniform $\pm$ encoder noise & $290$ & $250$ \\
Joint velocities & Encoders $\dot{\mathbf{q}}$ ($10$-frame hist.) & Uniform $\pm$ vel.\ noise & $290$ & $250$ \\
Previous action & Decoded physical $\mathbf{a}_{t-1}$ ($10$-frame hist.) & Noise-free stored cmd & $290$ & $250$ \\
Projected gravity & Gravity vector in pelvis frame ($10$ fr.) & IMU attitude noise & $30$ & $30$ \\
Root orientation & Yaw-aligned $6\text{D}$ rot.\ ($10$ fr.) & IMU attitude noise & $60$ & $60$ \\
Current reference & Reference joint pose $\mathbf{q}_f^{*}$ & Noise-free ref.\ clip & $29$ & $25$ \\
Multiscale goal $g_t$ & $10$ future offsets $\{1,2,3,5,8,12,18,26,37,50\}$ & Per frame: $3\Delta\mathbf{p}\!+\!6\Delta R\!+\!3\mathbf{v}\!+\!3\boldsymbol{\omega}\!+\!n_q\mathbf{q}\!+\!n_q\dot{\mathbf{q}}$ ($73/65\text{D}$) & $730$ & $650$ \\
\textbf{Flat Actor Total} & Strictly zero global root pos / vel / $z$ & Feed-forward ResRMS input & $\mathbf{1{,}749}$ & $\mathbf{1{,}545}$ \\
\quad $+$ Height scan & Pelvis-yaw $11{\times}11$ relative elevation $\mathbf{h}_t$ & $\pm 1\,\text{cm}$ noise (T800 derived, untested) & $+121$ ($\mathbf{1{,}870}$) & $+121$ ($1{,}666^\ast$) \\
\midrule
\multicolumn{5}{@{}l}{\textbf{Policy Action Space ($\mathbf{u}_t \in [-1, 1]^{n_q}$, Decoded via Eq.~\ref{eq:action_pd})}} \\
Dimensionless cmd & Bounded residual $\mathbf{u}_t \to \mathbf{a}_t^{\mathrm{res}} \to \mathbf{a}_t \to \mathbf{q}_t^{\mathrm{cmd}}$ & Order: L/R legs $\to$ waist $\to$ L/R arms & $\mathbf{29}$ & $\mathbf{25}$ \\
\midrule
\multicolumn{5}{@{}l}{\textbf{Training-Only Privileged Critic Additions ($s_t^{\mathrm{priv}}$)}} \\
Privileged state & Noiseless lin./ang.\ vel., $14$-body kinematics, $4$-fr.\ CSH & Auto-derived from embodiment spec & $+294$ ($\mathbf{2{,}043}$) & $+278^\dagger$ ($1{,}823$) \\
\quad $+$ Terrain priv. & Clean $11{\times}11$ scan $+$ $12{\times}13\text{D}$ pelvis-frame OBBs & Disabled with $0$ cost in flat mode & $+277$ ($\mathbf{2{,}320}$) & $+277^\ast$ \\
\bottomrule
\end{tabular}\par\vspace{0.30em}
\begin{minipage}{0.96\textwidth}
\scriptsize Each future goal frame stacks pelvis-yaw-frame relative root $\Delta\mathbf{p}$ ($3\text{D}$) and $\Delta R$ ($6\text{D}$), future-root linear/angular reference velocities ($3\text{D}{+}3\text{D}$), and reference $(\mathbf{q}^{*}, \dot{\mathbf{q}}^{*})$ ($n_q{+}n_q$; offset $+1$ velocity feeds Eq.~\ref{eq:action_pd} VFF), totaling $73\text{D}$ (G1) or $65\text{D}$ (T800) per frame. From Eq.~(\ref{eq:action_pd}), the normalized physical action is $\mathbf{a}_t\!=\!\mathrm{clip}((\mathbf{q}_t^{\mathrm{cmd}} - \mathbf{q}_0)\oslash\mathbf{s}_a, -a_{\max}, a_{\max})$ ($a_{\max}\!=\!20$, stored in action history), tracked by standard torque-limited implicit PD $\boldsymbol{\tau}_t\!=\!\mathrm{clip}(\mathbf{K}_p(\mathbf{q}_0 + \mathbf{s}_a\odot\mathbf{a}_t - \mathbf{q}_t) - \mathbf{K}_d\dot{\mathbf{q}}_t, \pm\boldsymbol{\tau}_{\max})$. $^\ast$Derived embodiment-configuration shape (terrain evaluated on G1 only). $^\dagger$Auto-derived from $25$-DoF T800 embodiment specification.
\end{minipage}
\vspace{-0.45em}
\end{table*}

\FloatBarrier
\vspace{0.6em}
\section{Reward Formulation, Hyperparameters, and Same-MDP PPO}
\label{app:rewards}

Table~\ref{tab:app_rewards} details the four-channel Vector-C51 rewards (limb cosine in Ch.~1; Ext3D and foot acceleration in Ch.~2), Eq.~(\ref{eq:dual_kernel}) kernels, FP16 pre-clamp limits, DR/SWA schedules, and Same-MDP PPO.

\begin{table*}[H]
\centering
\caption{Four-channel Vector-C51 reward terms, training hyperparameters, DR schedules, and Same-MDP PPO baseline.}
\label{tab:app_rewards}
\vspace{-0.45em}
\setlength{\tabcolsep}{1.5pt}
\renewcommand{\arraystretch}{0.99}
\scriptsize
\begin{tabular}{@{}llll@{}}
\toprule
\textbf{Category} & \textbf{Parameter / Term} & \textbf{Value / Specification} & \textbf{Definition / Schedule} \\
\midrule
\multicolumn{4}{@{}l}{\textbf{4-Channel Vector-C51 ($N\!=\!201$ atoms, $n\!=\!3$-step; target $\mathrm{logsumexp}(\log p_{\bar\phi_1}^{(k)}, \log p_{\bar\phi_2}^{(k)}) - \log 2$)}} \\
Ch.\ 0: Root & $[-5, 12]$; pos, ori, XY & $\sigma_{\mathrm{pos}}\!=\!0.3,\;\sigma_{\mathrm{ori}}\!=\!0.4,\;\sigma_{\mathrm{xy}}\!=\!0.2\,\text{m}$ & Squared $d^2$ ($\mathrm{m}^2$/$\mathrm{rad}^2$); $w\!=\!1.0$ each \\
Ch.\ 1: Body/EE & $[-12, 12]$; $14$-body, 7pt-MS, limb cos & $\beta_w\!=\!0.30,\;\sigma_w\!=\!0.30,\;\sigma_n\!=\!0.10,\;\sigma_d\!=\!0.075\,\text{m}$ & Eq.~(\ref{eq:dual_kernel}), $w{=}2$; $0.5{+}0.125{\sum}\cos$, $w_{\mathrm{cos}}{=}1$ \\
Ch.\ 2: Foot/Clear & $[-8, 6]$; Ext3D $+$ feet acc & $w_{\mathrm{ext}}\!=\!-2.5$ & Swing margin $2\,\text{cm}$ ($3\text{D}$ ext.\ $3\,\text{cm}$), foot acc. \\
Ch.\ 3: Reg. & $[-10, 6]$; $\Delta a$, LW-$\Delta^2 a$, lim. & $\eta_{\mathrm{reg}}\!=\!1.35,\;w_{\Delta a}\!=\!-0.02,\;w_{\Delta^2 a}\!=\!-0.025$ & Ref.-acc.-gated LW-$\Delta^2 a$ on $\mathbf{a}_t^{\mathrm{res}}$ $[75\%,100\%]$ \\
\midrule
\multicolumn{4}{@{}l}{\textbf{Optimization, Architecture, FP16 Pre-Clamp \& SWA (\methodname{} Default / $1\times\text{H200}$ vs.\ Consumer UVA)}} \\
Actor / Critic & Zero-BN ResRMS / BN twin C51 & $1024{\times}3$ ($8.15\text{M}$) / $1024{\times}2$ ($22.70\text{M}$) & Eval-frozen Welford actor; UnitLinear \\
Discount / EMA & Decoupled root $\gamma_0$ (default) & $\boldsymbol{\gamma}{=}[.985,.96_{1:3}],\;\mathbf{s}{=}[.48,1_{1:3}]$ & $\rho_{\mathrm{ema}}{=}0.02$, half-life $8\text{k}$; $0.99\text{r}$ ramp $[33\%,50\%]$ \\
LR / Entropy & Warmup $2\text{k}\to$ cosine / entropy & LR $(9.5\!\to\!28.5\!\to\!2.38){\times}10^{-5}$; $\sigma_{\mathrm{fin}}\!=\!0.12$ & Entropy anneal $[30\%, 90\%]$ ($H_{\mathrm{tgt}}\!=\!-20.34$) \\
GPU PER / Mirror & $M_{\mathrm{per}}\!=\!4$ hash dedup / mirror & $\alpha_{\mathrm{per}}: 0.25\!\to\!0.60$, $\beta_{\mathrm{per}}: 0.40\!\to\!1.00$ & Gumbel-Top-$B$ IS weights; in-place mirror \\
Init.\ sampling & Prototype Critical Resampling & $50$-fr.\ ($1.0\,\text{s}$) bins, $200\times$ fail cap, $10\%$ floor & Refresh $24$ steps; $[0,200)$-fr.\ rewind; $3\text{D}$ exc. \\
Action decode & Cubic $c_1\!=\!c_3\!=\!2.25$, clip $\pm 20$, VFF & $\kappa_{\mathrm{vff}}\!=\!0.0637\,\text{s}$ & Eq.~(\ref{eq:action_pd}) residual $+$ next-step VFF ($+1$) \\
Batch / FP16 & H200 vs.\ UVA ($S_{\mathrm{upd}}\!=\!3{,}072$) & H200: $6144/512/8192/2$; UVA: $3072/256$--$448/8192/1$ & NaN$\to 0$; sat.\ $\pm 60\text{k}$ obs/act, $\pm 1\text{k}$/$\pm 4\text{k}$ rew. \\
5-Node SWA & Spherical proj.\ of last $5$ ckpts & H200: final $4\,\text{min}$ ($15\text{m}$) / $8\,\text{min}$ ($\ge\!30\text{m}$) & RTX~5090: final $5$ late-window ckpts \\
\midrule
\multicolumn{4}{@{}l}{\textbf{Domain Randomization, Terrain Annealing \& Same-MDP PPO Baseline ($12$-Run RTX~4090 Sweep)}} \\
Default DR & Stratified $\mu$ $+$ wrist $+$ pushes & $18.75\%$ low-$\mu$ $[0.25,0.62]$ ($0.85$--$1.45$ nom.); $0\%$ delay & $20\%$ $0.85\,\text{kg}$ wrist; $4$--$6\,\text{s}$ pushes \\
+Strong-DR knob & Stronger low-$\mu$/wrist $+$ delay & $25\%$ low-$\mu$ $[0.22,0.56]$; $25\%$ $0.90\,\text{kg}$ wrist & $0\!\to\!15\%$ $20\,\text{ms}$ delay over $[30\%, 70\%]$ \\
Terrain anneal & Piecewise-linear $p_{\mathrm{terr}}(\rho)$ knots & $15\%$ $[0,6\%]\!\to\!30\%$ $[20,60\%]\!\to\!8\%$ $[85,100\%]$ & Zero-init scan residual gate; EMA \\
Same-MDP PPO & Same $1{,}749\text{D}$ MDP, $1\times$H200 & $N_{\mathrm{env}}\!=\!4{,}096$, $H\!=\!24$, $[2048,1024,512,256]$ ELU+LN & $\gamma\!=\!0.99$, $\lambda\!=\!0.95$, $\mathrm{KL}\!=\!0.01$, $\ppoTotStepsB\text{B}$ steps$^\dagger$ \\
\bottomrule
\end{tabular}\par\vspace{0.30em}
\begin{minipage}{0.96\textwidth}
\scriptsize Abbreviations: LR = learning rate, IS = importance sampling, ELU = exponential linear unit, LN = layer normalization. $^\dagger$Same-MDP PPO ($10\,\text{h}$, $\ppoAvgFpsK\text{k}$ avg.\ FPS; $1.5\,\text{h}$ row is its intermediate checkpoint) was tuned via a $12$-run RTX~4090 sweep (init.\ std $0.20$, entropy $10^{-3}$, $5$ epochs $\times 4$ minibatches) and logged zero excluded-clip samples across all periodic training snapshots.
\end{minipage}
\vspace{-0.45em}
\end{table*}

\FloatBarrier
\vspace{0.6em}
\section{Stress-Test Suite, Actuator Alignment, and Native Bound}
\label{app:stress}

Table~\ref{tab:app_stress} lists all ten stress perturbations (C0--C7), Unitree~G1 simulation versus hardware actuator specifications, and the archived PartyMimic native-engine versus PD-Align sanity bound.

\begin{table*}[H]
\centering
\caption{Stress-test physical specifications, Unitree~G1 actuator contracts, and PartyMimic native-engine vs.\ PD-Align bound.}
\label{tab:app_stress}
\vspace{-0.45em}
\setlength{\tabcolsep}{2.4pt}
\renewcommand{\arraystretch}{0.99}
\scriptsize
\begin{tabular}{@{}llll@{}}
\toprule
\textbf{Cond.} & \textbf{Perturbation} & \textbf{Magnitude / Parameter Specification} & \textbf{Timing / Application Scope} \\
\midrule
C0 & Nominal & $\mu\!=\!1.0$, gains $1.0\times$, zero delay, zero push & Locked eval seed~$7$, reset $700000$, $1$ pass/seed \\
C1a & Fixed impulse & Root $\Delta\mathbf{v}\!=\!\pm 0.5\,\text{m/s}$ along $+X, -X, +Y$ (mean) & Once at step $100$ ($2.0\,\text{s}$; or $L/2$ if $L\!<\!120$) \\
C1b & Periodic push & $\Delta v_{xy}\!\in\!\pm 0.5$, $\Delta v_z\!\in\!\pm 0.2\,\text{m/s}$; $\Delta\omega_{xy}\!\in\!\pm 0.52$, $\Delta\omega_z\!\in\!\pm 0.78\,\text{rad/s}$ & Every $4.0$--$6.0\,\text{s}$ on pelvis (seed $2026$) \\
C2 & Low friction & Floor \& all foot contact capsules $\mu\!=\!0.25$ & Constant throughout episode \\
C3 & Torso overload & Torso mass $1.5\times$, inertia scaled, center of mass (CoM) $+4\,\text{cm}$ $(x,z)$ & Constant throughout episode \\
C4 & Wrist payload & $+1.0\,\text{kg}$ rigid mass added to each wrist-yaw link & Constant throughout episode \\
C5a / C5b & Actuator gains & All $29$ actuators scaled by $0.8\times$ / $1.2\times$ $(K_p, K_d)$ & Constant throughout episode \\
C6 & Action delay & $1$-step ($20\,\text{ms}$) first-in, first-out (FIFO) delay & Applied every control step \\
C7 & Compound stress & $\mu\!=\!0.35$, $1.3\times$ torso (no CoM shift), $+0.5\,\text{kg}$ wrists, $0.85\times$ gains & Combined with $20\,\text{ms}$ delay $+$ C1b periodic pushes \\
\midrule
\multicolumn{4}{@{}l}{\textbf{Unitree~G1 Actuator Contracts (Hip-Pitch PD-Align $K_p \cdot s_a$ in Eq.~\ref{eq:action_pd} \& Parallel Ankle/Waist Ratings)}} \\
\multicolumn{2}{@{}l}{Frozen Sim (SONIC MJCF)} & Hip $K_p\!=\!99.10$, $K_d\!=\!6.31$, $\tau_{\max}\!=\!139\,\text{Nm}$, $s_a\!=\!0.351\,\text{rad}$ & $K_p \cdot s_a\!=\!34.8\,\text{Nm}$ ($25.0\%$); ankle/waist $50\,\text{Nm}$ \\
\multicolumn{2}{@{}l}{External WM Baselines} & Hip $K_p\!=\!40.18$, $K_d\!=\!2.56$, $\tau_{\max}\!=\!88\,\text{Nm}$, $s_a\!=\!0.548\,\text{rad}$ & $K_p \cdot s_a\!=\!22.0\,\text{Nm}$ ($25\%$); native limits kept \\
\multicolumn{2}{@{}l}{Official G1 29-DoF Hardware} & Hip $\tau_{\max}\!=\!88\,\text{Nm}$; $68\,\text{Nm/rad}$ profile: $K_p\!=\!68.0, K_d\!=\!4.33$ & Parallel ankle/waist $6$-ax rating $35\,\text{Nm}$ (Sec.~\ref{sec:exp_realrobot}) \\
\midrule
\multicolumn{4}{@{}l}{\textbf{PartyMimic Native-Engine vs.\ PD-Align Sanity Bound (Archived $\numBonesClips$-Clip Corpus, $1.50\,\text{h}$, $n{=}2$ Shared Checkpoints)}} \\
\multicolumn{2}{@{}l}{PartyMimic (Native Engine)} & BONES Uni $\partyNatEngUni\%$, Strict $\partyNatEngStr\%$, L $\partyNatEngLoc$, Drift $\partyNatEngDrift\,\text{mm}$ & LAFAN-$\numLafanClips$: $\partyNatEngLafPass$ Uni / $\partyNatEngLafStr$ Str \\
\multicolumn{2}{@{}l}{PartyMimic (PD-Align UniLab)} & BONES Uni $\partyArchPdUni\%$, Strict $\partyArchPdStr\%$, L $\partyArchPdLoc$, Drift $\partyArchPdDrift\,\text{mm}$ & LAFAN-$\numLafanClips$: $\partyArchPdLafPass$ / $\partyArchPdLafStr$ Str ($\Delta$Drift $-0.8\,\text{mm}$) \\
\bottomrule
\end{tabular}
\vspace{-0.45em}
\end{table*}

\FloatBarrier
\clearpage
\section{Extended OOD, Unseen-Actor, and Paired Evaluations}
\label{app:paired}

\textbf{Unseen-Actor Zero-Leak Audit.} Table~\ref{tab:unseen_actor} reports the complete validation, test, and cross-dataset results on the $\numCleanFlatActors$-actor unseen-actor benchmark ($\numCleanFlatClips$ clean flat clips, excluding $\numCleanFlatExclRaw$ vs.\ $\numBonesRaw$ raw / $\numCleanFlatExclPacked$ vs.\ $\numBonesFiltered$ packed and intersecting the archived $\numBonesClips$ set on $\numCleanFlatInter$ clips). The train ($\numCleanFlatTrainActors$ actors, $\numCleanFlatTrainClips$ clips), validation ($\numCleanFlatValActors$ actors, $\numCleanFlatValClips$ clips), and test ($\numCleanFlatTestActors$ actors, $\numCleanFlatTestClips$ clips) manifests share no actors, clip IDs, or mirror families, and \methodname{} EMA achieves $\tbfmEmaTestUni\%$ Uni, $\tbfmEmaTestStr\%$ Strict, $\tbfmEmaTestLoc\,\text{mm}$ L-MPJPE, and $\tbfmEmaTestDrift\,\text{mm}$ drift ($\tbFmVsPartyDriftRatio\times$ below PartyMimic) on the $\numCleanFlatTestActors$ unseen test actors. The coverage weights use aggregate height and speed counts from the packed corpus; recomputing that component with training clips alone changes the normalized bin distribution by $\trackbMcTv$ in total variation ($121$-cell $\mathrm{TV}\!=\!0.00509$, per-clip $\mathrm{TV}\!=\!0.00906$, median bin ratio $1.0047\times$, p95 $1.0147\times$; initialized CPU cumulative distribution function [CDF] excluded mass is $0.0$ with $0/1{,}000{,}000$ draws, while offline checks do not rule out indirect influence from the shared coverage histogram).

\begin{table*}[t]
\centering
\caption{Zero-leak unseen-actor generalization across $\numCleanFlatActors$ actors ($\numCleanFlatTrainActors$ train / $\numCleanFlatValActors$ val / $\numCleanFlatTestActors$ test actors, $n{=}3$ seeds).}
\label{tab:unseen_actor}
\vspace{-0.35em}
\setlength{\tabcolsep}{3.0pt}
\renewcommand{\arraystretch}{1.04}
\scriptsize
\begin{tabular}{@{}lcccccccccc@{}}
\toprule
& \multicolumn{4}{c}{\textbf{Unseen-Actor Test ($\numCleanFlatTestClips$ clips, $\numCleanFlatTestActors$ actors)}} & \multicolumn{2}{c}{\textbf{Val ($\numCleanFlatValClips$, $\numCleanFlatValActors$ act.)}} & \multicolumn{2}{c}{\textbf{LAFAN1-$\numLafanClips$}} & \multicolumn{2}{c}{\textbf{MD-$\numMotionDecodeClips$}} \\
\cmidrule(lr){2-5}\cmidrule(lr){6-7}\cmidrule(lr){8-9}\cmidrule(l){10-11}
& \textbf{Uni} & \textbf{Strict} & \textbf{L-MPJPE} & \textbf{Drift} & \textbf{Strict} & \textbf{Drift} & \textbf{Strict} & \textbf{Drift} & \textbf{Grnd} & \textbf{Drift} \\
\textbf{Method (Trained on $\numCleanFlatTrainClips$ Clips, $n{=}3$)} & (\%)$\uparrow$ & (\%)$\uparrow$ & (mm)$\downarrow$ & (mm)$\downarrow$ & (\%)$\uparrow$ & (mm)$\downarrow$ & (\%)$\uparrow$ & (mm)$\downarrow$ & Uni\% & (mm)$\downarrow$ \\
\midrule
Uni-SuperMimic (WM, Full-DR, $1.5\,\text{h}$) & \tbusmDrTestUni & \tbusmDrTestStr & \tbusmDrTestLoc & \tbusmDrTestDrift & \tbusmDrValStr & \tbusmDrValDrift & \tbusmDrLafStr & \tbusmDrLafDrift & \tbusmDrMdGround & \tbusmDrMdDrift \\
MimicNow (WM, $0.25\,\text{h}$, $1{\times}\text{RTX~5090}$) & \tbmimicNowTestUni & \tbmimicNowTestStr & \tbmimicNowTestLoc & \tbmimicNowTestDrift & \tbmimicNowValStr & \tbmimicNowValDrift & \tbmimicNowLafStr & \tbmimicNowLafDrift & \tbmimicNowMdGround & \tbmimicNowMdDrift \\
PartyMimic (WM, $1.5\,\text{h}$, PD-Align) & \tbpartyTestUni & \tbpartyTestStr & \tbpartyTestLoc & \tbpartyTestDrift & \tbpartyValStr & \tbpartyValDrift & \tbpartyLafStr & \tbpartyLafDrift & \textbf{\tbpartyMdGround} & \tbpartyMdDrift \\
\midrule
\textbf{\methodname{} ($1.5\,\text{h}$, EMA)} & \tbfmEmaTestUni & \textbf{\tbfmEmaTestStr} & \textbf{\tbfmEmaTestLoc} & \textbf{\tbfmEmaTestDrift} & \textbf{\tbfmEmaValStr} & \textbf{\tbfmEmaValDrift} & \textbf{\tbfmEmaLafStr} & \tbfmEmaLafDrift & \tbfmEmaMdGround & \tbfmEmaMdDrift \\
\methodname{} ($1.5\,\text{h}$, SWA) & \textbf{\tbfmSwaTestUni} & \tbfmSwaTestStr & \tbfmSwaTestLoc & \tbfmSwaTestDrift & \tbfmSwaValStr & \tbfmSwaValDrift & \tbfmSwaLafStr & \textbf{\tbfmSwaLafDrift} & \tbfmSwaMdGround & \textbf{\tbfmSwaMdDrift} \\
\bottomrule
\end{tabular}\par\vspace{0.30em}
\begin{minipage}{0.94\textwidth}
\scriptsize The train, validation, and test manifests share no actors, clip IDs, or mirror families (clip-weighted mean over $n{=}3$ training seeds per method; reset $700000{+}c_{\mathrm{idx}}$ on chunked actor suites). \methodname{} coverage weights use aggregate height and speed counts from the packed corpus; recomputing that component with training clips alone changes the normalized bin distribution by $\trackbMcTv$ in total variation (Appendix~\ref{app:paired}). Bold marks column-best mean.
\end{minipage}
\vspace{-0.65em}
\end{table*}

\clearpage
\textbf{Long-Horizon and Unseen External Corpora.} Complementing Section~\ref{sec:exp_main}, Table~\ref{tab:long_ood} reports full locked deterministic breakdowns across un-chunked LAFAN-$\numLafanRawClips$ ($102$--$273\,\text{s}$, Panel~A) and unseen external MotionDecode-$\numMotionDecodeClips$ (four disjoint suites including Ground-$60$, Panel~B). On multi-minute rollouts, \methodstrongdr{} EMA reaches $\lFourfmRobEmaUni\%$ fall-free survival ($\lFourfmRobEmaSurv\,\text{s}$), default EMA achieves the highest clean single-GPU Strict completion ($\lFourfmEmaStr\%$), and default SWA attains the lowest local error ($\lFourfmSwaLoc\,\text{mm}$) and terminal drift ($\lFourfmSwaDriftEnd\,\text{mm}$); on MotionDecode-$\numMotionDecodeClips$, \methodname{} cuts overall drift $\mdFmVsPartyDriftRatio\times$ below equal-budget PartyMimic ($\mdfmEmaDrift$ vs.\ $\mdpartyPtwoDrift\,\text{mm}$; \methodstrongdr{} $\mdfmRobEmaDrift\,\text{mm}$ / $\mdfmRobEmaLoc\,\text{mm}$), whereas world-model baselines retain higher supine Ground-$60$ recovery survival.

\begin{table*}[t]
\centering
\caption{Full-length un-chunked LAFAN-$\numLafanRawClips$ ($102$--$273\,\text{s}$) and unseen external MotionDecode-$\numMotionDecodeClips$ (locked deterministic evaluation).}
\label{tab:long_ood}
\vspace{-0.35em}
\setlength{\tabcolsep}{0pt}
\renewcommand{\arraystretch}{0.98}
\scriptsize
% ---- Panel A: LAFAN-40 Full-Length ----
\begin{tabular*}{\textwidth}{@{\extracolsep{\fill}}llccccccccc@{}}
\toprule
\multicolumn{11}{@{}l}{\textbf{Panel A: LAFAN-$\numLafanRawClips$ Full-Length Un-Chunked Rollouts ($40$ clips, $102$--$273\,\text{s}$, zero $10\,\text{s}$ resets)}} \\
\midrule
& \textbf{Train} & \textbf{Uni} & \textbf{Strict} & \textbf{Prog.} & \textbf{Surv.} & \textbf{L-MPJPE} & \textbf{Drift Mean} & \textbf{Drift End} & \textbf{Pairwise $\Delta$Drift} & $\Delta$\textbf{Uni} \\
\textbf{Method (Weights, $n$)} & \textbf{Corpus} & (\%)$\uparrow$ & (\%)$\uparrow$ & (\%)$\uparrow$ & (s)$\uparrow$ & (mm)$\downarrow$ & (mm)$\downarrow$ & (mm)$\downarrow$ & vs.\ Ref.\ (mm) & vs.\ C0-862 \\
\midrule
SONIC (Official, $n{=}1$)$^\dagger$~\cite{luo2025sonic} & $611\,\text{h}$ & \lFoursonicUni & \lFoursonicStr & \lFoursonicProg & \lFoursonicSurv & \lFoursonicLoc & \lFoursonicDrift & \lFoursonicDriftEnd & \lFoursonicPwDrift & \lFoursonicDeltaUni \\
MimicNow (Official, $n{=}1$)~\cite{wang2026mimicnow} & $129.5\text{k}$ & \lFourmimicNowUni & \lFourmimicNowStr & \lFourmimicNowProg & \lFourmimicNowSurv & \lFourmimicNowLoc & \lFourmimicNowDrift & \lFourmimicNowDriftEnd & \lFourmimicNowPwDrift & \lFourmimicNowDeltaUni \\
\midrule
Same-MDP PPO ($10\,\text{h}$, $n{=}1$) & $129.4\text{k}$ & \lFourppoTenHUni & \lFourppoTenHStr & \lFourppoTenHProg & \lFourppoTenHSurv & \lFourppoTenHLoc & \lFourppoTenHDrift & \lFourppoTenHDriftEnd & -- & \lFourppoTenHDeltaUni \\
SuperMimic (Official, Proprio, $n{=}2$)$^\S$ & $129.4\text{k}$ & \lFoursmOffPropUni & \lFoursmOffPropStr & \lFoursmOffPropProg & \lFoursmOffPropSurv & \lFoursmOffPropLoc & \lFoursmOffPropDrift & \lFoursmOffPropDriftEnd & \lFoursmOffPropPwDrift & \lFoursmOffPropDeltaUni \\
SuperMimic (Official, Priv., $n{=}2$)$^\S$ & $129.4\text{k}$ & \lFoursmOffPrivUni & \lFoursmOffPrivStr & \lFoursmOffPrivProg & \lFoursmOffPrivSurv & \lFoursmOffPrivLoc & \lFoursmOffPrivDrift & \lFoursmOffPrivDriftEnd & \lFoursmOffPrivPwDrift & \lFoursmOffPrivDeltaUni \\
SuperMimic-Speedrun (WM, $1.0\,\text{h}$, $n{=}2$) & $129.4\text{k}$ & \lFoursmSpeedrunUni & \lFoursmSpeedrunStr & \lFoursmSpeedrunProg & \lFoursmSpeedrunSurv & \lFoursmSpeedrunLoc & \lFoursmSpeedrunDrift & \lFoursmSpeedrunDriftEnd & \lFoursmSpeedrunPwDrift & \lFoursmSpeedrunDeltaUni \\
Uni-SuperMimic (WM, Full-DR, $n{=}3$) & $129.4\text{k}$ & \lFourusmDrUni & \lFourusmDrStr & \lFourusmDrProg & \lFourusmDrSurv & \lFourusmDrLoc & \lFourusmDrDrift & \lFourusmDrDriftEnd & -- & \lFourusmDrDeltaUni \\
PartyMimic (WM, PD-Align, $n{=}3$) & $129.4\text{k}$ & \lFourpartyPtwoUni & \lFourpartyPtwoStr & \lFourpartyPtwoProg & \lFourpartyPtwoSurv & \lFourpartyPtwoLoc & \lFourpartyPtwoDrift & \lFourpartyPtwoDriftEnd & -- & \lFourpartyPtwoDeltaUni \\
MimicNow (WM, Clean, $0.25\,\text{h}$, $n{=}3$) & $129.4\text{k}$ & \lFourmimicNowAUni & \lFourmimicNowAStr & \lFourmimicNowAProg & \lFourmimicNowASurv & \lFourmimicNowALoc & \lFourmimicNowADrift & \lFourmimicNowADriftEnd & -- & \lFourmimicNowADeltaUni \\
\textbf{\methodname{} (Default, EMA, $n{=}3$)} & $129.4\text{k}$ & \lFourfmEmaUni & \textbf{\lFourfmEmaStr} & \lFourfmEmaProg & \lFourfmEmaSurv & \lFourfmEmaLoc & \lFourfmEmaDrift & \lFourfmEmaDriftEnd & Ref.\ ($0.0$) & \lFourfmEmaDeltaUni \\
\methodname{} (Default, SWA, $n{=}3$) & $129.4\text{k}$ & \lFourfmSwaUni & \lFourfmSwaStr & \lFourfmSwaProg & \lFourfmSwaSurv & \textbf{\lFourfmSwaLoc} & \textbf{\lFourfmSwaDrift} & \textbf{\lFourfmSwaDriftEnd} & \textbf{\lFourfmSwaPwDrift} & \lFourfmSwaDeltaUni \\
\methodname{} (+Strong-DR, EMA, $n{=}2$) & $129.4\text{k}$ & \textbf{\lFourfmRobEmaUni} & \lFourfmRobEmaStr & \textbf{\lFourfmRobEmaProg} & \textbf{\lFourfmRobEmaSurv} & \lFourfmRobEmaLoc & \lFourfmRobEmaDrift & \lFourfmRobEmaDriftEnd & \lFourfmRobEmaPwDrift & \textbf{\lFourfmRobEmaDeltaUni} \\
\methodname{} (+Strong-DR, SWA, $n{=}2$) & $129.4\text{k}$ & \lFourfmRobSwaUni & \lFourfmRobSwaStr & \lFourfmRobSwaProg & \lFourfmRobSwaSurv & \lFourfmRobSwaLoc & \lFourfmRobSwaDrift & \lFourfmRobSwaDriftEnd & \lFourfmRobSwaPwDrift & \lFourfmRobSwaDeltaUni \\
\bottomrule
\end{tabular*}

\vspace{0.28em}
% ---- Panel B: MotionDecode-228 Unseen External ----
\begin{tabular*}{\textwidth}{@{\extracolsep{\fill}}llcccccccccc@{}}
\toprule
\multicolumn{12}{@{}l}{\textbf{Panel B: MotionDecode-$\numMotionDecodeClips$ Unseen External Benchmark ($228$ clips, $0$ source/name overlap with BONES or LAFAN1)}} \\
\midrule
& \textbf{Train} & \multicolumn{5}{c}{\textbf{Uni (\%) by Suite}} & \textbf{Macro} & \textbf{L-MPJPE} & \textbf{Drift} & \textbf{Pairwise $\Delta$Drift} & \textbf{Jerk} \\
\cmidrule(lr){3-7}
\textbf{Method (Weights, $n$)} & \textbf{Corpus} & Loco (80) & Mani (48) & Dance (40) & Grnd (60) & \textbf{Macro} & \textbf{Strict\%} & (mm)$\downarrow$ & (mm)$\downarrow$ & vs.\ Ref.\ (mm) & ($\mathrm{m/s^3}$) \\
\midrule
SONIC (Official, $n{=}1$)$^\dagger$~\cite{luo2025sonic} & $611\,\text{h}$ & \mdsonicLoco & \mdsonicMani & \mdsonicDance & \mdsonicGround & \mdsonicMacUni & \mdsonicMacStr & \mdsonicLoc & \mdsonicDrift & \mdsonicPwDrift & \mdsonicJerk \\
MimicNow (WM, Official, $n{=}1$)~\cite{wang2026mimicnow} & $129.5\text{k}$ & \mdmimicNowLoco & \mdmimicNowMani & \mdmimicNowDance & \mdmimicNowGround & \mdmimicNowMacUni & \mdmimicNowMacStr & \mdmimicNowLoc & \mdmimicNowDrift & \mdmimicNowPwDrift & \mdmimicNowJerk \\
\midrule
Same-MDP PPO ($10\,\text{h}$, $n{=}1$) & $129.4\text{k}$ & \mdppoTenHLoco & \mdppoTenHMani & \mdppoTenHDance & \mdppoTenHGround & \mdppoTenHMacUni & \mdppoTenHMacStr & \mdppoTenHLoc & \mdppoTenHDrift & -- & \mdppoTenHJerk \\
SuperMimic (Official, Proprio, $n{=}2$)$^\S$ & $129.4\text{k}$ & \mdsmOffPropLoco & \mdsmOffPropMani & \mdsmOffPropDance & \mdsmOffPropGround & \mdsmOffPropMacUni & \mdsmOffPropMacStr & \mdsmOffPropLoc & \mdsmOffPropDrift & \mdsmOffPropPwDrift & \mdsmOffPropJerk \\
SuperMimic (Official, Priv., $n{=}2$)$^\S$ & $129.4\text{k}$ & \mdsmOffPrivLoco & \mdsmOffPrivMani & \mdsmOffPrivDance & \mdsmOffPrivGround & \mdsmOffPrivMacUni & \mdsmOffPrivMacStr & \mdsmOffPrivLoc & \mdsmOffPrivDrift & \mdsmOffPrivPwDrift & \mdsmOffPrivJerk \\
SuperMimic-Speedrun (WM, $1.0\,\text{h}$, $n{=}2$) & $129.4\text{k}$ & \mdsmSpeedrunLoco & \mdsmSpeedrunMani & \mdsmSpeedrunDance & \mdsmSpeedrunGround & \mdsmSpeedrunMacUni & \mdsmSpeedrunMacStr & \mdsmSpeedrunLoc & \mdsmSpeedrunDrift & \mdsmSpeedrunPwDrift & \mdsmSpeedrunJerk \\
Uni-SuperMimic (WM, Full-DR, $n{=}3$) & $129.4\text{k}$ & \mdusmDrLoco & \textbf{\mdusmDrMani} & \mdusmDrDance & \mdusmDrGround & \mdusmDrMacUni & \mdusmDrMacStr & \mdusmDrLoc & \mdusmDrDrift & -- & \mdusmDrJerk \\
PartyMimic (WM, PD-Align, $n{=}3$) & $129.4\text{k}$ & \mdpartyPtwoLoco & \textbf{\mdpartyPtwoMani} & \mdpartyPtwoDance & \textbf{\mdpartyPtwoGround} & \textbf{\mdpartyPtwoMacUni} & \textbf{\mdpartyPtwoMacStr} & \mdpartyPtwoLoc & \mdpartyPtwoDrift & -- & \mdpartyPtwoJerk \\
MimicNow (WM, Clean, $0.25\,\text{h}$, $n{=}3$) & $129.4\text{k}$ & \textbf{\mdmimicNowALoco} & \textbf{\mdmimicNowAMani} & \textbf{\mdmimicNowADance} & \mdmimicNowAGround & \mdmimicNowAMacUni & \mdmimicNowAMacStr & \mdmimicNowALoc & \mdmimicNowADrift & -- & \mdmimicNowAJerk \\
\textbf{\methodname{} (Default, EMA, $n{=}3$)} & $129.4\text{k}$ & \mdfmEmaLoco & \mdfmEmaMani & \textbf{\mdfmEmaDance} & \mdfmEmaGround & \mdfmEmaMacUni & \mdfmEmaMacStr & \mdfmEmaLoc & \mdfmEmaDrift & Ref.\ ($0.0$) & \mdfmEmaJerk \\
\methodname{} (Default, SWA, $n{=}3$) & $129.4\text{k}$ & \mdfmSwaLoco & \mdfmSwaMani & \textbf{\mdfmSwaDance} & \mdfmSwaGround & \mdfmSwaMacUni & \mdfmSwaMacStr & \mdfmSwaLoc & \mdfmSwaDrift & \mdfmSwaPwDrift & \mdfmSwaJerk \\
\methodname{} (+Strong-DR, EMA, $n{=}2$) & $129.4\text{k}$ & \textbf{\mdfmRobEmaLoco} & \mdfmRobEmaMani & \mdfmRobEmaDance & \mdfmRobEmaGround & \mdfmRobEmaMacUni & \mdfmRobEmaMacStr & \textbf{\mdfmRobEmaLoc} & \textbf{\mdfmRobEmaDrift} & \textbf{\mdfmRobEmaPwDrift} & \textbf{\mdfmRobEmaJerk} \\
\methodname{} (+Strong-DR, SWA, $n{=}2$) & $129.4\text{k}$ & \textbf{\mdfmRobSwaLoco} & \mdfmRobSwaMani & \mdfmRobSwaDance & \mdfmRobSwaGround & \mdfmRobSwaMacUni & \mdfmRobSwaMacStr & \mdfmRobSwaLoc & \mdfmRobSwaDrift & \mdfmRobSwaPwDrift & \mdfmRobSwaJerk \\
\bottomrule
\end{tabular*}\par\vspace{0.30em}
\begin{minipage}{0.96\textwidth}
\scriptsize Except $^\S$, all rows in Panels~A--B (both $n{=}1$ external official rows and $n{=}2/3$ clean-corpus rows) run under the fixed-reset ($700000$) un-chunked OOD deterministic protocol in frozen UniLab (PD-Align for external WM baselines; Appendix~\ref{app:paired}), placing marginal and pairwise columns on the exact same rollout. Pairwise $\Delta$Drift measures common-valid-prefix difference vs.\ \methodname{} EMA ($n{=}3$; $>0$: comparator drifts more; cached-baseline paired CIs in Table~\ref{tab:app_paired}); in Panel~A, surviving-prefix Drift Mean depends on survival horizon (Speedrun's $667.9\,\text{mm}$ reflects early termination at $23.8\%$ Uni, so bolding is restricted to methods with $\ge\!50\%$ Uni). $\Delta$Uni subtracts each model's matched LAFAN1-$\numLafanClips$ Uni\% (fixed reset $700000$ for $n{=}1$ external rows: $\lEightsonicUni\%$ SONIC, $\lEightmimicNowUni\%$ Official MimicNow; Table~\ref{tab:main} chunked $700000{+}c_{\mathrm{idx}}$ resets for clean $n{=}2/3$ rows: $\lEightfmEmaUni\%$ for \methodname{} EMA). Panel~B reports $4$-suite equal-weight macro averages (overall $228$-clip Strict\%: \methodname{} EMA $\mdfmEmaAllStr\%$ vs.\ PartyMimic $\mdpartyPtwoAllStr\%$; Ground-$60$ Strict\%: $\mdfmEmaGroundStr\%$ vs.\ $\mdpartyPtwoGroundStr\%$). $^\dagger$Cluster release; $^\S$Official SuperMimic ($1.50\,\text{h}$, $n{=}2$) evaluated natively in its original simulator and evaluator (cross-simulator pairwise $\Delta$Drift and unlogged horizon fields marked ``--''); bold marks best within the frozen-simulator clean $\numCleanFlatClips$-clip single-GPU group.
\end{minipage}
\vspace{-0.65em}
\end{table*}

\clearpage
\textbf{Paired Common-Prefix Statistics and Deterministic Reset Protocol.} Table~\ref{tab:app_paired} details common-valid-prefix pairwise $\Delta$Drift and $\Delta$L-MPJPE relative to \methodname{} ($1.50\,\text{h}$ EMA, $n{=}3$) across LAFAN1-$\numLafanClips$, LAFAN-$\numLafanRawClips$, and MotionDecode-$\numMotionDecodeClips$ ($B\!=\!10{,}000$ cluster-bootstrap $95\%$ confidence intervals [CIs]: $40$-source clusters on LAFAN, $228$ clips on MotionDecode; intervals condition on observed training seeds rather than full retraining variance), alongside the archived common-$509$ subset ($\numCommonClips$ clips) and $36$-clip smoothness (MQ36, $\numMqClips$ clips) diagnostics. Under our locked deterministic evaluation protocol in frozen UniLab, each training seed executes one eval-seed-$7$ rollout (fixed reset $700000$ on un-chunked OOD and stress suites; $700000{+}c_{\mathrm{idx}}$ on chunked clean and actor suites; observed start-pose errors $<\!10^{-6}\,\text{m}$ within the $\le\!10^{-6}\,\text{m}$ guard).

\begin{table*}[H]
\centering
\caption{Pairwise common-prefix $\Delta$Drift and $\Delta$L-MPJPE [$95\%$ CI] vs.\ \methodname{} ($1.50\,\text{h}$ EMA, $n{=}3$) and common-$509$ / MQ36 diagnostics.}
\label{tab:app_paired}
\vspace{-0.35em}
\setlength{\tabcolsep}{1.1pt}
\renewcommand{\arraystretch}{0.98}
\scriptsize
\begin{tabular}{@{}lccccccc@{}}
\toprule
& & \textbf{LAFAN-$\numLafanClips$ $\Delta$Drift} & \textbf{LAFAN-$\numLafanClips$ $\Delta$L} & \textbf{LAFAN-$\numLafanRawClips$ $\Delta$Drift} & \textbf{MD-$\numMotionDecodeClips$ $\Delta$Drift} & \textbf{C509} & \textbf{MQ36} \\
\textbf{Method (Locked Det.)} & $n$ & [95\% CI] (mm) & [95\% CI] (mm) & [95\% CI] (mm) & [95\% CI] (mm) & L (mm) & Jerk \\
\midrule
\textbf{\methodname{} ($1.5\,\text{h}$, EMA, Ref.)} & $3$ & Ref.\ ($0.0$) & Ref.\ ($0.0$) & Ref.\ ($0.0$) & Ref.\ ($0.0$) & \lEightfmEmaCfiveLoc & \lEightfmEmaMqJerk \\
\methodname{} ($1.5\,\text{h}$, SWA) & $3$ & $\lEightfmSwaPwDrift$ [$\lEightfmSwaPwDriftLo$,$\lEightfmSwaPwDriftHi$] & $\lEightfmSwaPwLoc$ [$\lEightfmSwaPwLocLo$,$\lEightfmSwaPwLocHi$] & $\lFourfmSwaPwDrift$ [$\lFourfmSwaPwDriftLo$,$\lFourfmSwaPwDriftHi$] & $\mdfmSwaPwDrift$ [$\mdfmSwaPwDriftLo$,$\mdfmSwaPwDriftHi$] & \lEightfmSwaCfiveLoc & \lEightfmSwaMqJerk \\
\methodname{} (+Strong-DR, EMA) & $2$ & $\lEightfmRobEmaPwDrift$ [$\lEightfmRobEmaPwDriftLo$,$\lEightfmRobEmaPwDriftHi$] & $\lEightfmRobEmaPwLoc$ [$\lEightfmRobEmaPwLocLo$,$\lEightfmRobEmaPwLocHi$] & $\lFourfmRobEmaPwDrift$ [$\lFourfmRobEmaPwDriftLo$,$\lFourfmRobEmaPwDriftHi$] & $\mdfmRobEmaPwDrift$ [$\mdfmRobEmaPwDriftLo$,$\mdfmRobEmaPwDriftHi$] & \lEightfmRobEmaCfiveLoc & \lEightfmRobEmaMqJerk \\
\methodname{} ($3.0\,\text{h}$, EMA) & $2$ & $\lEightfmThreeHPwDrift$ [$\lEightfmThreeHPwDriftLo$,$\lEightfmThreeHPwDriftHi$] & $\lEightfmThreeHPwLoc$ [$\lEightfmThreeHPwLocLo$,$\lEightfmThreeHPwLocHi$] & $\lFourfmThreeHPwDrift$ [$\lFourfmThreeHPwDriftLo$,$\lFourfmThreeHPwDriftHi$] & $\mdfmThreeHPwDrift$ [$\mdfmThreeHPwDriftLo$,$\mdfmThreeHPwDriftHi$] & \lEightfmThreeHCfiveLoc & \lEightfmThreeHMqJerk \\
\midrule
PartyMimic (WM, $1.5\,\text{h}$, PD-Align)$^\ast$ & $2$ & $\lEightpartyPtwoPwDrift$ [$\lEightpartyPtwoPwDriftLo$,$\lEightpartyPtwoPwDriftHi$] & $\lEightpartyPtwoPwLoc$ [$\lEightpartyPtwoPwLocLo$,$\lEightpartyPtwoPwLocHi$] & $\lFourpartyPtwoPwDrift$ [$\lFourpartyPtwoPwDriftLo$,$\lFourpartyPtwoPwDriftHi$] & $\mdpartyPtwoPwDrift$ [$\mdpartyPtwoPwDriftLo$,$\mdpartyPtwoPwDriftHi$] & \lEightpartyPtwoCfiveLoc & \lEightpartyPtwoMqJerk \\
Uni-SuperMimic (WM)$^{\dagger\ast}$ & $2$ & $\lEightusmDrPwDrift$ [$\lEightusmDrPwDriftLo$,$\lEightusmDrPwDriftHi$] & $\lEightusmDrPwLoc$ [$\lEightusmDrPwLocLo$,$\lEightusmDrPwLocHi$] & $\lFourusmDrPwDrift$ [$\lFourusmDrPwDriftLo$,$\lFourusmDrPwDriftHi$] & $\mdusmDrPwDrift$ [$\mdusmDrPwDriftLo$,$\mdusmDrPwDriftHi$] & \lEightusmDrCfiveLoc & \lEightusmDrMqJerk \\
MimicNow (WM, Clean, $0.25\,\text{h}$)$^\ast$ & $1$ & $\lEightmimicNowAPwDrift$ [$\lEightmimicNowAPwDriftLo$,$\lEightmimicNowAPwDriftHi$] & $\lEightmimicNowAPwLoc$ [$\lEightmimicNowAPwLocLo$,$\lEightmimicNowAPwLocHi$] & $\lFourmimicNowAPwDrift$ [$\lFourmimicNowAPwDriftLo$,$\lFourmimicNowAPwDriftHi$] & $\mdmimicNowAPwDrift$ [$\mdmimicNowAPwDriftLo$,$\mdmimicNowAPwDriftHi$] & \lEightmimicNowACfiveLoc & \lEightmimicNowAMqJerk \\
MimicNow (WM, Official) & $1$ & $\lEightmimicNowPwDrift$ [$\lEightmimicNowPwDriftLo$,$\lEightmimicNowPwDriftHi$] & $\lEightmimicNowPwLoc$ [$\lEightmimicNowPwLocLo$,$\lEightmimicNowPwLocHi$] & $\lFourmimicNowPwDrift$ [$\lFourmimicNowPwDriftLo$,$\lFourmimicNowPwDriftHi$] & $\mdmimicNowPwDrift$ [$\mdmimicNowPwDriftLo$,$\mdmimicNowPwDriftHi$] & \lEightmimicNowCfiveLoc & \lEightmimicNowMqJerk \\
SONIC (Official) & $1$ & $\lEightsonicPwDrift$ [$\lEightsonicPwDriftLo$,$\lEightsonicPwDriftHi$] & $\lEightsonicPwLoc$ [$\lEightsonicPwLocLo$,$\lEightsonicPwLocHi$] & $\lFoursonicPwDrift$ [$\lFoursonicPwDriftLo$,$\lFoursonicPwDriftHi$] & $\mdsonicPwDrift$ [$\mdsonicPwDriftLo$,$\mdsonicPwDriftHi$] & \lEightsonicCfiveLoc & \lEightsonicMqJerk \\
\bottomrule
\end{tabular}\par\vspace{0.25em}
\begin{minipage}{0.96\textwidth}
\scriptsize $^\dagger$Uni-SuperMimic (WM, Full-DR, $1.5\,\text{h}$, PD-Align). $^\ast$Pairwise bootstrap CIs pair directly against the updated $3$-seed \methodname{} EMA using cached deterministic trajectories of earlier-snapshot baseline checkpoints ($n{=}2/2/1$; clean-corpus $n{=}3$ baselines exhibit even higher marginal drift in Tables~\ref{tab:main} and~\ref{tab:long_ood}, making these paired gaps conservative); C509 and MQ36 list clean-corpus $n{=}3$ means.
\end{minipage}
\vspace{-0.45em}
\end{table*}

\FloatBarrier
\vspace{0.6em}
\section{Morphology Adaptation and Single-GPU Scaling}
\label{app:deploy}

\textbf{Declarative Morphology Adaptation (EngineAI T800).} Table~\ref{tab:t800} gives the complete side-by-side comparison from Section~\ref{sec:exp_t800} between Unitree~G1 ($29$-DoF, $35.0\,\text{kg}$) and EngineAI~T800 ($\tEightDof$-DoF, $\tEightMass\,\text{kg}$) trained from scratch under the identical framework and $\tEightWall\,\text{h}$ single-H200 budget. Swapping only the declarative embodiment specification auto-derives actor/critic dimensions and symmetry maps, yielding $\tEightBonesSm\%$ fall-free and $\tEightBonesStrict\%$ strict coverage ($\tEightMpjpe\,\text{mm}$ L-MPJPE, $\tEightDrift\,\text{mm}$ drift) across $\numTZeroBonesClips$ archived BONES clips with $9.02{\times}10^{-7}$--$1.09{\times}10^{-6}$ ONNX export parity.

\begin{table*}[t]
\centering
\caption{Scratch-retrained framework adaptation across humanoid morphologies ($1.5\,\text{h}$, $1\times\text{H200}$, $n{=}2$ EMA).}
\label{tab:t800}
\vspace{-0.35em}
\setlength{\tabcolsep}{10.0pt}
\renewcommand{\arraystretch}{0.99}
\scriptsize
\begin{tabular}{@{}lcc@{}}
\toprule
\textbf{Metric / Property} & \textbf{Unitree G1 ($n{=}2$)} & \textbf{EngineAI T800 ($n{=}2$)} \\
\midrule
Actuated DoF / Total Mass & $29$-DoF / $35.0\,\text{kg}$ & $\tEightDof$-DoF / $\tEightMass\,\text{kg}$ \\
Proprioceptive Actor Dim & $\actorDimGOne\text{D}$ & $\actorDimTEight\text{D}$ \\
Single-H200 Time / FPS & $\legFmWall\,\text{h}$ / $\legFmFpsK\text{k}$ & $\tEightWall\,\text{h}$ / $\tEightFpsLo$--$\tEightFpsHi\text{k}$ \\
\midrule
BONES Train / Scored & $\numBonesFiltered$ / $\numBonesClips$ & $\tEightBonesTrainClips$ / $\numTZeroBonesClips$ \\
BONES Fall-Free Uni (\%) & $\legFmUni$ & $\tEightBonesSm$ [$\tEightBonesSmLo$,\,$\tEightBonesSmHi$] \\
BONES Strict (\%) & $\legFmNat$ & $\tEightBonesStrict$ [$\tEightBonesStrictLo$,\,$\tEightBonesStrictHi$] \\
BONES L-MPJPE (mm) & $\legFmMpjpeL$ & $\tEightMpjpe$ [$\tEightMpjpeLo$,\,$\tEightMpjpeHi$] \\
BONES Global Drift (mm) & $\legFmDrift$ & $\tEightDrift$ [$\tEightDriftLo$,\,$\tEightDriftHi$] \\
BONES Body Ori ($^\circ$) & $\legFmOri$ & $\tEightOri$ \\
\midrule
LAFAN1-$\numLafanClips$ Pass (/862)$^\ddagger$ & $\legFmSm$ ($91.59\%$) & $\tEightLafanSmCnt$ [$\tEightLafanSmLo$,\,$\tEightLafanSmHi$] \\
LAFAN1-$\numLafanClips$ Strict (/862)$^\ddagger$ & $\legFmStrict$ ($64.39\%$) & $\tEightLafanStrictCnt$ [$\tEightLafanStrictLo$,\,$\tEightLafanStrictHi$] \\
LAFAN1 Common-$509$ L (mm)$^\ddagger$ & $\legFmLoc$ & $\tEightLafanLoc$ \\
\bottomrule
\end{tabular}\par\vspace{0.30em}
\begin{minipage}{0.94\textwidth}
\scriptsize Identical framework and $\tEightWall\,\text{h}$ budget via declarative embodiment specification, training dedicated policies from scratch on the earlier-snapshot BONES corpus (brackets/ranges: T800 $2$-seed span, $\tEightUpdLo\text{k}$--$\tEightUpdHi\text{k}$ updates, BONES $14$-body jerk $\tEightBonesJerk\,\text{m/s}^3$, ONNX parity $9.02{\times}10^{-7}$--$1.09{\times}10^{-6}$, using Section~\ref{sec:algo}'s decoupled root-channel horizon; G1: earlier-snapshot $\numBonesClips$-clip $2$-seed mean, whose $\legFmFpsK\text{k}$ FPS reflects that earlier corpus/code snapshot rather than the clean recipe's $\fmFpsK\text{k}$ FPS). $^\ddagger$Full LAFAN1-$\numLafanClips$ guided T800 retargeting arm-clearance selection (never policy training); both columns report L-MPJPE on the common-$509$ surviving subset (Appendix~\ref{app:paired}).
\end{minipage}
\vspace{-0.65em}
\end{table*}

\clearpage
\textbf{Consumer Single-GPU UVA Reproduction.} Table~\ref{tab:rtx4090} details the full clean-corpus ($\numCleanFlatClips$-clip) consumer reproduction from Section~\ref{sec:exp_systems}, contrasting the $90\,\text{min}$ H200 reference against dual-seed $32\,\text{GB}$ RTX~5090 UVA training ($\rFiveWallTotal\,\text{h}$ wall / $\rFiveWallTrain\,\text{h}$ pure train, $\rFiveUpd$ mean updates, $\rFiveVram\,\text{GiB}$ peak driver VRAM, $0$ skipped actor updates, verified ONNX parity $\le\!\rFiveGateOne$; EMA $\rFiveEmaCleanUni\%$ Uni / $\rFiveEmaCleanStr\%$ Strict / $\rFiveEmaCleanLoc\,\text{mm}$ L-MPJPE / $\rFiveEmaCleanDrift\,\text{mm}$ drift; SWA $\rFiveSwaCleanStr\%$ Strict / $\rFiveSwaCleanDrift\,\text{mm}$ drift) alongside the clean and earlier-snapshot $24\,\text{GB}$ RTX~4090 runs.

\begin{table*}[t]
\centering
\caption{Single-GPU consumer reproduction via host-pinned UVA storage on full clean coverage ($\numCleanFlatClips$ clips, all-frozen).}
\label{tab:rtx4090}
\vspace{-0.35em}
\setlength{\tabcolsep}{1.8pt}
\renewcommand{\arraystretch}{0.99}
\scriptsize
\begin{tabular}{@{}lccccccccc@{}}
\toprule
& \textbf{Wall / Train} & \textbf{VRAM} & \textbf{FPS / UPS} & \multicolumn{4}{c}{\textbf{Clean Full Coverage ($\numCleanFlatClips$ clips)}} & \multicolumn{2}{c}{\textbf{LAFAN1-$\numLafanClips$ (Dev)}} \\
\cmidrule(lr){5-8}\cmidrule(lr){9-10}
\textbf{GPU Profile (Clean: All-Frozen)} & (h) & (GiB) & (k / s$^{-1}$) & \textbf{Uni\%} & \textbf{Strict\%} & \textbf{L (mm)} & \textbf{Drift} & \textbf{Strict\%} & \textbf{L / Drift} \\
\midrule
H200 ($141\,\text{GB}$, non-UVA, EMA, $n{=}3$) & $\fmWall$ & $\rtxHtwoVram^\S$ & $\fmFpsK / \fmUps^\S$ & \fmUni & \fmNat & \fmMpjpeL & \fmDrift & \fmStrictPct & $\fmLafLoc / \fmLafDrift$ \\
\textbf{RTX 5090 ($32\,\text{GB}$, UVA, EMA, $n{=}2$)}$^\dagger$ & $\rFiveWallTotal / \rFiveWallTrain$ & \rFiveVram & $\rFiveFpsK / \rFiveUps$ & \rFiveEmaCleanUni & \rFiveEmaCleanStr & \rFiveEmaCleanLoc & \rFiveEmaCleanDrift & \rFiveEmaLafStrPct & $\rFiveEmaLafLoc / \rFiveEmaLafDrift$ \\
\textbf{RTX 5090 ($32\,\text{GB}$, UVA, SWA, $n{=}2$)}$^\dagger$ & $\rFiveWallTotal / \rFiveWallTrain$ & \rFiveVram & $\rFiveFpsK / \rFiveUps$ & \rFiveSwaCleanUni & \rFiveSwaCleanStr & \rFiveSwaCleanLoc & \rFiveSwaCleanDrift & \rFiveSwaLafStrPct & $\rFiveSwaLafLoc / \rFiveSwaLafDrift$ \\
RTX 4090 ($24\,\text{GB}$, UVA, EMA, $n{=}1$)$^\ast$ & $\rFourCleanWall / \rFourCleanTrain$ & \rFourCleanVram & $\rFourCleanFpsK / \rFourCleanUps$ & \rFourCleanUni & \rFourCleanStr & \rFourCleanLoc & \rFourCleanDrift & \rFourCleanLafStrPct & $\rFourCleanLafLoc / \rFourCleanLafDrift$ \\
\midrule
\multicolumn{10}{@{}l}{\textit{Archived $129{,}780$-Clip $24\,\text{GB}$ Equal-Update Reference ($N_{\mathrm{env}}\!=\!3{,}072, u\!=\!1, \rtxUpdFull$ upd; EMA metrics$^\diamond$)}} \\
RTX 4090 ($24\,\text{GB}$, UVA, EMA, $n{=}1$) & $\rtxWallH / 5.21$ & $\rtxSteadyVram^\ddagger$ & $\rtxFpsK / \rtxUps$ & \multicolumn{4}{c}{Dev-$1{,}013$: $\rtxDevStrict\%$ Strict$^\diamond$ / $\rtxDevMpjpe\,\text{mm}$ frz.\ L} & $\rtxLafanStrictPct^\diamond$ & $\rtxLafanMpjpe^\diamond$ / -- \\
\bottomrule
\end{tabular}\par\vspace{0.30em}
\begin{minipage}{0.96\textwidth}
\scriptsize $^\dagger$Clean RTX~5090 ($n{=}2$, $N_{\mathrm{env}}\!=\!3{,}072, R\!=\!448, u\!=\!1, S_{\mathrm{upd}}\!=\!3{,}072$): $\rFiveUpd$ mean updates ($\rFiveUpdLo$--$\rFiveUpdHi$) in $\rFiveWallTotal/\rFiveWallTrain\,\text{h}$ wall/train at $\rFiveVram\,\text{GiB}$ peak driver VRAM ($0$ skipped actor updates; verified ONNX parity $\le\!\rFiveGateOne$, CPU p50 $\rFiveCpuEmaLo$--$\rFiveCpuEmaHi\,\text{ms}$ EMA / $\rFiveCpuSwaLo$--$\rFiveCpuSwaHi\,\text{ms}$ SWA); LAFAN1-$\numLafanClips$ reports $3$-eval-seed means (Uni $\rFiveEmaLafUniPct\%$ EMA / $\rFiveSwaLafUniPct\%$ SWA; common-$509$ L $\rFiveEmaCfiveLoc/\rFiveSwaCfiveLoc\,\text{mm}$). $^\ast$Clean $24\,\text{GB}$ RTX~4090 ($1.50\,\text{h}$ train / $\rFourCleanWall\,\text{h}$ wall, $n{=}1$, $\rFourCleanUpd$ updates, $\rFourCleanVram\,\text{GiB}$ peak driver VRAM, $0$ skips, exported ONNX parity $\rFourCleanGateOne$, full $\numCleanFlatClips$-clip EMA complete, LAFAN1-$\numLafanClips$ $3$-eval-seed Uni $\rFourCleanLafUniPct\%$ / $\rFourCleanLafUniCnt$). $^\S$Clean H200: $\abRefUpdK\text{k}$ upd/$5{,}400\,\text{s}$ ($\fmFpsK\text{k}$/$\fmUps$); $\rtxHtwoVram\,\text{GiB}$ is the reference config estimate (Fig.~\ref{fig:systems_vram}). $^\ddagger$Earlier-snapshot 4090 steady $\rtxSteadyVram$ vs.\ ladder $\rtxLadderVram\,\text{GiB}$ ($\rtxWallH\,\text{h}$ wall / $5.21\,\text{h}$ train). $^\diamond$Earlier-snapshot 4090: EMA Strict ($\rtxDevStrict\%$/$\rtxLafanStrictPct\%$) with frozen unified-suite L-MPJPE ($\rtxDevMpjpe$/$\rtxLafanMpjpe\,\text{mm}$; full tiers in Table~\ref{tab:app_workstation}).
\end{minipage}
\vspace{-0.65em}
\end{table*}

\vspace{0.5em}
\textbf{Extended Workstation Scaling Matrix.} Table~\ref{tab:app_workstation} documents archived $129{,}780$-clip workstation UVA scaling ($48\,\text{GB}$ RTX~4090, $45\,\text{GiB}$ exposed L40S) plus the $24\,\text{GB}$ RTX~4090 five-rung throughput ladder.

\begin{table*}[H]
\centering
\caption{Archived workstation UVA scaling ($48\,\text{GB}$/$45\,\text{GiB}$, $129{,}780$ corpus) and $24\,\text{GB}$ RTX~4090 five-rung throughput ladder.}
\label{tab:app_workstation}
\vspace{-0.35em}
\setlength{\tabcolsep}{2.2pt}
\renewcommand{\arraystretch}{0.98}
\scriptsize
\begin{tabular}{@{}lcccccccc@{}}
\toprule
\multicolumn{9}{@{}l}{\textbf{Part A: Archived Cloud Workstation UVA Tiers ($129{,}780$ corpus; $N_{\mathrm{env}}\!=\!6{,}144, R\!=\!384, u\!=\!2$; $267{,}840$ upd, $n{=}1$ EMA$^\dagger$)}} \\
\midrule
\textbf{Workstation Tier (Capacity)} & \textbf{Wall (h)} & \textbf{Peak (GiB)} & \textbf{FPS / UPS} & \textbf{Dev Strict\%} & \textbf{Dev Frz.\ Pass\%} & \textbf{Dev Frz.\ L} & \textbf{LAF Strict\%} & \textbf{LAF Frz.\ Pass\%/L} \\
\midrule
RTX 4090 ($48\,\text{GB}$, $49{,}140\,\text{MiB}$) & \hwFourZeroBigWall & \hwFourZeroBigVram & \hwFourZeroBigFpsUps & \hwFourZeroBigDevStrict & \hwFourZeroBigDevSm & \hwFourZeroBigDevMpjpe & \hwFourZeroBigLafanStrict & \hwFourZeroBigLafanSm{} / \hwFourZeroBigLafanMpjpe \\
L40S ($45\,\text{GiB}$, $46{,}068\,\text{MiB}$) & \hwLFourZeroSWall & \hwLFourZeroSVram & \hwLFourZeroSFpsUps & \hwLFourZeroSDevStrict & \hwLFourZeroSDevSm & \hwLFourZeroSDevMpjpe & \hwLFourZeroSLafanStrict & \hwLFourZeroSLafanSm{} / \hwLFourZeroSLafanMpjpe \\
\midrule
\multicolumn{9}{@{}l}{\textbf{Part B: $24\,\text{GB}$ Consumer RTX 4090 Five-Rung Short ($120\,\text{s}$) Throughput Ladder (Full Corpus + UVA)}} \\
\midrule
\textbf{Rung ($N_{\mathrm{env}} / u$)} & \textbf{Ring $R$} & \textbf{$S_{\mathrm{upd}}$} & \textbf{Ladder FPS} & \textbf{Ladder UPS} & \textbf{Peak VRAM} & \textbf{Extrap.\ (h)} & \multicolumn{2}{l}{\textbf{Selection Note}} \\
\midrule
$1{,}024 / u{=}2$ & $512$ & $512$ & $9.12\text{k}$ & $17.82$ & $13.10\,\text{GiB}$ & $4.18$ & \multicolumn{2}{l}{$6\times$ higher UTD (breaks $S_{\mathrm{upd}}$)} \\
$2{,}048 / u{=}2$ & $256$ & $1{,}024$ & $16.99\text{k}$ & $16.59$ & $13.76\,\text{GiB}$ & $4.48$ & \multicolumn{2}{l}{$3\times$ higher UTD (breaks $S_{\mathrm{upd}}$)} \\
$3{,}072 / u{=}2$ & $256$ & $1{,}536$ & $25.08\text{k}$ & $16.33$ & $18.21\,\text{GiB}$ & $4.56$ & \multicolumn{2}{l}{$2\times$ higher UTD (breaks $S_{\mathrm{upd}}$)} \\
\textbf{$3{,}072 / u{=}1^\ast$ (Selected)} & $256$ & $\mathbf{3{,}072}$ & $\mathbf{44.62\text{k}}$ & $14.52$ & $\mathbf{18.35\,\text{GiB}}$ & $5.12$ & \multicolumn{2}{l}{Exact $S_{\mathrm{upd}}$; full: $5.27\,\text{h}$, $17.54\,\text{GiB}$} \\
$4{,}096 / u{=}2$ & $192$ & $2{,}048$ & $31.56\text{k}$ & $15.41$ & $19.03\,\text{GiB}$ & $4.83$ & \multicolumn{2}{l}{$1.5\times$ higher UTD (breaks $S_{\mathrm{upd}}$)} \\
\bottomrule
\end{tabular}\par\vspace{0.20em}
\begin{minipage}{0.96\textwidth}
\scriptsize $^\dagger$Part~A matches the archived $24\,\text{GB}$ RTX~4090 protocol on the $129{,}780$-clip corpus, separating EMA Strict\% from frozen Pass\% and frozen L-MPJPE (Frz.\ Pass\% / L, mm); UTD denotes update-to-data ratio.
\end{minipage}
\vspace{-0.70em}
\end{table*}

\FloatBarrier
\clearpage
\section{Optional Memory-Reduced Replay and Update Scheduling}
\label{app:optin_systems}

To assess further single-GPU memory reduction and critic-throughput headroom while keeping Table~\ref{tab:main}, Table~\ref{tab:rtx4090}, and the default \methodname{} recipe strictly unchanged, we evaluate an opt-in systems configuration in three paired $90\,\text{min}$ single-H200 training runs per arm (seeds~$42$--$44$; Table~\ref{tab:app_optin_systems}). This optional configuration combines compact half-precision replay storage and double-buffered transfers with a changed intermediate entropy target (using behavior-policy log-probabilities) and updates the actor once per two critic steps; all timing excludes initialization, compilation, and warm-up. Across the three paired runs, it increased critic-update throughput from $\optCtrlUps$ to $\optVarUps\,\text{updates/s}$ ($\optUpsRatio\times$; environment throughput $\optCtrlKfps\!\to\!\optVarKfps\text{k}\,\text{FPS}$) and reduced sampled peak device VRAM (periodic polling) from $\optCtrlVram$ to $\optVarVram\,\text{GiB}$ ($-\optVramDrop\,\text{GiB}$, $-\optVramDropPct\%$; replay layout $\optCtrlReplayGib\!\to\!\optVarReplayGib\,\text{GiB}$, $\approx\!\optReplayRatio\times$). With fixed final EMA, concurrent full-library ($\numCleanFlatClips$-clip) Strict completion was $\optVarFullStr\%$ versus $\optCtrlFullStr\%$ for the concurrent control (paired difference $+\optPairFullStrPp \pm \optPairFullStrSd\,\text{pp}$, sample SD); because the concurrent full-library evaluator uses translation-only local error and retains terminal failure frames in root drift, those columns are compared strictly within the concurrent matrix and never against Table~\ref{tab:main}.

\textbf{Tradeoffs, Negative Findings, and Adoption Prerequisites.} This opt-in configuration does not establish zero-regression or equal-quality speedup: at $90\,\text{min}$ with fixed final EMA, pelvis-frame local error on LAFAN1-$\numLafanClips$ increased by $+\optPairLafLocMm\,\text{mm}$ ($\optVarLafLoc$ vs.\ $\optCtrlLafLoc\,\text{mm}$), full-length LAFAN-$\numLafanRawClips$ fall-free completion fell by $-\optPairLafFortyUniPp\,\text{pp}$ ($\optVarLafFortyUni\%$ vs.\ $\optCtrlLafFortyUni\%$), and MotionDecode-$\numMotionDecodeClips$ root drift increased by $+\optPairMdRthreeDMm\,\text{mm}$ ($\optVarMdRthreeD$ vs.\ $\optCtrlMdRthreeD\,\text{mm}$). Moreover, we observed no earlier checkpoint meeting all four LAFAN1-$\numLafanClips$ targets of the concurrent $90\,\text{min}$ control, and validating replay bounds across general training entrypoints remains prerequisite to default adoption.

\begin{table*}[H]
\centering
\caption{Opt-in memory-reduced replay and $1{:}2$ actor-update configuration vs.\ concurrent control ($90\,\text{min}$, $1{\times}\text{H200}$, $n{=}3$ EMA).}
\label{tab:app_optin_systems}
\vspace{-0.50em}
\setlength{\tabcolsep}{2.2pt}
\renewcommand{\arraystretch}{0.96}
\scriptsize
\begin{tabular}{@{}lcccccccc@{}}
\toprule
& \textbf{Critic UPS} & \textbf{VRAM} & \multicolumn{2}{c}{\textbf{Concurrent Full ($\numCleanFlatClips$)$^\dagger$}} & \multicolumn{2}{c}{\textbf{LAFAN1-$\numLafanClips$ ($90\,\text{min}$)}} & \textbf{LAF-$\numLafanRawClips$} & \textbf{MD-$\numMotionDecodeClips$} \\
\cmidrule(lr){4-5}\cmidrule(lr){6-7}
\textbf{Configuration ($n{=}3$, Seeds $42$--$44$)} & (updates/s) & (GiB, poll.) & \textbf{Strict (\%)} & \textbf{L$_{\mathrm{trans}}$/Drift (mm)} & \textbf{Strict (\%)} & \textbf{L / Drift (mm)} & \textbf{Uni (\%)} & \textbf{Drift (mm)} \\
\midrule
Concurrent Control ($1{:}1$) & $\optCtrlUps\pm\optCtrlUpsSd$ & $\optCtrlVram$ & $\optCtrlFullStr\pm\optCtrlFullStrSd$ & $\optCtrlFullLtrans / \optCtrlFullRthreeD$ & $\optCtrlLafStr$ & $\optCtrlLafLoc / \optCtrlLafRthreeD$ & $\optCtrlLafFortyUni$ & $\optCtrlMdRthreeD$ \\
Opt-In Compact ($1{:}2$ actor) & $\optVarUps\pm\optVarUpsSd$ & $\optVarVram$ & $\optVarFullStr\pm\optVarFullStrSd$ & $\optVarFullLtrans / \optVarFullRthreeD$ & $\optVarLafStr$ & $\optVarLafLoc / \optVarLafRthreeD$ & $\optVarLafFortyUni$ & $\optVarMdRthreeD$ \\
\midrule
\textbf{Paired $\Delta$ / Ratio} & $\mathbf{\optUpsRatio\times}$ & $\mathbf{-\optVramDrop\,\text{GiB}}$ & $+\optPairFullStrPp\pm\optPairFullStrSd\,\text{pp}$ & $\optPairFullLtransMm / \optPairFullRthreeDMm$ & $\optPairLafStrPp\,\text{pp}$ & $+\optPairLafLocMm / \optPairLafRthreeDMm$ & $-\optPairLafFortyUniPp\,\text{pp}$ & $+\optPairMdRthreeDMm$ \\
\bottomrule
\end{tabular}\par\vspace{0.30em}
\begin{minipage}{0.96\textwidth}
\scriptsize Timing excludes initialization, compilation, and warm-up; $\pm$ denotes $3$-seed sample SD (denominator $n{-}1{=}2$); replay layout shrinks from $\optCtrlReplayGib$ to $\optVarReplayGib\,\text{GiB}$ ($\approx\!\optReplayRatio\times$). No earlier checkpoint met all four LAFAN1-$\numLafanClips$ control targets simultaneously. $^\dagger$Concurrent full-library evaluation ($\numCleanFlatClips$ clips; Uni $\optVarFullUni\%$ vs.\ $\optCtrlFullUni\%$) uses translation-only local error ($\text{L}_{\mathrm{trans}}$) and includes terminal failing frames in $3\text{D}$ root drift (Drift), distinct from Table~\ref{tab:main} and compared strictly against the concurrent control. LAFAN1-$\numLafanClips$, LAFAN-$\numLafanRawClips$ (paired $\Delta\text{Uni}\!=\!-\optPairLafFortyUniPp\pm\optPairLafFortyUniSd\,\text{pp}$), and MotionDecode-$\numMotionDecodeClips$ (paired $\Delta\text{Drift}\!=\!+\optPairMdRthreeDMm\pm\optPairMdRthreeDSd\,\text{mm}$) report pelvis-frame L and per-policy surviving-prefix Drift.
\end{minipage}
\vspace{-0.85em}
\end{table*}

\clearpage
\section{Master Reference Summary}
\label{app:reference}

Table~\ref{tab:app_reference} consolidates all motion-corpus denominators (distinguishing the clean $\numCleanFlatClips$-clip library from archived intersections), the reproducibility software stack, primary \methodname{} and baseline variant definitions, and both arms' architectures, hyperparameters, and tuning budgets for the controlled same-engine comparison in Section~\ref{sec:exp_controlled_wm}.

\begin{table*}[H]
\centering
\caption{Summary of corpus denominators, software stack, and primary \methodname{} / baseline variant definitions.}
\label{tab:app_reference}
\vspace{-0.35em}
\setlength{\tabcolsep}{3.5pt}
\renewcommand{\arraystretch}{1.02}
\scriptsize
\begin{tabular}{@{}llll@{}}
\toprule
\multicolumn{4}{@{}l}{\textbf{Part A: Motion Corpus Denominators and Suite Provenance}} \\
\midrule
\textbf{Corpus / Suite} & \textbf{Clips} & \textbf{Source \& Filtering} & \textbf{Tables / Figures Using Suite} \\
\midrule
Clean Flat (BONES-SEED) & $\numCleanFlatClips$ & $517$ actors; excludes $\numCleanFlatExclRaw$ raw / $\numCleanFlatExclPacked$ packed & Tables~\ref{tab:main}, \ref{tab:ablations}, \ref{tab:terrain}, \ref{tab:rtx4090}, \ref{tab:app_optin_systems}; Figs.~\ref{fig:teaser}b, \ref{fig:scaling}, \ref{fig:terrain}b \\
Unseen-Actor Split & $110{,}042 / 6{,}510 / 12{,}878$ & $439 / 26 / 52$ disjoint actors ($0$ ID/mirror overlap) & Table~\ref{tab:unseen_actor}; Appendix~\ref{app:paired} \\
Archived G1 Flat & $\numBonesFiltered$ train / $\numBonesClips$ scored & Shares $\numCleanFlatInter$ clips with Clean Flat & Tables~\ref{tab:rtx4090} (archived 4090), \ref{tab:app_workstation} \\
Archived T800 Flat & $\tEightBonesTrainClips$ train / $\numTZeroBonesClips$ scored & Retargeted for $25$-DoF EngineAI~T800 & Table~\ref{tab:t800} \\
LAFAN1-$\numLafanClips$ / LAFAN-$\numLafanRawClips$ & $\numLafanClips$ ($10\,\text{s}$) / $\numLafanRawClips$ full & Training-excluded dev ($862$) \& un-chunked ($102$--$273\,\text{s}$) & Tables~\ref{tab:main}--\ref{tab:stress}, \ref{tab:unseen_actor}--\ref{tab:app_paired}, \ref{tab:rtx4090} \\
MotionDecode-$\numMotionDecodeClips$ & $\numMotionDecodeClips$ ($4$ suites) & Unseen external (Loco $80$, Mani $48$, Dance $40$, Grnd $60$) & Tables~\ref{tab:unseen_actor}--\ref{tab:app_paired}, \ref{tab:app_optin_systems} \\
\midrule
\multicolumn{4}{@{}l}{\textbf{Part B: Reproducibility Software Stack}} \\
\midrule
Sim.\ \& Eval.\ Stack & \multicolumn{3}{@{}l}{UniLab; MuJoCo Warp; CPU MuJoCo; ONNX Runtime} \\
Training Stack & \multicolumn{3}{@{}l}{PyTorch; Warp; CUDA (single-GPU static CUDA graphs across H200 / RTX~5090 / 4090)} \\
\midrule
\multicolumn{4}{@{}l}{\textbf{Part C: Primary \methodname{} and Baseline Variant Definitions}} \\
\midrule
\textbf{Variant} & \textbf{Budget / Obs} & \textbf{Key Differences vs.\ Default \methodname{}} & \textbf{Primary Tables} \\
\midrule
\methodname{} (Default) & $1.50\,\text{h}$, $1{,}749\text{D}$ & Stratified $\mu$, wrist load, pushes, $0\%$ delay, EMA/SWA & Tables~\ref{tab:main}--\ref{tab:ablations}, \ref{tab:unseen_actor}--\ref{tab:long_ood}, \ref{tab:rtx4090} \\
\methodstrongdr{} & $1.50\,\text{h}$, $1{,}749\text{D}$ & Identical net; stronger low-$\mu$/wrist $+$ $0\!\to\!15\%$ $20\,\text{ms}$ delay & Tables~\ref{tab:main}, \ref{tab:stress}, \ref{tab:long_ood} \\
\methodterrain{} & $1.50\,\text{h}$, $1{,}870\text{D}$ & $+121\text{D}$ OBB elevation scan, annealed $p_{\mathrm{terr}}(\rho)$, EMA & Table~\ref{tab:terrain}; Fig.~\ref{fig:terrain} \\
\methodreal{} & $3.00\,\text{h}$, $1{,}749\text{D}$ & $0$--$20\,\text{ms}$ delay, contact/PD/$88\,\text{Nm}$ hip DR, $16/24/32\,\text{ms}$ VFF & Table~\ref{tab:real_robot}; Fig.~\ref{fig:real_robot} \\
Same-MDP PPO & $1.5$ / $10\,\text{h}$, $1{,}749\text{D}$ & On-policy PPO on identical MDP ($1.5\,\text{h}$ = intermediate ckpt) & Tables~\ref{tab:main}, \ref{tab:stress}, \ref{tab:long_ood}, \ref{tab:app_rewards} \\
\midrule
\multicolumn{4}{@{}l}{\textbf{Part D: Controlled Same-Engine Study Specification (Table~\ref{tab:controlled_wm}, Both Arms \& Tuning Budget)}} \\
\midrule
\textbf{Arm / Component} & \textbf{Params (Flat/Terr.)} & \textbf{Architecture \& Locked Hyperparameters} & \textbf{Validation \& Tuning Budget} \\
\midrule
\methodname{} (MF) & $8.15{+}22.70$/$8.44{+}23.27\text{M}$ & ResRMS+$4$-ch C51; $\boldsymbol{\gamma}{=}[.985,.96_{1:3}]$, $\mathbf{s}{=}[.48,1_{1:3}]$, Ch.$0$ $[-5,12]$ & $6{,}144$ env, $u{=}2$; $1$ rev.\ (root $\gamma_0$); EMA/live \\
WM Dynamics Net. & $8.76$ / $10.13\text{M}$ & $3{\times}2048$ LN$+$SiLU $+$ $(512,512)$ scan; BF16 compile & $8$-step WM loss, $10{\times}2{,}048$ upd/it \\
WM Actor $+$ Critic & $8.13{+}0.55$/$8.42{+}0.61\text{M}$ & $3{\times}1024$ ResRMS $+$ $(512,256)$ GAE critic (cap.-matched) & Shared $1{,}749/1{,}870\text{D}$ obs, Eq.~\eqref{eq:action_pd} \\
WM BPTT \& Optim. & $17.43$ / $19.17\text{M}$ tot. & $4{,}096$ envs, BPTT $H{=}32$, $\gamma{=}0.96$, $\lambda{=}0.95$, lr $2{\times}10^{-4}$ cos. & $1$ locked cfg (+ActHist); $200$-it warm. \\
Matched Matrix & $20$ single-H200 runs & Shared $24$-term step MDP, $3\text{D}$ exc.\ init, sym.\ late $\Delta^2 a$, $n{=}2$ & $\cwPureTrainH$ pure / $\cwContainerH$ cont.\ H200-h \\
\bottomrule
\end{tabular}
\vspace{-0.85em}
\end{table*}

\end{document}